%% file: main.tex
\documentclass[11pt,letterpaper]{article}

\usepackage{preprint}
\input{preamble}
\input{authors}

\usepackage{tabularx}
\usepackage[breaklinks,colorlinks,allcolors=linkblue]{hyperref}
\hypersetup{
  pdftitle={MoMA: Query-Anchored Moment Merging for Reusable Video KV Caches},
  pdfauthor={Xiongfeng Ying, Guang Chen, Yutao Rao, Yiwen Ye, Xiaohai Li, Xiuheng Wang, Zhanpeng Jin, Yang Gao}
}

\title{MoMA: Query-Anchored Moment Merging for\\ Reusable Video KV Caches}
\author{\MoMAAuthors}

\begin{document}

% Title and author block.
\preprinttitle
\input{sec/0_abstract}

\thispagestyle{plain}

\input{sec/1_intro}
\input{sec/2_related}
\input{sec/3_lens}
\input{sec/4_protocol}
\input{sec/5_findings}

\input{sec/6_conclusion}
\input{sec/7_llm_statement}

{
    \small
    % These two references are cited only in the supplementary material.
    \nocite{julier2002reduced,wainwright2008graphical}
    \bibliographystyle{unsrtnat}
    \bibliography{main}
}

% Supplementary material, appended after the references.
\clearpage
\setcounter{page}{1}
\renewcommand{\thepage}{S\arabic{page}}
\input{sec/X_suppl}

\end{document}

%% file: preamble.tex
\usepackage{microtype}
\usepackage{amsmath,amssymb}
\usepackage{booktabs}
\usepackage{multirow}

\usepackage{colortbl}
\definecolor{ourmethod}{RGB}{232,242,250}

\usepackage{amsthm}
\newtheorem{proposition}{Proposition}
\newtheorem{lemma}{Lemma}

\AtBeginDocument{\crefformat{hypothesis}{#2#1#3}\Crefformat{hypothesis}{#2#1#3}%
  \crefmultiformat{hypothesis}{#2#1#3}{ and~#2#1#3}{, #2#1#3}{ and~#2#1#3}}

\newcommand{\val}[1]{\ifcsname num@#1\endcsname\csname num@#1\endcsname\else\textbf{\color{red}??#1}\fi}
\input{data/gen_numbers}
\input{data/gen_formal_numbers}  % formal comparison, scripts/make_formal_tables.py

\usepackage{placeins}

%% file: data/gen_numbers.tex
\expandafter\def\csname num@bias-base-StreamMemB-x4-q25\endcsname{+0.43}
\expandafter\def\csname num@bias-base-StreamMemB-x4-q3\endcsname{+1.02}
\expandafter\def\csname num@bias-base-StreamMemB-x8-q25\endcsname{+0.22}
\expandafter\def\csname num@bias-base-StreamMemB-x8-q3\endcsname{+0.85}
\expandafter\def\csname num@bias-fixed-V1-x4-q25\endcsname{-0.64}
\expandafter\def\csname num@bias-fixed-V1-x4-q3\endcsname{-0.53}
\expandafter\def\csname num@bias-fixed-V1-x8-q25\endcsname{-0.78}
\expandafter\def\csname num@bias-fixed-V1-x8-q3\endcsname{-0.16}
\expandafter\def\csname num@bias-kappa-TAN-x4-q25\endcsname{-1.82}
\expandafter\def\csname num@bias-kappa-TAN-x4-q3\endcsname{-1.67}
\expandafter\def\csname num@bias-kappa-TAN-x8-q25\endcsname{-1.94}
\expandafter\def\csname num@bias-kappa-TAN-x8-q3\endcsname{-1.95}
\expandafter\def\csname num@bias-kappa-TANlogn-x4-q25\endcsname{-1.91}
\expandafter\def\csname num@bias-kappa-TANlogn-x4-q3\endcsname{-1.79}
\expandafter\def\csname num@bias-kappa-TANlogn-x8-q25\endcsname{-2.15}
\expandafter\def\csname num@bias-kappa-TANlogn-x8-q3\endcsname{-1.77}
\expandafter\def\csname num@bias-kappa-V1-x4-q25\endcsname{-1.97}
\expandafter\def\csname num@bias-kappa-V1-x4-q3\endcsname{-2.00}
\expandafter\def\csname num@bias-kappa-V1-x8-q25\endcsname{-2.23}
\expandafter\def\csname num@bias-kappa-V1-x8-q3\endcsname{-2.47}
\expandafter\def\csname num@biasratio-base-StreamMemB-x4-q25\endcsname{0.6}
\expandafter\def\csname num@biasratio-base-StreamMemB-x4-q3\endcsname{0.4}
\expandafter\def\csname num@biasratio-base-StreamMemB-x8-q25\endcsname{0.8}
\expandafter\def\csname num@biasratio-base-StreamMemB-x8-q3\endcsname{0.4}
\expandafter\def\csname num@biasratio-fixed-V1-x4-q25\endcsname{1.9}
\expandafter\def\csname num@biasratio-fixed-V1-x4-q3\endcsname{1.7}
\expandafter\def\csname num@biasratio-fixed-V1-x8-q25\endcsname{2.2}
\expandafter\def\csname num@biasratio-fixed-V1-x8-q3\endcsname{1.2}
\expandafter\def\csname num@biasratio-kappa-TAN-x4-q25\endcsname{6.2}
\expandafter\def\csname num@biasratio-kappa-TAN-x4-q3\endcsname{5.3}
\expandafter\def\csname num@biasratio-kappa-TAN-x8-q25\endcsname{7.0}
\expandafter\def\csname num@biasratio-kappa-TAN-x8-q3\endcsname{7.0}
\expandafter\def\csname num@biasratio-kappa-TANlogn-x4-q25\endcsname{6.8}
\expandafter\def\csname num@biasratio-kappa-TANlogn-x4-q3\endcsname{6.0}
\expandafter\def\csname num@biasratio-kappa-TANlogn-x8-q25\endcsname{8.6}
\expandafter\def\csname num@biasratio-kappa-TANlogn-x8-q3\endcsname{5.9}
\expandafter\def\csname num@biasratio-kappa-V1-x4-q25\endcsname{7.2}
\expandafter\def\csname num@biasratio-kappa-V1-x4-q3\endcsname{7.4}
\expandafter\def\csname num@biasratio-kappa-V1-x8-q25\endcsname{9.3}
\expandafter\def\csname num@biasratio-kappa-V1-x8-q3\endcsname{11.8}
\expandafter\def\csname num@cost-AM:cal-q25-mib\endcsname{379}
\expandafter\def\csname num@cost-AM:cal-q25-ms\endcsname{112.8}
\expandafter\def\csname num@cost-AM:cal-q3-mib\endcsname{535}
\expandafter\def\csname num@cost-AM:cal-q3-ms\endcsname{97.0}
\expandafter\def\csname num@cost-AM:ctx-q25-mib\endcsname{161}
\expandafter\def\csname num@cost-AM:ctx-q25-ms\endcsname{111.2}
\expandafter\def\csname num@cost-AM:ctx-q3-mib\endcsname{253}
\expandafter\def\csname num@cost-AM:ctx-q3-ms\endcsname{95.6}
\expandafter\def\csname num@cost-InfiniPotV-q25-mib\endcsname{18}
\expandafter\def\csname num@cost-InfiniPotV-q25-ms\endcsname{1.0}
\expandafter\def\csname num@cost-InfiniPotV-q3-mib\endcsname{28}
\expandafter\def\csname num@cost-InfiniPotV-q3-ms\endcsname{1.3}
\expandafter\def\csname num@cost-SPm-q25-mib\endcsname{50}
\expandafter\def\csname num@cost-SPm-q25-ms\endcsname{8.9}
\expandafter\def\csname num@cost-SPm-q3-mib\endcsname{76}
\expandafter\def\csname num@cost-SPm-q3-ms\endcsname{12.1}
\expandafter\def\csname num@cost-StreamMem-q25-mib\endcsname{8}
\expandafter\def\csname num@cost-StreamMem-q25-ms\endcsname{0.4}
\expandafter\def\csname num@cost-StreamMem-q3-mib\endcsname{12}
\expandafter\def\csname num@cost-StreamMem-q3-ms\endcsname{0.4}
\expandafter\def\csname num@cost-TAN-q25-mib\endcsname{25}
\expandafter\def\csname num@cost-TAN-q25-ms\endcsname{7.5}
\expandafter\def\csname num@cost-TAN-q3-mib\endcsname{33}
\expandafter\def\csname num@cost-TAN-q3-ms\endcsname{10.1}
\expandafter\def\csname num@cost-full-q25-s\endcsname{0.8}
\expandafter\def\csname num@cost-full-q3-s\endcsname{1.0}
\expandafter\def\csname num@cs-AM:cal@S8-q25\endcsname{.030}
\expandafter\def\csname num@cs-AM:cal@S8-q25-acc\endcsname{0.689}
\expandafter\def\csname num@cs-AM:cal@S8-q25-agree\endcsname{0.933}
\expandafter\def\csname num@cs-AM:cal@S8-q25-ci\endcsname{[+0.00,+0.00]}
\expandafter\def\csname num@cs-AM:cal@S8-q25-lr\endcsname{+0.00}
\expandafter\def\csname num@cs-AM:cal@S8-q25-med\endcsname{.0035}
\expandafter\def\csname num@cs-AM:cal@S8-q3\endcsname{.154}
\expandafter\def\csname num@cs-AM:cal@S8-q3-acc\endcsname{0.733}
\expandafter\def\csname num@cs-AM:cal@S8-q3-agree\endcsname{0.933}
\expandafter\def\csname num@cs-AM:cal@S8-q3-ci\endcsname{[+0.00,+0.00]}
\expandafter\def\csname num@cs-AM:cal@S8-q3-lr\endcsname{+0.00}
\expandafter\def\csname num@cs-AM:cal@S8-q3-med\endcsname{.0008}
\expandafter\def\csname num@cs-AM:ctx@S8-q25\endcsname{.021}
\expandafter\def\csname num@cs-AM:ctx@S8-q25-acc\endcsname{0.722}
\expandafter\def\csname num@cs-AM:ctx@S8-q25-agree\endcsname{0.967}
\expandafter\def\csname num@cs-AM:ctx@S8-q25-ci\endcsname{[-1.01,+0.02]}
\expandafter\def\csname num@cs-AM:ctx@S8-q25-lr\endcsname{-0.49}
\expandafter\def\csname num@cs-AM:ctx@S8-q25-med\endcsname{.0017}
\expandafter\def\csname num@cs-AM:ctx@S8-q3\endcsname{.024}
\expandafter\def\csname num@cs-AM:ctx@S8-q3-acc\endcsname{0.744}
\expandafter\def\csname num@cs-AM:ctx@S8-q3-agree\endcsname{0.933}
\expandafter\def\csname num@cs-AM:ctx@S8-q3-ci\endcsname{[-1.22,-0.17]}
\expandafter\def\csname num@cs-AM:ctx@S8-q3-lr\endcsname{-0.70}
\expandafter\def\csname num@cs-AM:ctx@S8-q3-med\endcsname{.0004}
\expandafter\def\csname num@cs-Full@S8-q25\endcsname{.0004}
\expandafter\def\csname num@cs-Full@S8-q25-acc\endcsname{0.744}
\expandafter\def\csname num@cs-Full@S8-q25-agree\endcsname{0.989}
\expandafter\def\csname num@cs-Full@S8-q25-med\endcsname{.0000}
\expandafter\def\csname num@cs-Full@S8-q3\endcsname{.0004}
\expandafter\def\csname num@cs-Full@S8-q3-acc\endcsname{0.744}
\expandafter\def\csname num@cs-Full@S8-q3-agree\endcsname{0.989}
\expandafter\def\csname num@cs-Full@S8-q3-med\endcsname{.0000}
\expandafter\def\csname num@cs-InfiniPotV@S8-q25\endcsname{.219}
\expandafter\def\csname num@cs-InfiniPotV@S8-q25-acc\endcsname{0.656}
\expandafter\def\csname num@cs-InfiniPotV@S8-q25-agree\endcsname{0.733}
\expandafter\def\csname num@cs-InfiniPotV@S8-q25-ci\endcsname{[+2.25,+3.43]}
\expandafter\def\csname num@cs-InfiniPotV@S8-q25-lr\endcsname{+2.83}
\expandafter\def\csname num@cs-InfiniPotV@S8-q25-med\endcsname{.043}
\expandafter\def\csname num@cs-InfiniPotV@S8-q3\endcsname{.125}
\expandafter\def\csname num@cs-InfiniPotV@S8-q3-acc\endcsname{0.756}
\expandafter\def\csname num@cs-InfiniPotV@S8-q3-agree\endcsname{0.844}
\expandafter\def\csname num@cs-InfiniPotV@S8-q3-ci\endcsname{[+0.87,+2.37]}
\expandafter\def\csname num@cs-InfiniPotV@S8-q3-lr\endcsname{+1.62}
\expandafter\def\csname num@cs-InfiniPotV@S8-q3-med\endcsname{.0038}
\expandafter\def\csname num@cs-SPm@S8-q25\endcsname{.316}
\expandafter\def\csname num@cs-SPm@S8-q25-acc\endcsname{0.633}
\expandafter\def\csname num@cs-SPm@S8-q25-agree\endcsname{0.822}
\expandafter\def\csname num@cs-SPm@S8-q25-ci\endcsname{[+1.57,+2.84]}
\expandafter\def\csname num@cs-SPm@S8-q25-lr\endcsname{+2.21}
\expandafter\def\csname num@cs-SPm@S8-q25-med\endcsname{.025}
\expandafter\def\csname num@cs-SPm@S8-q3\endcsname{.327}
\expandafter\def\csname num@cs-SPm@S8-q3-acc\endcsname{0.700}
\expandafter\def\csname num@cs-SPm@S8-q3-agree\endcsname{0.844}
\expandafter\def\csname num@cs-SPm@S8-q3-ci\endcsname{[+1.09,+2.77]}
\expandafter\def\csname num@cs-SPm@S8-q3-lr\endcsname{+1.91}
\expandafter\def\csname num@cs-SPm@S8-q3-med\endcsname{.0067}
\expandafter\def\csname num@cs-StreamMem@S8-q25\endcsname{.364}
\expandafter\def\csname num@cs-StreamMem@S8-q25-acc\endcsname{0.578}
\expandafter\def\csname num@cs-StreamMem@S8-q25-agree\endcsname{0.744}
\expandafter\def\csname num@cs-StreamMem@S8-q25-ci\endcsname{[+2.65,+3.80]}
\expandafter\def\csname num@cs-StreamMem@S8-q25-lr\endcsname{+3.21}
\expandafter\def\csname num@cs-StreamMem@S8-q25-med\endcsname{.086}
\expandafter\def\csname num@cs-StreamMem@S8-q3\endcsname{.357}
\expandafter\def\csname num@cs-StreamMem@S8-q3-acc\endcsname{0.667}
\expandafter\def\csname num@cs-StreamMem@S8-q3-agree\endcsname{0.822}
\expandafter\def\csname num@cs-StreamMem@S8-q3-ci\endcsname{[+2.31,+4.09]}
\expandafter\def\csname num@cs-StreamMem@S8-q3-lr\endcsname{+3.20}
\expandafter\def\csname num@cs-StreamMem@S8-q3-med\endcsname{.020}
\expandafter\def\csname num@cs-TAN@S8-q25\endcsname{.342}
\expandafter\def\csname num@cs-TAN@S8-q25-acc\endcsname{0.622}
\expandafter\def\csname num@cs-TAN@S8-q25-agree\endcsname{0.789}
\expandafter\def\csname num@cs-TAN@S8-q25-ci\endcsname{[+2.06,+3.26]}
\expandafter\def\csname num@cs-TAN@S8-q25-lr\endcsname{+2.66}
\expandafter\def\csname num@cs-TAN@S8-q25-med\endcsname{.043}
\expandafter\def\csname num@cs-TAN@S8-q3\endcsname{.318}
\expandafter\def\csname num@cs-TAN@S8-q3-acc\endcsname{0.667}
\expandafter\def\csname num@cs-TAN@S8-q3-agree\endcsname{0.789}
\expandafter\def\csname num@cs-TAN@S8-q3-ci\endcsname{[+1.75,+3.26]}
\expandafter\def\csname num@cs-TAN@S8-q3-lr\endcsname{+2.49}
\expandafter\def\csname num@cs-TAN@S8-q3-med\endcsname{.010}
\expandafter\def\csname num@cs-full-max-q25\endcsname{3.1e-03}
\expandafter\def\csname num@cs-full-max-q3\endcsname{7.1e-03}
\expandafter\def\csname num@cvf-AM:cal@S8-q25\endcsname{+0.35}
\expandafter\def\csname num@cvf-AM:cal@S8-q25-ci\endcsname{[-0.06,+0.74]}
\expandafter\def\csname num@cvf-AM:cal@S8-q3\endcsname{+0.22}
\expandafter\def\csname num@cvf-AM:cal@S8-q3-ci\endcsname{[-0.17,+0.60]}
\expandafter\def\csname num@cvf-AM:ctx@S8-q25\endcsname{-0.19}
\expandafter\def\csname num@cvf-AM:ctx@S8-q25-ci\endcsname{[-0.54,+0.16]}
\expandafter\def\csname num@cvf-AM:ctx@S8-q3\endcsname{+0.25}
\expandafter\def\csname num@cvf-AM:ctx@S8-q3-ci\endcsname{[-0.22,+0.77]}
\expandafter\def\csname num@cvf-InfiniPotV@S8-q25\endcsname{+0.09}
\expandafter\def\csname num@cvf-InfiniPotV@S8-q25-ci\endcsname{[-0.12,+0.29]}
\expandafter\def\csname num@cvf-InfiniPotV@S8-q3\endcsname{+0.18}
\expandafter\def\csname num@cvf-InfiniPotV@S8-q3-ci\endcsname{[-0.18,+0.52]}
\expandafter\def\csname num@cvf-SPm@S8-q25\endcsname{+0.17}
\expandafter\def\csname num@cvf-SPm@S8-q25-ci\endcsname{[-0.12,+0.49]}
\expandafter\def\csname num@cvf-SPm@S8-q3\endcsname{-0.11}
\expandafter\def\csname num@cvf-SPm@S8-q3-ci\endcsname{[-0.44,+0.22]}
\expandafter\def\csname num@cvf-StreamMem@S8-q25\endcsname{+0.02}
\expandafter\def\csname num@cvf-StreamMem@S8-q25-ci\endcsname{[-0.22,+0.24]}
\expandafter\def\csname num@cvf-StreamMem@S8-q3\endcsname{-0.18}
\expandafter\def\csname num@cvf-StreamMem@S8-q3-ci\endcsname{[-0.59,+0.26]}
\expandafter\def\csname num@cvf-TAN@S8-q25\endcsname{+0.15}
\expandafter\def\csname num@cvf-TAN@S8-q25-ci\endcsname{[-0.06,+0.36]}
\expandafter\def\csname num@cvf-TAN@S8-q3\endcsname{-0.00}
\expandafter\def\csname num@cvf-TAN@S8-q3-ci\endcsname{[-0.36,+0.34]}
\expandafter\def\csname num@fac-euclid-x4-q25\endcsname{-0.04}
\expandafter\def\csname num@fac-euclid-x4-q25-ci\endcsname{[-0.23,+0.13]}
\expandafter\def\csname num@fac-euclid-x4-q25-ratio\endcsname{1.0}
\expandafter\def\csname num@fac-euclid-x4-q3\endcsname{-0.10}
\expandafter\def\csname num@fac-euclid-x4-q3-ci\endcsname{[-0.33,+0.13]}
\expandafter\def\csname num@fac-euclid-x4-q3-ratio\endcsname{0.9}
\expandafter\def\csname num@fac-euclid-x8-q25\endcsname{-0.24}
\expandafter\def\csname num@fac-euclid-x8-q25-ci\endcsname{[-0.43,-0.05]}
\expandafter\def\csname num@fac-euclid-x8-q25-ratio\endcsname{0.8}
\expandafter\def\csname num@fac-euclid-x8-q3\endcsname{-0.26}
\expandafter\def\csname num@fac-euclid-x8-q3-ci\endcsname{[-0.50,-0.02]}
\expandafter\def\csname num@fac-euclid-x8-q3-ratio\endcsname{0.8}
\expandafter\def\csname num@fac-group-x4-q25\endcsname{+2.75}
\expandafter\def\csname num@fac-group-x4-q25-ci\endcsname{[+2.27,+3.24]}
\expandafter\def\csname num@fac-group-x4-q25-ratio\endcsname{15.7}
\expandafter\def\csname num@fac-group-x4-q3\endcsname{+2.82}
\expandafter\def\csname num@fac-group-x4-q3-ci\endcsname{[+2.23,+3.42]}
\expandafter\def\csname num@fac-group-x4-q3-ratio\endcsname{16.8}
\expandafter\def\csname num@fac-group-x8-q25\endcsname{+2.91}
\expandafter\def\csname num@fac-group-x8-q25-ci\endcsname{[+2.41,+3.42]}
\expandafter\def\csname num@fac-group-x8-q25-ratio\endcsname{18.3}
\expandafter\def\csname num@fac-group-x8-q3\endcsname{+3.47}
\expandafter\def\csname num@fac-group-x8-q3-ci\endcsname{[+2.73,+4.26]}
\expandafter\def\csname num@fac-group-x8-q3-ratio\endcsname{32.2}
\expandafter\def\csname num@fac-readout-x4-q25\endcsname{+1.39}
\expandafter\def\csname num@fac-readout-x4-q25-ci\endcsname{[+1.10,+1.69]}
\expandafter\def\csname num@fac-readout-x4-q25-ratio\endcsname{4.0}
\expandafter\def\csname num@fac-readout-x4-q3\endcsname{+1.76}
\expandafter\def\csname num@fac-readout-x4-q3-ci\endcsname{[+1.39,+2.13]}
\expandafter\def\csname num@fac-readout-x4-q3-ratio\endcsname{5.8}
\expandafter\def\csname num@fac-readout-x8-q25\endcsname{+1.09}
\expandafter\def\csname num@fac-readout-x8-q25-ci\endcsname{[+0.75,+1.45]}
\expandafter\def\csname num@fac-readout-x8-q25-ratio\endcsname{3.0}
\expandafter\def\csname num@fac-readout-x8-q3\endcsname{+1.22}
\expandafter\def\csname num@fac-readout-x8-q3-ci\endcsname{[+0.83,+1.61]}
\expandafter\def\csname num@fac-readout-x8-q3-ratio\endcsname{3.4}
\expandafter\def\csname num@fac-tan-x4-q25\endcsname{+0.88}
\expandafter\def\csname num@fac-tan-x4-q25-ci\endcsname{[+0.70,+1.06]}
\expandafter\def\csname num@fac-tan-x4-q25-ratio\endcsname{2.4}
\expandafter\def\csname num@fac-tan-x4-q3\endcsname{+0.95}
\expandafter\def\csname num@fac-tan-x4-q3-ci\endcsname{[+0.73,+1.19]}
\expandafter\def\csname num@fac-tan-x4-q3-ratio\endcsname{2.6}
\expandafter\def\csname num@fac-tan-x8-q25\endcsname{+0.65}
\expandafter\def\csname num@fac-tan-x8-q25-ci\endcsname{[+0.42,+0.90]}
\expandafter\def\csname num@fac-tan-x8-q25-ratio\endcsname{1.9}
\expandafter\def\csname num@fac-tan-x8-q3\endcsname{+0.61}
\expandafter\def\csname num@fac-tan-x8-q3-ci\endcsname{[+0.37,+0.87]}
\expandafter\def\csname num@fac-tan-x8-q3-ratio\endcsname{1.8}
\expandafter\def\csname num@fac-v3-x4-q25\endcsname{+4.72}
\expandafter\def\csname num@fac-v3-x4-q25-ci\endcsname{[+4.15,+5.29]}
\expandafter\def\csname num@fac-v3-x4-q25-ratio\endcsname{112.0}
\expandafter\def\csname num@fac-v3-x4-q3\endcsname{+4.48}
\expandafter\def\csname num@fac-v3-x4-q3-ci\endcsname{[+4.03,+4.95]}
\expandafter\def\csname num@fac-v3-x4-q3-ratio\endcsname{88.4}
\expandafter\def\csname num@fac-v3-x8-q25\endcsname{+3.24}
\expandafter\def\csname num@fac-v3-x8-q25-ci\endcsname{[+2.64,+3.87]}
\expandafter\def\csname num@fac-v3-x8-q25-ratio\endcsname{25.7}
\expandafter\def\csname num@fac-v3-x8-q3\endcsname{+2.07}
\expandafter\def\csname num@fac-v3-x8-q3-ci\endcsname{[+1.60,+2.57]}
\expandafter\def\csname num@fac-v3-x8-q3-ratio\endcsname{7.9}
\expandafter\def\csname num@fac-MoMA-Tc-x4-q25\endcsname{-0.12}
\expandafter\def\csname num@fac-MoMA-Tc-x4-q25-ci\endcsname{[-0.22,-0.04]}
\expandafter\def\csname num@fac-MoMA-Tc-x4-q25-ratio\endcsname{0.9}
\expandafter\def\csname num@fac-MoMA-Tc-x4-q3\endcsname{-0.09}
\expandafter\def\csname num@fac-MoMA-Tc-x4-q3-ci\endcsname{[-0.19,+0.02]}
\expandafter\def\csname num@fac-MoMA-Tc-x4-q3-ratio\endcsname{0.9}
\expandafter\def\csname num@fac-MoMA-Tc-x8-q25\endcsname{-0.10}
\expandafter\def\csname num@fac-MoMA-Tc-x8-q25-ci\endcsname{[-0.14,-0.06]}
\expandafter\def\csname num@fac-MoMA-Tc-x8-q25-ratio\endcsname{0.9}
\expandafter\def\csname num@fac-MoMA-Tc-x8-q3\endcsname{+0.01}
\expandafter\def\csname num@fac-MoMA-Tc-x8-q3-ci\endcsname{[-0.08,+0.13]}
\expandafter\def\csname num@fac-MoMA-Tc-x8-q3-ratio\endcsname{1.0}
\expandafter\def\csname num@fam-base-AM-OMP-x4-q25\endcsname{.023}
\expandafter\def\csname num@fam-base-AM-OMP-x4-q25-acc\endcsname{0.700}
\expandafter\def\csname num@fam-base-AM-OMP-x4-q25-lr\endcsname{+0.22}
\expandafter\def\csname num@fam-base-AM-OMP-x4-q3\endcsname{.045}
\expandafter\def\csname num@fam-base-AM-OMP-x4-q3-acc\endcsname{0.767}
\expandafter\def\csname num@fam-base-AM-OMP-x4-q3-lr\endcsname{+0.02}
\expandafter\def\csname num@fam-base-AM-OMP-x8-q25\endcsname{.032}
\expandafter\def\csname num@fam-base-AM-OMP-x8-q25-acc\endcsname{0.711}
\expandafter\def\csname num@fam-base-AM-OMP-x8-q25-lr\endcsname{-0.72}
\expandafter\def\csname num@fam-base-AM-OMP-x8-q3\endcsname{.052}
\expandafter\def\csname num@fam-base-AM-OMP-x8-q3-acc\endcsname{0.744}
\expandafter\def\csname num@fam-base-AM-OMP-x8-q3-lr\endcsname{-0.25}
\expandafter\def\csname num@fam-base-ExpAttn-x4-q25\endcsname{.065}
\expandafter\def\csname num@fam-base-ExpAttn-x4-q25-acc\endcsname{0.689}
\expandafter\def\csname num@fam-base-ExpAttn-x4-q25-lr\endcsname{+1.38}
\expandafter\def\csname num@fam-base-ExpAttn-x4-q3\endcsname{.069}
\expandafter\def\csname num@fam-base-ExpAttn-x4-q3-acc\endcsname{0.722}
\expandafter\def\csname num@fam-base-ExpAttn-x4-q3-lr\endcsname{+0.22}
\expandafter\def\csname num@fam-base-ExpAttn-x8-q25\endcsname{.130}
\expandafter\def\csname num@fam-base-ExpAttn-x8-q25-acc\endcsname{0.711}
\expandafter\def\csname num@fam-base-ExpAttn-x8-q25-lr\endcsname{+1.50}
\expandafter\def\csname num@fam-base-ExpAttn-x8-q3\endcsname{.089}
\expandafter\def\csname num@fam-base-ExpAttn-x8-q3-acc\endcsname{0.711}
\expandafter\def\csname num@fam-base-ExpAttn-x8-q3-lr\endcsname{+1.34}
\expandafter\def\csname num@fam-base-InfiniPotV-x4-q25\endcsname{.144}
\expandafter\def\csname num@fam-base-InfiniPotV-x4-q25-acc\endcsname{0.656}
\expandafter\def\csname num@fam-base-InfiniPotV-x4-q25-lr\endcsname{+2.58}
\expandafter\def\csname num@fam-base-InfiniPotV-x4-q3\endcsname{.060}
\expandafter\def\csname num@fam-base-InfiniPotV-x4-q3-acc\endcsname{0.767}
\expandafter\def\csname num@fam-base-InfiniPotV-x4-q3-lr\endcsname{+1.51}
\expandafter\def\csname num@fam-base-InfiniPotV-x8-q25\endcsname{.206}
\expandafter\def\csname num@fam-base-InfiniPotV-x8-q25-acc\endcsname{0.667}
\expandafter\def\csname num@fam-base-InfiniPotV-x8-q25-lr\endcsname{+2.48}
\expandafter\def\csname num@fam-base-InfiniPotV-x8-q3\endcsname{.145}
\expandafter\def\csname num@fam-base-InfiniPotV-x8-q3-acc\endcsname{0.733}
\expandafter\def\csname num@fam-base-InfiniPotV-x8-q3-lr\endcsname{+2.28}
\expandafter\def\csname num@fam-base-StreamMem-x4-q25\endcsname{.251}
\expandafter\def\csname num@fam-base-StreamMem-x4-q25-acc\endcsname{0.656}
\expandafter\def\csname num@fam-base-StreamMem-x4-q25-lr\endcsname{+2.85}
\expandafter\def\csname num@fam-base-StreamMem-x4-q3\endcsname{.284}
\expandafter\def\csname num@fam-base-StreamMem-x4-q3-acc\endcsname{0.678}
\expandafter\def\csname num@fam-base-StreamMem-x4-q3-lr\endcsname{+3.30}
\expandafter\def\csname num@fam-base-StreamMem-x8-q25\endcsname{.371}
\expandafter\def\csname num@fam-base-StreamMem-x8-q25-acc\endcsname{0.589}
\expandafter\def\csname num@fam-base-StreamMem-x8-q25-lr\endcsname{+2.62}
\expandafter\def\csname num@fam-base-StreamMem-x8-q3\endcsname{.394}
\expandafter\def\csname num@fam-base-StreamMem-x8-q3-acc\endcsname{0.633}
\expandafter\def\csname num@fam-base-StreamMem-x8-q3-lr\endcsname{+3.51}
\expandafter\def\csname num@fam-fixed-SUB-x4-q25\endcsname{.130}
\expandafter\def\csname num@fam-fixed-SUB-x4-q25-acc\endcsname{0.656}
\expandafter\def\csname num@fam-fixed-SUB-x4-q25-lr\endcsname{+2.45}
\expandafter\def\csname num@fam-fixed-SUB-x4-q3\endcsname{.113}
\expandafter\def\csname num@fam-fixed-SUB-x4-q3-acc\endcsname{0.744}
\expandafter\def\csname num@fam-fixed-SUB-x4-q3-lr\endcsname{+2.13}
\expandafter\def\csname num@fam-fixed-SUB-x8-q25\endcsname{.255}
\expandafter\def\csname num@fam-fixed-SUB-x8-q25-acc\endcsname{0.644}
\expandafter\def\csname num@fam-fixed-SUB-x8-q25-lr\endcsname{+2.37}
\expandafter\def\csname num@fam-fixed-SUB-x8-q3\endcsname{.248}
\expandafter\def\csname num@fam-fixed-SUB-x8-q3-acc\endcsname{0.678}
\expandafter\def\csname num@fam-fixed-SUB-x8-q3-lr\endcsname{+2.27}
\expandafter\def\csname num@fam-kappa-SPm-x4-q25\endcsname{.023}
\expandafter\def\csname num@fam-kappa-SPm-x4-q25-acc\endcsname{0.711}
\expandafter\def\csname num@fam-kappa-SPm-x4-q25-lr\endcsname{+0.00}
\expandafter\def\csname num@fam-kappa-SPm-x4-q3\endcsname{.017}
\expandafter\def\csname num@fam-kappa-SPm-x4-q3-acc\endcsname{0.744}
\expandafter\def\csname num@fam-kappa-SPm-x4-q3-lr\endcsname{+0.00}
\expandafter\def\csname num@fam-kappa-SPm-x8-q25\endcsname{.048}
\expandafter\def\csname num@fam-kappa-SPm-x8-q25-acc\endcsname{0.722}
\expandafter\def\csname num@fam-kappa-SPm-x8-q25-lr\endcsname{+0.00}
\expandafter\def\csname num@fam-kappa-SPm-x8-q3\endcsname{.080}
\expandafter\def\csname num@fam-kappa-SPm-x8-q3-acc\endcsname{0.744}
\expandafter\def\csname num@fam-kappa-SPm-x8-q3-lr\endcsname{+0.00}
\expandafter\def\csname num@fam-kappa-TAN-x4-q25\endcsname{.018}
\expandafter\def\csname num@fam-kappa-TAN-x4-q25-acc\endcsname{0.711}
\expandafter\def\csname num@fam-kappa-TAN-x4-q25-lr\endcsname{+0.29}
\expandafter\def\csname num@fam-kappa-TAN-x4-q3\endcsname{.024}
\expandafter\def\csname num@fam-kappa-TAN-x4-q3-acc\endcsname{0.756}
\expandafter\def\csname num@fam-kappa-TAN-x4-q3-lr\endcsname{+0.27}
\expandafter\def\csname num@fam-kappa-TAN-x8-q25\endcsname{.052}
\expandafter\def\csname num@fam-kappa-TAN-x8-q25-acc\endcsname{0.689}
\expandafter\def\csname num@fam-kappa-TAN-x8-q25-lr\endcsname{+0.05}
\expandafter\def\csname num@fam-kappa-TAN-x8-q3\endcsname{.067}
\expandafter\def\csname num@fam-kappa-TAN-x8-q3-acc\endcsname{0.733}
\expandafter\def\csname num@fam-kappa-TAN-x8-q3-lr\endcsname{+0.54}
\expandafter\def\csname num@fam-kappa-V1-x4-q25\endcsname{.025}
\expandafter\def\csname num@fam-kappa-V1-x4-q25-acc\endcsname{0.711}
\expandafter\def\csname num@fam-kappa-V1-x4-q25-lr\endcsname{+0.70}
\expandafter\def\csname num@fam-kappa-V1-x4-q3\endcsname{.031}
\expandafter\def\csname num@fam-kappa-V1-x4-q3-acc\endcsname{0.767}
\expandafter\def\csname num@fam-kappa-V1-x4-q3-lr\endcsname{+0.76}
\expandafter\def\csname num@fam-kappa-V1-x8-q25\endcsname{.072}
\expandafter\def\csname num@fam-kappa-V1-x8-q25-acc\endcsname{0.700}
\expandafter\def\csname num@fam-kappa-V1-x8-q25-lr\endcsname{+0.43}
\expandafter\def\csname num@fam-kappa-V1-x8-q3\endcsname{.083}
\expandafter\def\csname num@fam-kappa-V1-x8-q3-acc\endcsname{0.700}
\expandafter\def\csname num@fam-kappa-V1-x8-q3-lr\endcsname{+0.99}
\expandafter\def\csname num@fp-AM:cal@S8-q25\endcsname{.022}
\expandafter\def\csname num@fp-AM:cal@S8-q3\endcsname{.045}
\expandafter\def\csname num@fp-AM:ctx@S8-q25\endcsname{.027}
\expandafter\def\csname num@fp-AM:ctx@S8-q3\endcsname{.016}
\expandafter\def\csname num@fp-InfiniPotV@S8-q25\endcsname{.195}
\expandafter\def\csname num@fp-InfiniPotV@S8-q3\endcsname{.069}
\expandafter\def\csname num@fp-SPm@S8-q25\endcsname{.346}
\expandafter\def\csname num@fp-SPm@S8-q3\endcsname{.326}
\expandafter\def\csname num@fp-StreamMem@S8-q25\endcsname{.382}
\expandafter\def\csname num@fp-StreamMem@S8-q3\endcsname{.385}
\expandafter\def\csname num@fp-TAN@S8-q25\endcsname{.341}
\expandafter\def\csname num@fp-TAN@S8-q3\endcsname{.335}
\expandafter\def\csname num@full-acc-q25\endcsname{0.744}
\expandafter\def\csname num@full-acc-q3\endcsname{0.733}
\expandafter\def\csname num@lz-SPm-0-x4-q25\endcsname{0.04}
\expandafter\def\csname num@lz-SPm-0-x4-q3\endcsname{0.00}
\expandafter\def\csname num@lz-SPm-0-x8-q25\endcsname{0.09}
\expandafter\def\csname num@lz-SPm-0-x8-q3\endcsname{0.00}
\expandafter\def\csname num@lz-SPm-1-x4-q25\endcsname{0.05}
\expandafter\def\csname num@lz-SPm-1-x4-q3\endcsname{0.06}
\expandafter\def\csname num@lz-SPm-1-x8-q25\endcsname{0.06}
\expandafter\def\csname num@lz-SPm-1-x8-q3\endcsname{0.07}
\expandafter\def\csname num@lz-SPm-2-x4-q25\endcsname{0.15}
\expandafter\def\csname num@lz-SPm-2-x4-q3\endcsname{0.17}
\expandafter\def\csname num@lz-SPm-2-x8-q25\endcsname{0.18}
\expandafter\def\csname num@lz-SPm-2-x8-q3\endcsname{0.20}
\expandafter\def\csname num@lz-SPm-3-x4-q25\endcsname{0.36}
\expandafter\def\csname num@lz-SPm-3-x4-q3\endcsname{0.41}
\expandafter\def\csname num@lz-SPm-3-x8-q25\endcsname{0.44}
\expandafter\def\csname num@lz-SPm-3-x8-q3\endcsname{0.49}
\expandafter\def\csname num@lz-SPm-4-x4-q25\endcsname{0.97}
\expandafter\def\csname num@lz-SPm-4-x4-q3\endcsname{0.88}
\expandafter\def\csname num@lz-SPm-4-x8-q25\endcsname{1.20}
\expandafter\def\csname num@lz-SPm-4-x8-q3\endcsname{1.13}
\expandafter\def\csname num@lz-SPm-5-x4-q25\endcsname{1.36}
\expandafter\def\csname num@lz-SPm-5-x8-q25\endcsname{2.05}
\expandafter\def\csname num@lz-TAN-0-x4-q25\endcsname{0.06}
\expandafter\def\csname num@lz-TAN-0-x4-q3\endcsname{0.00}
\expandafter\def\csname num@lz-TAN-0-x8-q25\endcsname{0.16}
\expandafter\def\csname num@lz-TAN-0-x8-q3\endcsname{0.00}
\expandafter\def\csname num@lz-TAN-1-x4-q25\endcsname{0.07}
\expandafter\def\csname num@lz-TAN-1-x4-q3\endcsname{0.08}
\expandafter\def\csname num@lz-TAN-1-x8-q25\endcsname{0.08}
\expandafter\def\csname num@lz-TAN-1-x8-q3\endcsname{0.08}
\expandafter\def\csname num@lz-TAN-2-x4-q25\endcsname{0.24}
\expandafter\def\csname num@lz-TAN-2-x4-q3\endcsname{0.26}
\expandafter\def\csname num@lz-TAN-2-x8-q25\endcsname{0.25}
\expandafter\def\csname num@lz-TAN-2-x8-q3\endcsname{0.27}
\expandafter\def\csname num@lz-TAN-3-x4-q25\endcsname{0.72}
\expandafter\def\csname num@lz-TAN-3-x4-q3\endcsname{0.75}
\expandafter\def\csname num@lz-TAN-3-x8-q25\endcsname{0.75}
\expandafter\def\csname num@lz-TAN-3-x8-q3\endcsname{0.78}
\expandafter\def\csname num@lz-TAN-4-x4-q25\endcsname{1.92}
\expandafter\def\csname num@lz-TAN-4-x4-q3\endcsname{2.05}
\expandafter\def\csname num@lz-TAN-4-x8-q25\endcsname{2.14}
\expandafter\def\csname num@lz-TAN-4-x8-q3\endcsname{2.18}
\expandafter\def\csname num@lz-TAN-5-x4-q25\endcsname{2.33}
\expandafter\def\csname num@lz-TAN-5-x8-q25\endcsname{3.28}
\expandafter\def\csname num@lz-V1-0-x4-q25\endcsname{0.28}
\expandafter\def\csname num@lz-V1-0-x4-q3\endcsname{2.15}
\expandafter\def\csname num@lz-V1-0-x8-q25\endcsname{0.44}
\expandafter\def\csname num@lz-V1-0-x8-q3\endcsname{4.78}
\expandafter\def\csname num@lz-V1-1-x4-q25\endcsname{0.40}
\expandafter\def\csname num@lz-V1-1-x4-q3\endcsname{0.41}
\expandafter\def\csname num@lz-V1-1-x8-q25\endcsname{0.45}
\expandafter\def\csname num@lz-V1-1-x8-q3\endcsname{0.58}
\expandafter\def\csname num@lz-V1-2-x4-q25\endcsname{0.61}
\expandafter\def\csname num@lz-V1-2-x4-q3\endcsname{0.58}
\expandafter\def\csname num@lz-V1-2-x8-q25\endcsname{0.70}
\expandafter\def\csname num@lz-V1-2-x8-q3\endcsname{0.65}
\expandafter\def\csname num@lz-V1-3-x4-q25\endcsname{1.09}
\expandafter\def\csname num@lz-V1-3-x4-q3\endcsname{1.10}
\expandafter\def\csname num@lz-V1-3-x8-q25\endcsname{1.21}
\expandafter\def\csname num@lz-V1-3-x8-q3\endcsname{1.18}
\expandafter\def\csname num@lz-V1-4-x4-q25\endcsname{2.40}
\expandafter\def\csname num@lz-V1-4-x4-q3\endcsname{2.52}
\expandafter\def\csname num@lz-V1-4-x8-q25\endcsname{2.67}
\expandafter\def\csname num@lz-V1-4-x8-q3\endcsname{2.70}
\expandafter\def\csname num@lz-V1-5-x4-q25\endcsname{3.34}
\expandafter\def\csname num@lz-V1-5-x8-q25\endcsname{4.84}
\expandafter\def\csname num@lz-MoMA-Tc-0-x4-q25\endcsname{0.04}
\expandafter\def\csname num@lz-MoMA-Tc-0-x4-q3\endcsname{0.00}
\expandafter\def\csname num@lz-MoMA-Tc-0-x8-q25\endcsname{0.09}
\expandafter\def\csname num@lz-MoMA-Tc-0-x8-q3\endcsname{0.00}
\expandafter\def\csname num@lz-MoMA-Tc-1-x4-q25\endcsname{0.05}
\expandafter\def\csname num@lz-MoMA-Tc-1-x4-q3\endcsname{0.06}
\expandafter\def\csname num@lz-MoMA-Tc-1-x8-q25\endcsname{0.06}
\expandafter\def\csname num@lz-MoMA-Tc-1-x8-q3\endcsname{0.07}
\expandafter\def\csname num@lz-MoMA-Tc-2-x4-q25\endcsname{0.14}
\expandafter\def\csname num@lz-MoMA-Tc-2-x4-q3\endcsname{0.17}
\expandafter\def\csname num@lz-MoMA-Tc-2-x8-q25\endcsname{0.17}
\expandafter\def\csname num@lz-MoMA-Tc-2-x8-q3\endcsname{0.20}
\expandafter\def\csname num@lz-MoMA-Tc-3-x4-q25\endcsname{0.34}
\expandafter\def\csname num@lz-MoMA-Tc-3-x4-q3\endcsname{0.39}
\expandafter\def\csname num@lz-MoMA-Tc-3-x8-q25\endcsname{0.41}
\expandafter\def\csname num@lz-MoMA-Tc-3-x8-q3\endcsname{0.46}
\expandafter\def\csname num@lz-MoMA-Tc-4-x4-q25\endcsname{0.91}
\expandafter\def\csname num@lz-MoMA-Tc-4-x4-q3\endcsname{0.80}
\expandafter\def\csname num@lz-MoMA-Tc-4-x8-q25\endcsname{1.12}
\expandafter\def\csname num@lz-MoMA-Tc-4-x8-q3\endcsname{1.03}
\expandafter\def\csname num@lz-MoMA-Tc-5-x4-q25\endcsname{1.32}
\expandafter\def\csname num@lz-MoMA-Tc-5-x8-q25\endcsname{2.00}
\expandafter\def\csname num@lz-V3m-0-x4-q25\endcsname{0.06}
\expandafter\def\csname num@lz-V3m-0-x4-q3\endcsname{0.00}
\expandafter\def\csname num@lz-V3m-0-x8-q25\endcsname{0.14}
\expandafter\def\csname num@lz-V3m-0-x8-q3\endcsname{0.00}
\expandafter\def\csname num@lz-V3m-1-x4-q25\endcsname{0.05}
\expandafter\def\csname num@lz-V3m-1-x4-q3\endcsname{0.06}
\expandafter\def\csname num@lz-V3m-1-x8-q25\endcsname{0.06}
\expandafter\def\csname num@lz-V3m-1-x8-q3\endcsname{0.07}
\expandafter\def\csname num@lz-V3m-2-x4-q25\endcsname{0.14}
\expandafter\def\csname num@lz-V3m-2-x4-q3\endcsname{0.17}
\expandafter\def\csname num@lz-V3m-2-x8-q25\endcsname{0.17}
\expandafter\def\csname num@lz-V3m-2-x8-q3\endcsname{0.20}
\expandafter\def\csname num@lz-V3m-3-x4-q25\endcsname{0.34}
\expandafter\def\csname num@lz-V3m-3-x4-q3\endcsname{0.39}
\expandafter\def\csname num@lz-V3m-3-x8-q25\endcsname{0.41}
\expandafter\def\csname num@lz-V3m-3-x8-q3\endcsname{0.46}
\expandafter\def\csname num@lz-V3m-4-x4-q25\endcsname{1.06}
\expandafter\def\csname num@lz-V3m-4-x4-q3\endcsname{1.00}
\expandafter\def\csname num@lz-V3m-4-x8-q25\endcsname{1.15}
\expandafter\def\csname num@lz-V3m-4-x8-q3\endcsname{1.06}
\expandafter\def\csname num@lz-V3m-5-x4-q25\endcsname{2.17}
\expandafter\def\csname num@lz-V3m-5-x8-q25\endcsname{3.21}
\expandafter\def\csname num@mem-bias-x8-q25\endcsname{0.22}
\expandafter\def\csname num@mem-bias-x8-q3\endcsname{0.43}
\expandafter\def\csname num@mem-full-q25\endcsname{224}
\expandafter\def\csname num@mem-full-q3\endcsname{441}
\expandafter\def\csname num@mem-qref-q25\endcsname{112}
\expandafter\def\csname num@mem-qref-q3\endcsname{288}
\expandafter\def\csname num@mem-x8-q25\endcsname{28}
\expandafter\def\csname num@mem-x8-q3\endcsname{55}
\expandafter\def\csname num@raw-max-q25\endcsname{4.3e-03}
\expandafter\def\csname num@raw-max-q3\endcsname{6.4e-03}
\expandafter\def\csname num@raw-med-q25\endcsname{9.3e-06}
\expandafter\def\csname num@raw-med-q3\endcsname{3.8e-06}
\expandafter\def\csname num@rho-gt1-x4-q25\endcsname{0.00}
\expandafter\def\csname num@rho-gt1-x4-q3\endcsname{0.00}
\expandafter\def\csname num@rho-gt1-x8-q25\endcsname{0.00}
\expandafter\def\csname num@rho-gt1-x8-q3\endcsname{0.00}
\expandafter\def\csname num@rho-gt2-x4-q25\endcsname{0.00}
\expandafter\def\csname num@rho-gt2-x4-q3\endcsname{0.00}
\expandafter\def\csname num@rho-gt2-x8-q25\endcsname{0.00}
\expandafter\def\csname num@rho-gt2-x8-q3\endcsname{0.00}
\expandafter\def\csname num@ro-SPm-0-x4-q25\endcsname{0.13}
\expandafter\def\csname num@ro-SPm-0-x4-q3\endcsname{0.03}
\expandafter\def\csname num@ro-SPm-0-x8-q25\endcsname{0.25}
\expandafter\def\csname num@ro-SPm-0-x8-q3\endcsname{0.04}
\expandafter\def\csname num@ro-SPm-1-x4-q25\endcsname{0.09}
\expandafter\def\csname num@ro-SPm-1-x4-q3\endcsname{0.10}
\expandafter\def\csname num@ro-SPm-1-x8-q25\endcsname{0.09}
\expandafter\def\csname num@ro-SPm-1-x8-q3\endcsname{0.11}
\expandafter\def\csname num@ro-SPm-2-x4-q25\endcsname{0.20}
\expandafter\def\csname num@ro-SPm-2-x4-q3\endcsname{0.21}
\expandafter\def\csname num@ro-SPm-2-x8-q25\endcsname{0.22}
\expandafter\def\csname num@ro-SPm-2-x8-q3\endcsname{0.23}
\expandafter\def\csname num@ro-SPm-3-x4-q25\endcsname{0.35}
\expandafter\def\csname num@ro-SPm-3-x4-q3\endcsname{0.36}
\expandafter\def\csname num@ro-SPm-3-x8-q25\endcsname{0.39}
\expandafter\def\csname num@ro-SPm-3-x8-q3\endcsname{0.40}
\expandafter\def\csname num@ro-SPm-4-x4-q25\endcsname{0.52}
\expandafter\def\csname num@ro-SPm-4-x4-q3\endcsname{0.50}
\expandafter\def\csname num@ro-SPm-4-x8-q25\endcsname{0.62}
\expandafter\def\csname num@ro-SPm-4-x8-q3\endcsname{0.61}
\expandafter\def\csname num@ro-SPm-5-x4-q25\endcsname{0.65}
\expandafter\def\csname num@ro-SPm-5-x8-q25\endcsname{0.86}
\expandafter\def\csname num@ro-TAN-0-x4-q25\endcsname{0.16}
\expandafter\def\csname num@ro-TAN-0-x4-q3\endcsname{0.05}
\expandafter\def\csname num@ro-TAN-0-x8-q25\endcsname{0.29}
\expandafter\def\csname num@ro-TAN-0-x8-q3\endcsname{0.05}
\expandafter\def\csname num@ro-TAN-1-x4-q25\endcsname{0.13}
\expandafter\def\csname num@ro-TAN-1-x4-q3\endcsname{0.14}
\expandafter\def\csname num@ro-TAN-1-x8-q25\endcsname{0.13}
\expandafter\def\csname num@ro-TAN-1-x8-q3\endcsname{0.14}
\expandafter\def\csname num@ro-TAN-2-x4-q25\endcsname{0.28}
\expandafter\def\csname num@ro-TAN-2-x4-q3\endcsname{0.29}
\expandafter\def\csname num@ro-TAN-2-x8-q25\endcsname{0.29}
\expandafter\def\csname num@ro-TAN-2-x8-q3\endcsname{0.30}
\expandafter\def\csname num@ro-TAN-3-x4-q25\endcsname{0.53}
\expandafter\def\csname num@ro-TAN-3-x4-q3\endcsname{0.52}
\expandafter\def\csname num@ro-TAN-3-x8-q25\endcsname{0.56}
\expandafter\def\csname num@ro-TAN-3-x8-q3\endcsname{0.55}
\expandafter\def\csname num@ro-TAN-4-x4-q25\endcsname{0.79}
\expandafter\def\csname num@ro-TAN-4-x4-q3\endcsname{0.78}
\expandafter\def\csname num@ro-TAN-4-x8-q25\endcsname{0.89}
\expandafter\def\csname num@ro-TAN-4-x8-q3\endcsname{0.87}
\expandafter\def\csname num@ro-TAN-5-x4-q25\endcsname{0.80}
\expandafter\def\csname num@ro-TAN-5-x8-q25\endcsname{1.00}
\expandafter\def\csname num@ro-V1-0-x4-q25\endcsname{0.32}
\expandafter\def\csname num@ro-V1-0-x4-q3\endcsname{1.60}
\expandafter\def\csname num@ro-V1-0-x8-q25\endcsname{0.44}
\expandafter\def\csname num@ro-V1-0-x8-q3\endcsname{2.86}
\expandafter\def\csname num@ro-V1-1-x4-q25\endcsname{0.33}
\expandafter\def\csname num@ro-V1-1-x4-q3\endcsname{0.35}
\expandafter\def\csname num@ro-V1-1-x8-q25\endcsname{0.36}
\expandafter\def\csname num@ro-V1-1-x8-q3\endcsname{0.41}
\expandafter\def\csname num@ro-V1-2-x4-q25\endcsname{0.42}
\expandafter\def\csname num@ro-V1-2-x4-q3\endcsname{0.41}
\expandafter\def\csname num@ro-V1-2-x8-q25\endcsname{0.45}
\expandafter\def\csname num@ro-V1-2-x8-q3\endcsname{0.44}
\expandafter\def\csname num@ro-V1-3-x4-q25\endcsname{0.63}
\expandafter\def\csname num@ro-V1-3-x4-q3\endcsname{0.60}
\expandafter\def\csname num@ro-V1-3-x8-q25\endcsname{0.67}
\expandafter\def\csname num@ro-V1-3-x8-q3\endcsname{0.63}
\expandafter\def\csname num@ro-V1-4-x4-q25\endcsname{0.89}
\expandafter\def\csname num@ro-V1-4-x4-q3\endcsname{0.84}
\expandafter\def\csname num@ro-V1-4-x8-q25\endcsname{0.99}
\expandafter\def\csname num@ro-V1-4-x8-q3\endcsname{0.93}
\expandafter\def\csname num@ro-V1-5-x4-q25\endcsname{0.89}
\expandafter\def\csname num@ro-V1-5-x8-q25\endcsname{1.07}
\expandafter\def\csname num@ro-MoMA-Tc-0-x4-q25\endcsname{0.13}
\expandafter\def\csname num@ro-MoMA-Tc-0-x4-q3\endcsname{0.03}
\expandafter\def\csname num@ro-MoMA-Tc-0-x8-q25\endcsname{0.25}
\expandafter\def\csname num@ro-MoMA-Tc-0-x8-q3\endcsname{0.04}
\expandafter\def\csname num@ro-MoMA-Tc-1-x4-q25\endcsname{0.09}
\expandafter\def\csname num@ro-MoMA-Tc-1-x4-q3\endcsname{0.10}
\expandafter\def\csname num@ro-MoMA-Tc-1-x8-q25\endcsname{0.09}
\expandafter\def\csname num@ro-MoMA-Tc-1-x8-q3\endcsname{0.11}
\expandafter\def\csname num@ro-MoMA-Tc-2-x4-q25\endcsname{0.20}
\expandafter\def\csname num@ro-MoMA-Tc-2-x4-q3\endcsname{0.21}
\expandafter\def\csname num@ro-MoMA-Tc-2-x8-q25\endcsname{0.22}
\expandafter\def\csname num@ro-MoMA-Tc-2-x8-q3\endcsname{0.23}
\expandafter\def\csname num@ro-MoMA-Tc-3-x4-q25\endcsname{0.36}
\expandafter\def\csname num@ro-MoMA-Tc-3-x4-q3\endcsname{0.37}
\expandafter\def\csname num@ro-MoMA-Tc-3-x8-q25\endcsname{0.40}
\expandafter\def\csname num@ro-MoMA-Tc-3-x8-q3\endcsname{0.41}
\expandafter\def\csname num@ro-MoMA-Tc-4-x4-q25\endcsname{0.52}
\expandafter\def\csname num@ro-MoMA-Tc-4-x4-q3\endcsname{0.51}
\expandafter\def\csname num@ro-MoMA-Tc-4-x8-q25\endcsname{0.62}
\expandafter\def\csname num@ro-MoMA-Tc-4-x8-q3\endcsname{0.61}
\expandafter\def\csname num@ro-MoMA-Tc-5-x4-q25\endcsname{0.65}
\expandafter\def\csname num@ro-MoMA-Tc-5-x8-q25\endcsname{0.87}
\expandafter\def\csname num@ro-V3m-0-x4-q25\endcsname{0.28}
\expandafter\def\csname num@ro-V3m-0-x4-q3\endcsname{0.03}
\expandafter\def\csname num@ro-V3m-0-x8-q25\endcsname{0.55}
\expandafter\def\csname num@ro-V3m-0-x8-q3\endcsname{0.04}
\expandafter\def\csname num@ro-V3m-1-x4-q25\endcsname{0.09}
\expandafter\def\csname num@ro-V3m-1-x4-q3\endcsname{0.10}
\expandafter\def\csname num@ro-V3m-1-x8-q25\endcsname{0.09}
\expandafter\def\csname num@ro-V3m-1-x8-q3\endcsname{0.11}
\expandafter\def\csname num@ro-V3m-2-x4-q25\endcsname{0.20}
\expandafter\def\csname num@ro-V3m-2-x4-q3\endcsname{0.21}
\expandafter\def\csname num@ro-V3m-2-x8-q25\endcsname{0.22}
\expandafter\def\csname num@ro-V3m-2-x8-q3\endcsname{0.23}
\expandafter\def\csname num@ro-V3m-3-x4-q25\endcsname{0.39}
\expandafter\def\csname num@ro-V3m-3-x4-q3\endcsname{0.40}
\expandafter\def\csname num@ro-V3m-3-x8-q25\endcsname{0.43}
\expandafter\def\csname num@ro-V3m-3-x8-q3\endcsname{0.43}
\expandafter\def\csname num@ro-V3m-4-x4-q25\endcsname{0.95}
\expandafter\def\csname num@ro-V3m-4-x4-q3\endcsname{0.90}
\expandafter\def\csname num@ro-V3m-4-x8-q25\endcsname{0.97}
\expandafter\def\csname num@ro-V3m-4-x8-q3\endcsname{0.95}
\expandafter\def\csname num@ro-V3m-5-x4-q25\endcsname{1.45}
\expandafter\def\csname num@ro-V3m-5-x8-q25\endcsname{2.05}
\expandafter\def\csname num@ro-mass-0-x4-q25\endcsname{0.17}
\expandafter\def\csname num@ro-mass-0-x4-q3\endcsname{0.32}
\expandafter\def\csname num@ro-mass-0-x8-q25\endcsname{0.09}
\expandafter\def\csname num@ro-mass-0-x8-q3\endcsname{0.29}
\expandafter\def\csname num@ro-mass-1-x4-q25\endcsname{0.34}
\expandafter\def\csname num@ro-mass-1-x4-q3\endcsname{0.18}
\expandafter\def\csname num@ro-mass-1-x8-q25\endcsname{0.28}
\expandafter\def\csname num@ro-mass-1-x8-q3\endcsname{0.12}
\expandafter\def\csname num@ro-mass-2-x4-q25\endcsname{0.39}
\expandafter\def\csname num@ro-mass-2-x4-q3\endcsname{0.36}
\expandafter\def\csname num@ro-mass-2-x8-q25\endcsname{0.48}
\expandafter\def\csname num@ro-mass-2-x8-q3\endcsname{0.41}
\expandafter\def\csname num@ro-mass-3-x4-q25\endcsname{0.09}
\expandafter\def\csname num@ro-mass-3-x4-q3\endcsname{0.13}
\expandafter\def\csname num@ro-mass-3-x8-q25\endcsname{0.14}
\expandafter\def\csname num@ro-mass-3-x8-q3\endcsname{0.18}
\expandafter\def\csname num@ro-mass-4-x4-q25\endcsname{0.01}
\expandafter\def\csname num@ro-mass-4-x4-q3\endcsname{0.01}
\expandafter\def\csname num@ro-mass-4-x8-q25\endcsname{0.01}
\expandafter\def\csname num@ro-mass-4-x8-q3\endcsname{0.01}
\expandafter\def\csname num@ro-mass-5-x4-q25\endcsname{0.01}
\expandafter\def\csname num@ro-mass-5-x4-q3\endcsname{0.00}
\expandafter\def\csname num@ro-mass-5-x8-q25\endcsname{0.01}
\expandafter\def\csname num@ro-mass-5-x8-q3\endcsname{0.00}
\expandafter\def\csname num@ro-masshi-x4-q25\endcsname{0.49}
\expandafter\def\csname num@ro-masshi-x4-q3\endcsname{0.50}
\expandafter\def\csname num@ro-masshi-x8-q25\endcsname{0.63}
\expandafter\def\csname num@ro-masshi-x8-q3\endcsname{0.60}
\expandafter\def\csname num@ro-rank1-x4-q25\endcsname{0.09}
\expandafter\def\csname num@ro-rank1-x4-q3\endcsname{0.45}
\expandafter\def\csname num@ro-rank1-x8-q25\endcsname{0.10}
\expandafter\def\csname num@ro-rank1-x8-q3\endcsname{0.37}
\expandafter\def\csname num@rq-AM-OMP-q25\endcsname{.032}
\expandafter\def\csname num@rq-AM-OMP-q25-agree\endcsname{0.944}
\expandafter\def\csname num@rq-AM-OMP-q25-ci\endcsname{[+0.00,+0.00]}
\expandafter\def\csname num@rq-AM-OMP-q25-lr\endcsname{+0.00}
\expandafter\def\csname num@rq-AM-OMP-q25-ratio\endcsname{1}
\expandafter\def\csname num@rq-AM-OMP-q3\endcsname{.052}
\expandafter\def\csname num@rq-AM-OMP-q3-agree\endcsname{0.933}
\expandafter\def\csname num@rq-AM-OMP-q3-ci\endcsname{[+0.00,+0.00]}
\expandafter\def\csname num@rq-AM-OMP-q3-lr\endcsname{+0.00}
\expandafter\def\csname num@rq-AM-OMP-q3-ratio\endcsname{1}
\expandafter\def\csname num@rq-ctx-q25\endcsname{.021}
\expandafter\def\csname num@rq-ctx-q25-agree\endcsname{0.978}
\expandafter\def\csname num@rq-ctx-q25-ci\endcsname{[-0.76,+0.27]}
\expandafter\def\csname num@rq-ctx-q25-lr\endcsname{-0.22}
\expandafter\def\csname num@rq-ctx-q25-ratio\endcsname{1}
\expandafter\def\csname num@rq-ctx-q3\endcsname{.034}
\expandafter\def\csname num@rq-ctx-q3-agree\endcsname{0.922}
\expandafter\def\csname num@rq-ctx-q3-ci\endcsname{[-0.73,+0.29]}
\expandafter\def\csname num@rq-ctx-q3-lr\endcsname{-0.22}
\expandafter\def\csname num@rq-ctx-q3-ratio\endcsname{2}
\expandafter\def\csname num@rq-held-q25\endcsname{.107}
\expandafter\def\csname num@rq-held-q25-agree\endcsname{0.878}
\expandafter\def\csname num@rq-held-q25-ci\endcsname{[+0.52,+1.54]}
\expandafter\def\csname num@rq-held-q25-lr\endcsname{+1.03}
\expandafter\def\csname num@rq-held-q25-ratio\endcsname{0}
\expandafter\def\csname num@rq-held-q3\endcsname{.144}
\expandafter\def\csname num@rq-held-q3-agree\endcsname{0.911}
\expandafter\def\csname num@rq-held-q3-ci\endcsname{[+1.13,+2.52]}
\expandafter\def\csname num@rq-held-q3-lr\endcsname{+1.81}
\expandafter\def\csname num@rq-held-q3-ratio\endcsname{0}
\expandafter\def\csname num@rq-held-vs-oself-q25\endcsname{+6.05}
\expandafter\def\csname num@rq-held-vs-oself-q25-ratio\endcsname{425}
\expandafter\def\csname num@rq-held-vs-oself-q3\endcsname{+5.78}
\expandafter\def\csname num@rq-held-vs-oself-q3-ratio\endcsname{323}
\expandafter\def\csname num@rq-heldm-q25\endcsname{.162}
\expandafter\def\csname num@rq-heldm-q25-agree\endcsname{0.856}
\expandafter\def\csname num@rq-heldm-q25-ci\endcsname{[+1.60,+2.47]}
\expandafter\def\csname num@rq-heldm-q25-lr\endcsname{+2.04}
\expandafter\def\csname num@rq-heldm-q25-ratio\endcsname{0}
\expandafter\def\csname num@rq-heldm-q3\endcsname{.217}
\expandafter\def\csname num@rq-heldm-q3-agree\endcsname{0.889}
\expandafter\def\csname num@rq-heldm-q3-ci\endcsname{[+1.23,+2.97]}
\expandafter\def\csname num@rq-heldm-q3-lr\endcsname{+2.06}
\expandafter\def\csname num@rq-heldm-q3-ratio\endcsname{0}
\expandafter\def\csname num@rq-nrows-q25\endcsname{453}
\expandafter\def\csname num@rq-nrows-q3\endcsname{259}
\expandafter\def\csname num@rq-oall-q25\endcsname{.0006}
\expandafter\def\csname num@rq-oall-q25-agree\endcsname{0.989}
\expandafter\def\csname num@rq-oall-q25-ci\endcsname{[-4.92,-3.32]}
\expandafter\def\csname num@rq-oall-q25-lr\endcsname{-4.10}
\expandafter\def\csname num@rq-oall-q25-ratio\endcsname{56}
\expandafter\def\csname num@rq-oall-q3\endcsname{.0007}
\expandafter\def\csname num@rq-oall-q3-agree\endcsname{1.000}
\expandafter\def\csname num@rq-oall-q3-ci\endcsname{[-4.40,-3.03]}
\expandafter\def\csname num@rq-oall-q3-lr\endcsname{-3.70}
\expandafter\def\csname num@rq-oall-q3-ratio\endcsname{78}
\expandafter\def\csname num@rq-oself-q25\endcsname{.0004}
\expandafter\def\csname num@rq-oself-q25-agree\endcsname{1.000}
\expandafter\def\csname num@rq-oself-q25-ci\endcsname{[-5.84,-4.23]}
\expandafter\def\csname num@rq-oself-q25-lr\endcsname{-5.02}
\expandafter\def\csname num@rq-oself-q25-ratio\endcsname{87}
\expandafter\def\csname num@rq-oself-q3\endcsname{.0005}
\expandafter\def\csname num@rq-oself-q3-agree\endcsname{0.989}
\expandafter\def\csname num@rq-oself-q3-ci\endcsname{[-4.83,-3.21]}
\expandafter\def\csname num@rq-oself-q3-lr\endcsname{-3.97}
\expandafter\def\csname num@rq-oself-q3-ratio\endcsname{103}
\expandafter\def\csname num@sw-AM:cal-32v1-q25\endcsname{+0.14}
\expandafter\def\csname num@sw-AM:cal-32v1-q25-ci\endcsname{[-0.30,+0.53]}
\expandafter\def\csname num@sw-AM:cal-32v1-q3\endcsname{+0.43}
\expandafter\def\csname num@sw-AM:cal-32v1-q3-ci\endcsname{[-0.04,+0.91]}
\expandafter\def\csname num@sw-AM:cal-8v1-q25\endcsname{+0.09}
\expandafter\def\csname num@sw-AM:cal-8v1-q25-ci\endcsname{[-0.42,+0.60]}
\expandafter\def\csname num@sw-AM:cal-8v1-q3\endcsname{+0.47}
\expandafter\def\csname num@sw-AM:cal-8v1-q3-ci\endcsname{[+0.03,+0.89]}
\expandafter\def\csname num@sw-AM:cal-S1-q25\endcsname{.024}
\expandafter\def\csname num@sw-AM:cal-S1-q3\endcsname{.047}
\expandafter\def\csname num@sw-AM:cal-S16-q25\endcsname{.033}
\expandafter\def\csname num@sw-AM:cal-S16-q3\endcsname{.096}
\expandafter\def\csname num@sw-AM:cal-S2-q25\endcsname{.044}
\expandafter\def\csname num@sw-AM:cal-S2-q3\endcsname{.099}
\expandafter\def\csname num@sw-AM:cal-S32-q25\endcsname{.029}
\expandafter\def\csname num@sw-AM:cal-S32-q3\endcsname{.060}
\expandafter\def\csname num@sw-AM:cal-S4-q25\endcsname{.037}
\expandafter\def\csname num@sw-AM:cal-S4-q3\endcsname{.047}
\expandafter\def\csname num@sw-AM:cal-S8-q25\endcsname{.030}
\expandafter\def\csname num@sw-AM:cal-S8-q3\endcsname{.154}
\expandafter\def\csname num@sw-SPm-32v1-q25\endcsname{+2.19}
\expandafter\def\csname num@sw-SPm-32v1-q25-ci\endcsname{[+1.68,+2.70]}
\expandafter\def\csname num@sw-SPm-32v1-q3\endcsname{+3.24}
\expandafter\def\csname num@sw-SPm-32v1-q3-ci\endcsname{[+2.38,+4.15]}
\expandafter\def\csname num@sw-SPm-8v1-q25\endcsname{+1.71}
\expandafter\def\csname num@sw-SPm-8v1-q25-ci\endcsname{[+1.18,+2.22]}
\expandafter\def\csname num@sw-SPm-8v1-q3\endcsname{+2.04}
\expandafter\def\csname num@sw-SPm-8v1-q3-ci\endcsname{[+1.20,+2.96]}
\expandafter\def\csname num@sw-SPm-S1-q25\endcsname{.040}
\expandafter\def\csname num@sw-SPm-S1-q3\endcsname{.064}
\expandafter\def\csname num@sw-SPm-S16-q25\endcsname{.313}
\expandafter\def\csname num@sw-SPm-S16-q3\endcsname{.336}
\expandafter\def\csname num@sw-SPm-S2-q25\endcsname{.098}
\expandafter\def\csname num@sw-SPm-S2-q3\endcsname{.158}
\expandafter\def\csname num@sw-SPm-S32-q25\endcsname{.358}
\expandafter\def\csname num@sw-SPm-S32-q3\endcsname{.439}
\expandafter\def\csname num@sw-SPm-S4-q25\endcsname{.214}
\expandafter\def\csname num@sw-SPm-S4-q3\endcsname{.245}
\expandafter\def\csname num@sw-SPm-S8-q25\endcsname{.316}
\expandafter\def\csname num@sw-SPm-S8-q3\endcsname{.327}

%% file: data/gen_formal_numbers.tex
\newif\ifofficialruns\officialrunstrue
\newif\iftimingruns\timingrunstrue
\newif\ifmergeruns\mergerunstrue
\newif\ifcalruns\calrunstrue
\newif\iffgruns\fgrunstrue
\newif\ifmkvruns\mkvrunstrue
\newif\ifmkdruns\mkdrunstrue
\expandafter\def\csname num@fm-acc16-q25-ExpAttn\endcsname{50.0}
\expandafter\def\csname num@fm-acc16-q25-H2O\endcsname{47.7}
\expandafter\def\csname num@fm-acc16-q25-InfiniPotV\endcsname{46.0}
\expandafter\def\csname num@fm-acc16-q25-KVzip\endcsname{45.3}
\expandafter\def\csname num@fm-acc16-q25-MoMA-S\endcsname{51.7}
\expandafter\def\csname num@fm-acc16-q25-MoMA-Tc\endcsname{51.3}
\expandafter\def\csname num@fm-acc16-q25-full\endcsname{51.7}
\expandafter\def\csname num@fm-acc16-q3-ExpAttn\endcsname{55.3}
\expandafter\def\csname num@fm-acc16-q3-H2O\endcsname{55.3}
\expandafter\def\csname num@fm-acc16-q3-InfiniPotV\endcsname{55.0}
\expandafter\def\csname num@fm-acc16-q3-KVzip\endcsname{54.0}
\expandafter\def\csname num@fm-acc16-q3-MoMA-S\endcsname{52.7}
\expandafter\def\csname num@fm-acc16-q3-MoMA-Tc\endcsname{53.7}
\expandafter\def\csname num@fm-acc16-q3-full\endcsname{57.3}
\expandafter\def\csname num@fm-allwin\endcsname{8}
\expandafter\def\csname num@fm-attn-llava-ea\endcsname{67}
\expandafter\def\csname num@fm-attn-llava-ent\endcsname{0.75}
\expandafter\def\csname num@fm-attn-llava-top\endcsname{91}
\expandafter\def\csname num@fm-attn-q25-ea\endcsname{67}
\expandafter\def\csname num@fm-attn-q25-ent\endcsname{0.75}
\expandafter\def\csname num@fm-attn-q25-top\endcsname{89}
\expandafter\def\csname num@fm-attn-q3-ea\endcsname{80}
\expandafter\def\csname num@fm-attn-q3-ent\endcsname{0.54}
\expandafter\def\csname num@fm-attn-q3-top\endcsname{93}
\expandafter\def\csname num@fm-build-llava-AM-HA\endcsname{4.14}
\expandafter\def\csname num@fm-build-llava-Expected\endcsname{0.01}
\expandafter\def\csname num@fm-build-llava-H2O-style\endcsname{0.00}
\expandafter\def\csname num@fm-build-llava-InfiniPot-V\endcsname{0.02}
\expandafter\def\csname num@fm-build-llava-K-norm\endcsname{0.01}
\expandafter\def\csname num@fm-build-llava-KIVI\endcsname{0.01}
\expandafter\def\csname num@fm-build-llava-KVzip\endcsname{0.00}
\expandafter\def\csname num@fm-build-llava-MoMA-S\endcsname{0.01}
\expandafter\def\csname num@fm-build-llava-SUB\endcsname{0.01}
\expandafter\def\csname num@fm-build-llava-SnapKV\endcsname{0.00}
\expandafter\def\csname num@fm-build-llava-StreamMem\endcsname{0.01}
\expandafter\def\csname num@fm-build-llava-MoMA-Tc\endcsname{0.35}
\expandafter\def\csname num@fm-build-q25-AM-HA\endcsname{2.75}
\expandafter\def\csname num@fm-build-q25-Expected\endcsname{0.01}
\expandafter\def\csname num@fm-build-q25-H2O-style\endcsname{0.00}
\expandafter\def\csname num@fm-build-q25-InfiniPot-V\endcsname{0.02}
\expandafter\def\csname num@fm-build-q25-K-norm\endcsname{0.00}
\expandafter\def\csname num@fm-build-q25-KIVI\endcsname{0.01}
\expandafter\def\csname num@fm-build-q25-KVzip\endcsname{0.00}
\expandafter\def\csname num@fm-build-q25-MoMA-S\endcsname{0.02}
\expandafter\def\csname num@fm-build-q25-SUB\endcsname{0.02}
\expandafter\def\csname num@fm-build-q25-SnapKV\endcsname{0.00}
\expandafter\def\csname num@fm-build-q25-StreamMem\endcsname{0.01}
\expandafter\def\csname num@fm-build-q25-MoMA-Tc\endcsname{0.30}
\expandafter\def\csname num@fm-build-q3-AM-HA\endcsname{5.42}
\expandafter\def\csname num@fm-build-q3-Expected\endcsname{0.01}
\expandafter\def\csname num@fm-build-q3-H2O-style\endcsname{0.00}
\expandafter\def\csname num@fm-build-q3-InfiniPot-V\endcsname{0.03}
\expandafter\def\csname num@fm-build-q3-K-norm\endcsname{0.01}
\expandafter\def\csname num@fm-build-q3-KIVI\endcsname{0.01}
\expandafter\def\csname num@fm-build-q3-KVzip\endcsname{0.00}
\expandafter\def\csname num@fm-build-q3-MoMA-S\endcsname{0.02}
\expandafter\def\csname num@fm-build-q3-SUB\endcsname{0.02}
\expandafter\def\csname num@fm-build-q3-SnapKV\endcsname{0.00}
\expandafter\def\csname num@fm-build-q3-StreamMem\endcsname{0.01}
\expandafter\def\csname num@fm-build-q3-MoMA-Tc\endcsname{0.45}
\expandafter\def\csname num@fm-cal-AM-maxchange\endcsname{102}
\expandafter\def\csname num@fm-cal-EAcal-maxchange\endcsname{5}
\expandafter\def\csname num@fm-cal-MoMA-Tc-maxchange\endcsname{4}
\expandafter\def\csname num@fm-cal-settings\endcsname{6}
\expandafter\def\csname num@fm-cal-MoMA-Tc-allwin\endcsname{6}
\expandafter\def\csname num@fm-fg-caption-ExpAttncalib-ex\endcsname{6}
\expandafter\def\csname num@fm-fg-caption-ExpAttncalib-pre\endcsname{9.6}
\expandafter\def\csname num@fm-fg-caption-ExpAttncalib-rl\endcsname{0.57}
\expandafter\def\csname num@fm-fg-caption-InfiniPotV-ex\endcsname{2}
\expandafter\def\csname num@fm-fg-caption-InfiniPotV-pre\endcsname{3.9}
\expandafter\def\csname num@fm-fg-caption-InfiniPotV-rl\endcsname{0.43}
\expandafter\def\csname num@fm-fg-caption-KIVI2bit-ex\endcsname{10}
\expandafter\def\csname num@fm-fg-caption-KIVI2bit-pre\endcsname{13.9}
\expandafter\def\csname num@fm-fg-caption-KIVI2bit-rl\endcsname{0.68}
\expandafter\def\csname num@fm-fg-caption-KVzip-ex\endcsname{0}
\expandafter\def\csname num@fm-fg-caption-KVzip-pre\endcsname{3.6}
\expandafter\def\csname num@fm-fg-caption-KVzip-rl\endcsname{0.41}
\expandafter\def\csname num@fm-fg-caption-ObsAttn-ex\endcsname{0}
\expandafter\def\csname num@fm-fg-caption-ObsAttn-pre\endcsname{3.6}
\expandafter\def\csname num@fm-fg-caption-ObsAttn-rl\endcsname{0.42}
\expandafter\def\csname num@fm-fg-caption-MoMA-S-ex\endcsname{8}
\expandafter\def\csname num@fm-fg-caption-MoMA-S-pre\endcsname{12.5}
\expandafter\def\csname num@fm-fg-caption-MoMA-S-rl\endcsname{0.63}
\expandafter\def\csname num@fm-fg-caption-MoMA-Tc-ex\endcsname{6}
\expandafter\def\csname num@fm-fg-caption-MoMA-Tc-pre\endcsname{13.5}
\expandafter\def\csname num@fm-fg-caption-MoMA-Tc-rl\endcsname{0.65}
\expandafter\def\csname num@fm-fg-caption-n\endcsname{50}
\expandafter\def\csname num@fm-fg-caption-raw-ex\endcsname{62}
\expandafter\def\csname num@fm-fg-caption-raw-pre\endcsname{27.0}
\expandafter\def\csname num@fm-fg-caption-raw-rl\endcsname{0.90}
\expandafter\def\csname num@fm-fg-caption-sel-premax\endcsname{3.9}
\expandafter\def\csname num@fm-fg-caption-sel-premin\endcsname{3.6}
\expandafter\def\csname num@fm-fg-open-ExpAttncalib-ex\endcsname{28}
\expandafter\def\csname num@fm-fg-open-ExpAttncalib-pre\endcsname{8.1}
\expandafter\def\csname num@fm-fg-open-ExpAttncalib-rl\endcsname{0.70}
\expandafter\def\csname num@fm-fg-open-InfiniPotV-ex\endcsname{14}
\expandafter\def\csname num@fm-fg-open-InfiniPotV-pre\endcsname{5.8}
\expandafter\def\csname num@fm-fg-open-InfiniPotV-rl\endcsname{0.56}
\expandafter\def\csname num@fm-fg-open-KIVI2bit-ex\endcsname{36}
\expandafter\def\csname num@fm-fg-open-KIVI2bit-pre\endcsname{8.8}
\expandafter\def\csname num@fm-fg-open-KIVI2bit-rl\endcsname{0.74}
\expandafter\def\csname num@fm-fg-open-KVzip-ex\endcsname{22}
\expandafter\def\csname num@fm-fg-open-KVzip-pre\endcsname{6.8}
\expandafter\def\csname num@fm-fg-open-KVzip-rl\endcsname{0.64}
\expandafter\def\csname num@fm-fg-open-ObsAttn-ex\endcsname{24}
\expandafter\def\csname num@fm-fg-open-ObsAttn-pre\endcsname{6.8}
\expandafter\def\csname num@fm-fg-open-ObsAttn-rl\endcsname{0.64}
\expandafter\def\csname num@fm-fg-open-MoMA-S-ex\endcsname{46}
\expandafter\def\csname num@fm-fg-open-MoMA-S-pre\endcsname{10.2}
\expandafter\def\csname num@fm-fg-open-MoMA-S-rl\endcsname{0.79}
\expandafter\def\csname num@fm-fg-open-MoMA-Tc-ex\endcsname{48}
\expandafter\def\csname num@fm-fg-open-MoMA-Tc-pre\endcsname{10.1}
\expandafter\def\csname num@fm-fg-open-MoMA-Tc-rl\endcsname{0.81}
\expandafter\def\csname num@fm-fg-open-n\endcsname{50}
\expandafter\def\csname num@fm-fg-open-raw-ex\endcsname{94}
\expandafter\def\csname num@fm-fg-open-raw-pre\endcsname{14.6}
\expandafter\def\csname num@fm-fg-open-raw-rl\endcsname{0.98}
\expandafter\def\csname num@fm-fullacc-ovo-llava\endcsname{43.5}
\expandafter\def\csname num@fm-fullacc-ovo-q25\endcsname{44.8}
\expandafter\def\csname num@fm-fullacc-ovo-q3\endcsname{40.5}
\expandafter\def\csname num@fm-fullacc-vmme-llava\endcsname{47.7}
\expandafter\def\csname num@fm-fullacc-vmme-q25\endcsname{51.7}
\expandafter\def\csname num@fm-fullacc-vmme-q3\endcsname{57.1}
\expandafter\def\csname num@fm-gen-q25-caption-x16-dlog\endcsname{+0.95}
\expandafter\def\csname num@fm-gen-q25-caption-x16-ea\endcsname{.0996}
\expandafter\def\csname num@fm-gen-q25-caption-x16-ratio\endcsname{2.1}
\expandafter\def\csname num@fm-gen-q25-caption-x16-MoMA-Tc\endcsname{.0465}
\expandafter\def\csname num@fm-gen-q25-caption-x8-dlog\endcsname{+0.84}
\expandafter\def\csname num@fm-gen-q25-caption-x8-ea\endcsname{.0533}
\expandafter\def\csname num@fm-gen-q25-caption-x8-ratio\endcsname{2.2}
\expandafter\def\csname num@fm-gen-q25-caption-x8-MoMA-Tc\endcsname{.0243}
\expandafter\def\csname num@fm-gen-q25-open-x8-dlog\endcsname{+0.42}
\expandafter\def\csname num@fm-gen-q25-open-x8-ea\endcsname{.0500}
\expandafter\def\csname num@fm-gen-q25-open-x8-ratio\endcsname{0.7}
\expandafter\def\csname num@fm-gen-q25-open-x8-MoMA-Tc\endcsname{.0689}
\expandafter\def\csname num@fm-gen-q3-caption-x16-dlog\endcsname{+0.63}
\expandafter\def\csname num@fm-gen-q3-caption-x16-ea\endcsname{.1863}
\expandafter\def\csname num@fm-gen-q3-caption-x16-ratio\endcsname{1.8}
\expandafter\def\csname num@fm-gen-q3-caption-x16-MoMA-Tc\endcsname{.1009}
\expandafter\def\csname num@fm-gen-q3-caption-x8-dlog\endcsname{+0.67}
\expandafter\def\csname num@fm-gen-q3-caption-x8-ea\endcsname{.1133}
\expandafter\def\csname num@fm-gen-q3-caption-x8-ratio\endcsname{2.3}
\expandafter\def\csname num@fm-gen-q3-caption-x8-MoMA-Tc\endcsname{.0498}
\expandafter\def\csname num@fm-gen-q3-open-x8-dlog\endcsname{+0.08}
\expandafter\def\csname num@fm-gen-q3-open-x8-ea\endcsname{.0470}
\expandafter\def\csname num@fm-gen-q3-open-x8-ratio\endcsname{1.0}
\expandafter\def\csname num@fm-gen-q3-open-x8-MoMA-Tc\endcsname{.0478}
\expandafter\def\csname num@fm-lowest\endcsname{10}
\expandafter\def\csname num@fm-lowest-dmean\endcsname{9}
\expandafter\def\csname num@fm-merge-llava-x4-TAN\endcsname{.0354}
\expandafter\def\csname num@fm-merge-llava-x4-TAN-red\endcsname{15}
\expandafter\def\csname num@fm-merge-llava-x4-V1\endcsname{.0431}
\expandafter\def\csname num@fm-merge-llava-x4-V1-red\endcsname{30}
\expandafter\def\csname num@fm-merge-llava-x4-MoMA-Tc\endcsname{.0300}
\expandafter\def\csname num@fm-merge-llava-x8-TAN\endcsname{.0620}
\expandafter\def\csname num@fm-merge-llava-x8-TAN-red\endcsname{10}
\expandafter\def\csname num@fm-merge-llava-x8-V1\endcsname{.0720}
\expandafter\def\csname num@fm-merge-llava-x8-V1-red\endcsname{22}
\expandafter\def\csname num@fm-merge-llava-x8-MoMA-Tc\endcsname{.0558}
\expandafter\def\csname num@fm-merge-q25-x4-TAN\endcsname{.0236}
\expandafter\def\csname num@fm-merge-q25-x4-TAN-red\endcsname{10}
\expandafter\def\csname num@fm-merge-q25-x4-V1\endcsname{.0311}
\expandafter\def\csname num@fm-merge-q25-x4-V1-red\endcsname{31}
\expandafter\def\csname num@fm-merge-q25-x4-MoMA-Tc\endcsname{.0214}
\expandafter\def\csname num@fm-merge-q25-x8-TAN\endcsname{.0568}
\expandafter\def\csname num@fm-merge-q25-x8-TAN-red\endcsname{14}
\expandafter\def\csname num@fm-merge-q25-x8-V1\endcsname{.0652}
\expandafter\def\csname num@fm-merge-q25-x8-V1-red\endcsname{25}
\expandafter\def\csname num@fm-merge-q25-x8-MoMA-Tc\endcsname{.0489}
\expandafter\def\csname num@fm-merge-q3-x4-TAN\endcsname{.0550}
\expandafter\def\csname num@fm-merge-q3-x4-TAN-red\endcsname{40}
\expandafter\def\csname num@fm-merge-q3-x4-V1\endcsname{.0778}
\expandafter\def\csname num@fm-merge-q3-x4-V1-red\endcsname{58}
\expandafter\def\csname num@fm-merge-q3-x4-MoMA-Tc\endcsname{.0330}
\expandafter\def\csname num@fm-merge-q3-x8-TAN\endcsname{.1017}
\expandafter\def\csname num@fm-merge-q3-x8-TAN-red\endcsname{22}
\expandafter\def\csname num@fm-merge-q3-x8-V1\endcsname{.1197}
\expandafter\def\csname num@fm-merge-q3-x8-V1-red\endcsname{33}
\expandafter\def\csname num@fm-merge-q3-x8-MoMA-Tc\endcsname{.0798}
\expandafter\def\csname num@fm-mkd-cols\endcsname{8}
\expandafter\def\csname num@fm-mkd-m10-MoMA-Tc-resolved\endcsname{8}
\expandafter\def\csname num@fm-mkd-m10-worse-v1\endcsname{7}
\expandafter\def\csname num@fm-mkd-m1m-better\endcsname{6}
\expandafter\def\csname num@fm-mkd-q25-euclid-x4-M10\endcsname{.0475}
\expandafter\def\csname num@fm-mkd-q25-euclid-x4-M1m\endcsname{.0356}
\expandafter\def\csname num@fm-mkd-q25-euclid-x4-MoMA-Tc\endcsname{.0187}
\expandafter\def\csname num@fm-mkd-q25-euclid-x8-M10\endcsname{.0734}
\expandafter\def\csname num@fm-mkd-q25-euclid-x8-M1m\endcsname{.0562}
\expandafter\def\csname num@fm-mkd-q25-euclid-x8-MoMA-Tc\endcsname{.0426}
\expandafter\def\csname num@fm-mkd-q25-kappa-x4-M10\endcsname{.0583}
\expandafter\def\csname num@fm-mkd-q25-kappa-x4-M1m\endcsname{.0385}
\expandafter\def\csname num@fm-mkd-q25-kappa-x4-MoMA-Tc\endcsname{.0231}
\expandafter\def\csname num@fm-mkd-q25-kappa-x8-M10\endcsname{.1007}
\expandafter\def\csname num@fm-mkd-q25-kappa-x8-M1m\endcsname{.1101}
\expandafter\def\csname num@fm-mkd-q25-kappa-x8-MoMA-Tc\endcsname{.0439}
\expandafter\def\csname num@fm-mkd-q3-euclid-x4-M10\endcsname{.0375}
\expandafter\def\csname num@fm-mkd-q3-euclid-x4-M1m\endcsname{.0251}
\expandafter\def\csname num@fm-mkd-q3-euclid-x4-MoMA-Tc\endcsname{.0130}
\expandafter\def\csname num@fm-mkd-q3-euclid-x8-M10\endcsname{.0890}
\expandafter\def\csname num@fm-mkd-q3-euclid-x8-M1m\endcsname{.0986}
\expandafter\def\csname num@fm-mkd-q3-euclid-x8-MoMA-Tc\endcsname{.0311}
\expandafter\def\csname num@fm-mkd-q3-kappa-x4-M10\endcsname{.0495}
\expandafter\def\csname num@fm-mkd-q3-kappa-x4-M1m\endcsname{.0268}
\expandafter\def\csname num@fm-mkd-q3-kappa-x4-MoMA-Tc\endcsname{.0134}
\expandafter\def\csname num@fm-mkd-q3-kappa-x8-M10\endcsname{.1265}
\expandafter\def\csname num@fm-mkd-q3-kappa-x8-M1m\endcsname{.0891}
\expandafter\def\csname num@fm-mkd-q3-kappa-x8-MoMA-Tc\endcsname{.0759}
\expandafter\def\csname num@fm-mkd-ratio-max\endcsname{3.7}
\expandafter\def\csname num@fm-mkd-ratio-min\endcsname{1.7}
\expandafter\def\csname num@fm-mkv-below-ea\endcsname{1}
\expandafter\def\csname num@fm-mkv-easel-above-ea\endcsname{12}
\expandafter\def\csname num@fm-mkv-q3-mkv-better\endcsname{1}
\expandafter\def\csname num@fm-mkv-ratio-max\endcsname{6.2}
\expandafter\def\csname num@fm-mkv-ratio-min\endcsname{1.2}
\expandafter\def\csname num@fm-mkv-settings\endcsname{12}
\expandafter\def\csname num@fm-mkv-MoMA-Tc-lower\endcsname{10}
\expandafter\def\csname num@fm-mkv-MoMA-Tcwins\endcsname{9}
\expandafter\def\csname num@fm-official\endcsname{official}
\expandafter\def\csname num@fm-ovo-llava-x4-am\endcsname{.0992}
\expandafter\def\csname num@fm-ovo-llava-x4-amdlog\endcsname{+0.59}
\expandafter\def\csname num@fm-ovo-llava-x4-best\endcsname{H2O-style (ObsAttn)}
\expandafter\def\csname num@fm-ovo-llava-x4-bestdlog\endcsname{+0.33}
\expandafter\def\csname num@fm-ovo-llava-x4-bestdmean\endcsname{resolved}
\expandafter\def\csname num@fm-ovo-llava-x4-bestkl\endcsname{.0730}
\expandafter\def\csname num@fm-ovo-llava-x4-red\endcsname{43}
\expandafter\def\csname num@fm-ovo-llava-x4-MoMA-Tc\endcsname{.0419}
\expandafter\def\csname num@fm-ovo-llava-x4-wins\endcsname{9/9}
\expandafter\def\csname num@fm-ovo-llava-x8-am\endcsname{.1439}
\expandafter\def\csname num@fm-ovo-llava-x8-amdlog\endcsname{+0.44}
\expandafter\def\csname num@fm-ovo-llava-x8-best\endcsname{KVzip}
\expandafter\def\csname num@fm-ovo-llava-x8-bestdlog\endcsname{+0.69}
\expandafter\def\csname num@fm-ovo-llava-x8-bestdmean\endcsname{resolved}
\expandafter\def\csname num@fm-ovo-llava-x8-bestkl\endcsname{.1449}
\expandafter\def\csname num@fm-ovo-llava-x8-red\endcsname{47}
\expandafter\def\csname num@fm-ovo-llava-x8-MoMA-Tc\endcsname{.0769}
\expandafter\def\csname num@fm-ovo-llava-x8-wins\endcsname{9/9}
\expandafter\def\csname num@fm-ovo-q25-x4-am\endcsname{.0489}
\expandafter\def\csname num@fm-ovo-q25-x4-amdlog\endcsname{+0.52}
\expandafter\def\csname num@fm-ovo-q25-x4-best\endcsname{H2O-style (ObsAttn)}
\expandafter\def\csname num@fm-ovo-q25-x4-bestdlog\endcsname{+0.60}
\expandafter\def\csname num@fm-ovo-q25-x4-bestdmean\endcsname{resolved}
\expandafter\def\csname num@fm-ovo-q25-x4-bestkl\endcsname{.0409}
\expandafter\def\csname num@fm-ovo-q25-x4-red\endcsname{42}
\expandafter\def\csname num@fm-ovo-q25-x4-MoMA-Tc\endcsname{.0236}
\expandafter\def\csname num@fm-ovo-q25-x4-wins\endcsname{9/9}
\expandafter\def\csname num@fm-ovo-q25-x8-am\endcsname{.1081}
\expandafter\def\csname num@fm-ovo-q25-x8-amdlog\endcsname{+0.59}
\expandafter\def\csname num@fm-ovo-q25-x8-best\endcsname{KVzip}
\expandafter\def\csname num@fm-ovo-q25-x8-bestdlog\endcsname{+0.84}
\expandafter\def\csname num@fm-ovo-q25-x8-bestdmean\endcsname{resolved}
\expandafter\def\csname num@fm-ovo-q25-x8-bestkl\endcsname{.0921}
\expandafter\def\csname num@fm-ovo-q25-x8-red\endcsname{36}
\expandafter\def\csname num@fm-ovo-q25-x8-MoMA-Tc\endcsname{.0590}
\expandafter\def\csname num@fm-ovo-q25-x8-wins\endcsname{9/9}
\expandafter\def\csname num@fm-ovo-q3-x4-am\endcsname{.0710}
\expandafter\def\csname num@fm-ovo-q3-x4-amdlog\endcsname{+0.25}
\expandafter\def\csname num@fm-ovo-q3-x4-best\endcsname{H2O-style (ObsAttn)}
\expandafter\def\csname num@fm-ovo-q3-x4-bestdlog\endcsname{+0.15}
\expandafter\def\csname num@fm-ovo-q3-x4-bestdmean\endcsname{resolved}
\expandafter\def\csname num@fm-ovo-q3-x4-bestkl\endcsname{.0645}
\expandafter\def\csname num@fm-ovo-q3-x4-red\endcsname{28}
\expandafter\def\csname num@fm-ovo-q3-x4-MoMA-Tc\endcsname{.0463}
\expandafter\def\csname num@fm-ovo-q3-x4-wins\endcsname{8/9}
\expandafter\def\csname num@fm-ovo-q3-x8-am\endcsname{.1450}
\expandafter\def\csname num@fm-ovo-q3-x8-amdlog\endcsname{+0.22}
\expandafter\def\csname num@fm-ovo-q3-x8-best\endcsname{KVzip}
\expandafter\def\csname num@fm-ovo-q3-x8-bestdlog\endcsname{+0.60}
\expandafter\def\csname num@fm-ovo-q3-x8-bestdmean\endcsname{resolved}
\expandafter\def\csname num@fm-ovo-q3-x8-bestkl\endcsname{.1425}
\expandafter\def\csname num@fm-ovo-q3-x8-red\endcsname{30}
\expandafter\def\csname num@fm-ovo-q3-x8-MoMA-Tc\endcsname{.0992}
\expandafter\def\csname num@fm-ovo-q3-x8-wins\endcsname{9/9}
\expandafter\def\csname num@fm-settings\endcsname{12}
\expandafter\def\csname num@fm-time-llava-AMHAofficial8192\endcsname{4.15}
\expandafter\def\csname num@fm-time-llava-ExpAttn\endcsname{0.08}
\expandafter\def\csname num@fm-time-llava-ExpAttncalib\endcsname{0.01}
\expandafter\def\csname num@fm-time-llava-InfiniPotV\endcsname{0.02}
\expandafter\def\csname num@fm-time-llava-KNorm\endcsname{0.01}
\expandafter\def\csname num@fm-time-llava-KVzip\endcsname{1.57}
\expandafter\def\csname num@fm-time-llava-ObsAttn\endcsname{1.18}
\expandafter\def\csname num@fm-time-llava-MoMA-S\endcsname{0.35}
\expandafter\def\csname num@fm-time-llava-SUB\endcsname{0.01}
\expandafter\def\csname num@fm-time-llava-SnapKV\endcsname{0.03}
\expandafter\def\csname num@fm-time-llava-StreamMem\endcsname{0.01}
\expandafter\def\csname num@fm-time-llava-TAN\endcsname{0.49}
\expandafter\def\csname num@fm-time-llava-V1\endcsname{0.49}
\expandafter\def\csname num@fm-time-llava-MoMA-Tc\endcsname{0.34}
\expandafter\def\csname num@fm-time-q25-AMHAofficial8192\endcsname{2.72}
\expandafter\def\csname num@fm-time-q25-ExpAttn\endcsname{0.06}
\expandafter\def\csname num@fm-time-q25-ExpAttncalib\endcsname{0.01}
\expandafter\def\csname num@fm-time-q25-InfiniPotV\endcsname{0.02}
\expandafter\def\csname num@fm-time-q25-KNorm\endcsname{0.00}
\expandafter\def\csname num@fm-time-q25-KVzip\endcsname{0.57}
\expandafter\def\csname num@fm-time-q25-ObsAttn\endcsname{0.52}
\expandafter\def\csname num@fm-time-q25-MoMA-S\endcsname{0.29}
\expandafter\def\csname num@fm-time-q25-SUB\endcsname{0.01}
\expandafter\def\csname num@fm-time-q25-SnapKV\endcsname{0.02}
\expandafter\def\csname num@fm-time-q25-StreamMem\endcsname{0.01}
\expandafter\def\csname num@fm-time-q25-TAN\endcsname{0.41}
\expandafter\def\csname num@fm-time-q25-V1\endcsname{0.42}
\expandafter\def\csname num@fm-time-q25-MoMA-Tc\endcsname{0.28}
\expandafter\def\csname num@fm-time-q3-AMHAofficial8192\endcsname{5.40}
\expandafter\def\csname num@fm-time-q3-ExpAttn\endcsname{0.10}
\expandafter\def\csname num@fm-time-q3-ExpAttncalib\endcsname{0.01}
\expandafter\def\csname num@fm-time-q3-InfiniPotV\endcsname{0.03}
\expandafter\def\csname num@fm-time-q3-KNorm\endcsname{0.01}
\expandafter\def\csname num@fm-time-q3-KVzip\endcsname{0.37}
\expandafter\def\csname num@fm-time-q3-ObsAttn\endcsname{0.65}
\expandafter\def\csname num@fm-time-q3-MoMA-S\endcsname{0.43}
\expandafter\def\csname num@fm-time-q3-SUB\endcsname{0.02}
\expandafter\def\csname num@fm-time-q3-SnapKV\endcsname{0.02}
\expandafter\def\csname num@fm-time-q3-StreamMem\endcsname{0.01}
\expandafter\def\csname num@fm-time-q3-TAN\endcsname{0.61}
\expandafter\def\csname num@fm-time-q3-V1\endcsname{0.61}
\expandafter\def\csname num@fm-time-q3-MoMA-Tc\endcsname{0.41}
\expandafter\def\csname num@fm-vmme-llava-x4-am\endcsname{.0297}
\expandafter\def\csname num@fm-vmme-llava-x4-amdlog\endcsname{-0.30}
\expandafter\def\csname num@fm-vmme-llava-x4-best\endcsname{H2O-style (ObsAttn)}
\expandafter\def\csname num@fm-vmme-llava-x4-bestdlog\endcsname{+0.13}
\expandafter\def\csname num@fm-vmme-llava-x4-bestdmean\endcsname{unresolved}
\expandafter\def\csname num@fm-vmme-llava-x4-bestkl\endcsname{.0356}
\expandafter\def\csname num@fm-vmme-llava-x4-red\endcsname{14}
\expandafter\def\csname num@fm-vmme-llava-x4-MoMA-Tc\endcsname{.0305}
\expandafter\def\csname num@fm-vmme-llava-x4-wins\endcsname{8/9}
\expandafter\def\csname num@fm-vmme-llava-x8-am\endcsname{.0531}
\expandafter\def\csname num@fm-vmme-llava-x8-amdlog\endcsname{-0.26}
\expandafter\def\csname num@fm-vmme-llava-x8-best\endcsname{Expected Attn., calibrated}
\expandafter\def\csname num@fm-vmme-llava-x8-bestdlog\endcsname{+0.34}
\expandafter\def\csname num@fm-vmme-llava-x8-bestdmean\endcsname{resolved}
\expandafter\def\csname num@fm-vmme-llava-x8-bestkl\endcsname{.0692}
\expandafter\def\csname num@fm-vmme-llava-x8-red\endcsname{20}
\expandafter\def\csname num@fm-vmme-llava-x8-MoMA-Tc\endcsname{.0553}
\expandafter\def\csname num@fm-vmme-llava-x8-wins\endcsname{9/9}
\expandafter\def\csname num@fm-vmme-q25-x4-am\endcsname{.0246}
\expandafter\def\csname num@fm-vmme-q25-x4-amdlog\endcsname{-0.15}
\expandafter\def\csname num@fm-vmme-q25-x4-best\endcsname{Expected Attn., calibrated}
\expandafter\def\csname num@fm-vmme-q25-x4-bestdlog\endcsname{+0.59}
\expandafter\def\csname num@fm-vmme-q25-x4-bestdmean\endcsname{resolved}
\expandafter\def\csname num@fm-vmme-q25-x4-bestkl\endcsname{.0296}
\expandafter\def\csname num@fm-vmme-q25-x4-red\endcsname{25}
\expandafter\def\csname num@fm-vmme-q25-x4-MoMA-Tc\endcsname{.0221}
\expandafter\def\csname num@fm-vmme-q25-x4-wins\endcsname{9/9}
\expandafter\def\csname num@fm-vmme-q25-x8-am\endcsname{.0401}
\expandafter\def\csname num@fm-vmme-q25-x8-amdlog\endcsname{-0.28}
\expandafter\def\csname num@fm-vmme-q25-x8-best\endcsname{Expected Attn., calibrated}
\expandafter\def\csname num@fm-vmme-q25-x8-bestdlog\endcsname{+0.73}
\expandafter\def\csname num@fm-vmme-q25-x8-bestdmean\endcsname{resolved}
\expandafter\def\csname num@fm-vmme-q25-x8-bestkl\endcsname{.0621}
\expandafter\def\csname num@fm-vmme-q25-x8-red\endcsname{22}
\expandafter\def\csname num@fm-vmme-q25-x8-MoMA-Tc\endcsname{.0482}
\expandafter\def\csname num@fm-vmme-q25-x8-wins\endcsname{9/9}
\expandafter\def\csname num@fm-vmme-q3-x4-am\endcsname{.0283}
\expandafter\def\csname num@fm-vmme-q3-x4-amdlog\endcsname{-0.11}
\expandafter\def\csname num@fm-vmme-q3-x4-best\endcsname{Expected Attn., calibrated}
\expandafter\def\csname num@fm-vmme-q3-x4-bestdlog\endcsname{-0.33}
\expandafter\def\csname num@fm-vmme-q3-x4-bestdmean\endcsname{reversed}
\expandafter\def\csname num@fm-vmme-q3-x4-bestkl\endcsname{.0234}
\expandafter\def\csname num@fm-vmme-q3-x4-red\endcsname{-41}
\expandafter\def\csname num@fm-vmme-q3-x4-MoMA-Tc\endcsname{.0330}
\expandafter\def\csname num@fm-vmme-q3-x4-wins\endcsname{6/9}
\expandafter\def\csname num@fm-vmme-q3-x8-am\endcsname{.0498}
\expandafter\def\csname num@fm-vmme-q3-x8-amdlog\endcsname{-0.34}
\expandafter\def\csname num@fm-vmme-q3-x8-best\endcsname{Expected Attn., calibrated}
\expandafter\def\csname num@fm-vmme-q3-x8-bestdlog\endcsname{-0.13}
\expandafter\def\csname num@fm-vmme-q3-x8-bestdmean\endcsname{reversed}
\expandafter\def\csname num@fm-vmme-q3-x8-bestkl\endcsname{.0562}
\expandafter\def\csname num@fm-vmme-q3-x8-red\endcsname{-43}
\expandafter\def\csname num@fm-vmme-q3-x8-MoMA-Tc\endcsname{.0806}
\expandafter\def\csname num@fm-vmme-q3-x8-wins\endcsname{6/9}

%% file: authors.tex
\newcommand{\MoMAAuthors}{%
  Xiongfeng Ying$^{1,*}$,\quad
  Guang Chen$^{1,*}$,\quad
  Yutao Rao$^{2}$,\quad
  Yiwen Ye$^{3}$,\\[2pt]
  Xiaohai Li$^{1}$,\quad
  Xiuheng Wang$^{1}$,\quad
  Zhanpeng Jin$^{1}$,\quad
  Yang Gao$^{1,\dagger}$\\[6pt]
  {\small
  $^{1}$School of Future Technology, South China University of Technology, Guangzhou, China\\
  $^{2}$Southeast University, Nanjing, China\\
  $^{3}$School of Computer Science and Engineering, Northwestern Polytechnical University, Xi'an, China}\\[5pt]
  {\footnotesize
  $^{*}$These authors contributed equally.\quad
  $^{\dagger}$Corresponding author: Yang Gao (\texttt{gaoyang2025@scut.edu.cn}).}%
}

\newcommand{\MoMAAuthorLine}{%
  Xiongfeng Ying$^{1,*}$, Guang Chen$^{1,*}$, Yutao Rao$^{2}$, Yiwen Ye$^{3}$,
  Xiaohai Li$^{1}$, Xiuheng Wang$^{1}$, Zhanpeng Jin$^{1}$, and Yang Gao$^{1,\dagger}$%
}

%% file: sec/0_abstract.tex
% \begin{abstract}
% Reusing a video's key-value (KV) cache allows a video-language model to answer multiple questions without re-encoding the video. Compressing the cache before future questions are known requires preserving how it responds to different queries. 
% However, compressing the cache via token selection, merging, or quantization inevitably degrades fidelity.
% We develop two one-shot moment-based merging methods, clipped Taylor (MoMA-Tc) and sigma-point (MoMA-S), to preserve how token groups respond to unseen queries. Both use attention-weighted moments around a precomputed query center to approximate each group's attention behavior, with stable readouts to avoid unreliable extrapolation. We measure how far compression shifts the model's answer distribution from that of the uncompressed cache. 
% Across three video-language models and two benchmarks, MoMA-Tc gives the smallest shift among token-selection and merging methods in 10 of 12 settings and the highest average agreement with the uncompressed cache's answers among the compared methods. On OVO-Bench, which was not used during method design, it reduces the shift by 28--43\% at $4\times$ compression across the three models compared with the strongest question-agnostic selector.
% \end{abstract}

\begin{abstract}
Video assistants often answer multiple questions about the same video, making it useful to retain the video's key-value (KV) cache. However, a long video's cache can be nearly as large as the model itself, e.g., 14.8 GB for 1024 frames at $448^2$ resolution on Qwen3-VL-8B, whose weights take about 17.5 GB.
Compressing the cache once for unknown future questions is challenging: token selection may discard information needed by later questions, while simple merging cannot adapt to how questions reweight tokens.
We propose MoMA (Moment Merging at a query Anchor), which approximates each merged group's attention mass and query-dependent output using attention-weighted moments around a query center calibrated on held-out videos. 
MoMA requires no per-video fitting and offers two bounded readouts: clipped Taylor (MoMA-Tc) and sigma-point (MoMA-S).
We evaluate MoMA on Qwen2.5-VL, Qwen3-VL, and LLaVA-OneVision with Video-MME and OVO-Bench at $4\times$ and $8\times$ compression.
MoMA-Tc achieves the lowest mean answer KL divergence among selection and merging methods in 10 of these 12 settings. On OVO-Bench at $4\times$, it reduces mean KL by 28-43\% relative to the strongest question-agnostic selector and outperforms per-video fitting with Attention Matching.
With 1024 frames on LVBench, MoMA-S at $8\times$ on $448^2$ inputs achieves 53.4\% accuracy versus 49.5\% for uncompressed $224^2$ inputs, while using a smaller stored KV prefix (2.82 versus 4.51 GB).
MoMA also combines with quantization: at roughly $8\times$ byte compression, 4-bit MoMA-S improves full-cache answer agreement from 88.4\% to 94.2\% compared with 2-bit quantization alone.
\end{abstract}

%% file: sec/1_intro.tex
\section{Introduction}
\label{sec:intro}

\begin{figure}[t]
  \centering
  \includegraphics[width=\linewidth]{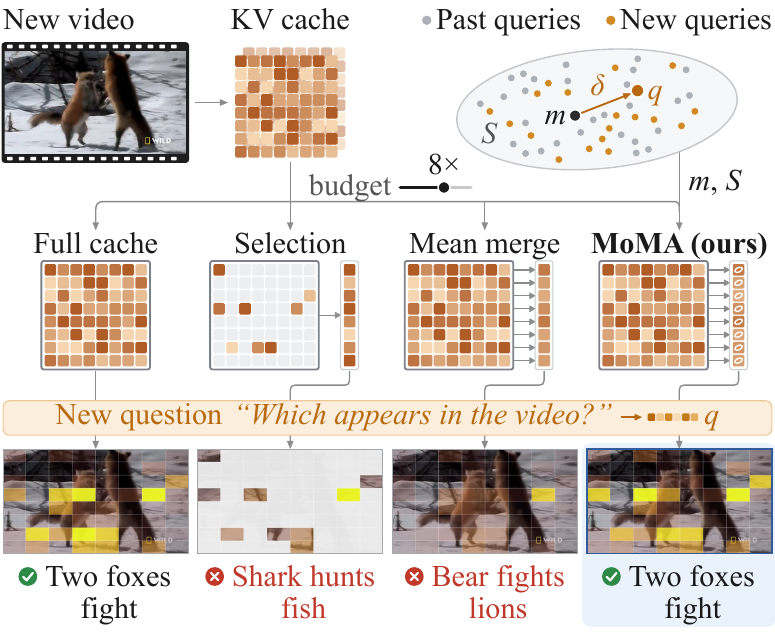}
  \caption{\textbf{One-shot compression for video question answering.} MoMA compresses the cache using the center $m$ and spread $S$ of past questions on other videos; $q$ is the query of a new question. Bottom: attention maps and answers at $8\times$ compression.}
  \label{fig:teaser}
\end{figure}

Video assistants are often asked several questions about the same long video, such as follow-ups on a recorded meeting, a lecture, or a camera feed~\cite{yang2025egolife,wang2025lvbench}.
Reusing the visual KV cache avoids repeated video encoding~\cite{di2025rekv,ning2025livevlm,yang2025streammem,liu2024cachegen,yao2025cacheblend}, but video KV caches are large~\cite{kim2025infinipotv,xiao2026mukv}, and retaining them for multiple videos consumes substantial GPU memory~\cite{kwon2023vllm}.
For example, a 1024-frame video at $448^2$ resolution gives Qwen3-VL-8B~\cite{qwen3vl} about 100K visual tokens, whose BF16 KV cache takes 14.8\,GB, close to the 17.5\,GB of the model weights.
A remedy is to compress each video's cache once after prefill and let later questions reuse the compressed cache (\cref{fig:teaser}).

Beyond systems efficiency, compressing before the question is known poses a representation challenge: a fixed-size cache should support downstream questions that may attend to different parts of the video.
Token selection~\cite{devoto2025expected,kim2025kvzip,li2024snapkv,zhang2023h2o} retains tokens expected to receive high attention, but may discard evidence needed by later questions.
Token merging~\cite{bolya2023tome,tian2025keepkv,wang2024kvmerger} combines similar entries and retains information from more tokens, but a merged entry returns the same value for every query and cannot reproduce how a query reweights the original tokens; corrections that let the output vary with the query are expanded only around the mean key~\cite{li2026momentkv}.
Attention reconstruction~\cite{zweiger2026am,peng2026grkv} fits compact entries to reproduce the attention outputs of reference queries, but solves an optimization for every video.

A merged visual cluster can respond differently to different queries. For a given query, the cluster's contribution to attention depends on two query-dependent quantities: the attention mass it attracts and the aggregated value it returns. Both vary smoothly with the query and can be locally approximated using low-order key-value moments. 
Within each attention head, question-token queries from different videos concentrate around a shared mean, which accounts for 60--71\% \% of their energy on videos not used to estimate it (\cref{supp:conc}). We therefore approximate the two quantities around this query center, estimated once from other videos.

\begin{figure*}[t]
  \centering
  \includegraphics[width=\textwidth]{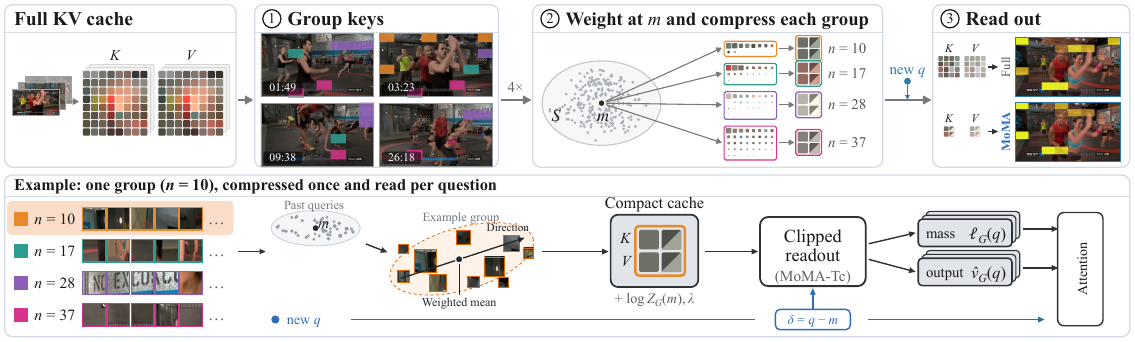}
  \caption{\textbf{Overview of MoMA.} Top: (1) visual keys are grouped by similarity; (2) each group is weighted at the center $m$ of past queries and stored as two slots in a compact cache, $4\times$ smaller than the full cache; (3) a new query $q$ reads the compact cache, giving attention close to that of the full cache. Bottom: one example group ($n=10$, highlighted), summarized by its weighted mean and main direction; per question, the clipped readout (MoMA-Tc) uses $\delta=q-m$ to estimate the group's attention mass and output. Qwen2.5-VL on Video-MME.}
  \label{fig:method}
\end{figure*}

We develop \textbf{MoMA} (\textbf{Mo}ment \textbf{M}erging at a query \textbf{A}nchor), which groups visual tokens with similar keys and summarizes each group using attention-weighted moments around a query anchor calibrated once per model on unrelated videos (\cref{fig:method}). The key mean and covariance capture how the group's attention mass changes with the query, while the key-value covariance captures the change in the output. MoMA computes these statistics in closed form, without per-video optimization. Because a Taylor expansion grows without bound far from the anchor, we introduce two bounded readouts of the same moments. \textbf{Clipped Taylor} (MoMA-Tc) keeps the quadratic mass correction and the linear output correction near the anchor, but along each stored direction lets the mass correction grow only linearly and caps the output correction beyond a fixed distance. \textbf{Sigma-point} (MoMA-S) replaces each group with a few ordinary KV entries placed at sigma points of the group's key distribution, whose additive biases restore the group's mass at the anchor; its output is a convex combination of these entries, so it stays bounded, and any attention kernel that supports additive biases can read it.

% \begin{figure}[t]
%   \centering
%   \includegraphics[width=\linewidth]{figs/fig_qs.pdf}
%   \caption{Every question token becomes a query vector. Queries of past questions on calibration videos (gray) give the center $m$ and covariance $S$; queries of new questions on unseen videos (blue) fall in the same region (Qwen2.5-VL, layer 20, 2D projection).}
%   \label{fig:querysource}
% \end{figure}

We evaluate MoMA on Qwen2.5-VL, Qwen3-VL, and LLaVA-OneVision with two multiple-choice benchmarks, Video-MME and OVO-Bench, measuring fidelity as the divergence between answer probabilities with compressed and full caches~\cite{dutta2024accuracy}. 
At $4\times$ and $8\times$ compression, MoMA-Tc achieves the lowest mean divergence among selection and merging methods in 10 of these 12 settings.
On OVO-Bench, whose videos and questions were not used during method design, MoMA-Tc reduces mean divergence by 28--43\% compared with the strongest question-agnostic selector at $4\times$ compression and outperforms per-video fitting with Attention Matching at both compression ratios. When the two Qwen models instead generate free-form answers and captions for the Video-MME test videos, MoMA's text is closer to that of the full-cache model than the text of the evaluated selectors. MoMA also combines with quantization: at roughly $8\times$ byte reduction, 4-bit MoMA-S reduces mean KL by 67--76\% compared with 2-bit quantization alone across all six model--benchmark settings. 

Our contributions are as follows:
\begin{enumerate}[leftmargin=*, nosep, topsep=2pt]
    \item  We analyze the limitations of conventional token averaging in one-shot KV cache compression, deriving error bounds that characterize its distortion of attention mass and loss of query-dependent outputs.
    \item We propose MoMA, a one-shot merging method that uses query-calibrated, attention-weighted moments to correct both the attention mass and the output of each merged group, without per-video fitting. With bounded readouts, MoMA-Tc lowers the mean KL of plain averaging by 22--33\% at $8\times$ on all three models at the same slot budget.
    \item We systematically evaluate MoMA across three video-language models and two benchmarks, achieving the lowest mean answer KL among selection and merging methods in 10 of 12 settings. Further experiments demonstrate its compatibility with quantization and analyze the roles of moment corrections and the conditions under which question-agnostic selection remains competitive.
\end{enumerate}

%% file: sec/2_related.tex
\section{Related Work}
\label{sec:related}
Compressing the KV cache of large models has been approached by reducing the number of entries through token selection, merging, and optimization-based reconstruction. Quantization such as KIVI and KVQuant \cite{liu2024kivi,hooper2024kvquant} instead lowers the precision of each entry; it is orthogonal to these approaches, and combining it with MoMA outperforms quantization alone at the same bytes (\cref{sec:res:combo}).

\noindent\textbf{KV selection.}
Most KV compression methods keep a subset of tokens~\cite{xiao2024streamingllm,feng2025adakv}. H2O, SnapKV, and KVzip score tokens by accumulated attention, attention from an observation window, and how well the context can be reconstructed, respectively \cite{zhang2023h2o,li2024snapkv,kim2025kvzip}; Expected Attention instead scores them by the attention of estimated future queries \cite{devoto2025expected}. KVzip and Expected Attention score tokens without the actual question, as in our setting. In our comparisons, Expected Attention uses the same query statistics as MoMA but scores and selects individual entries, whereas MoMA aggregates groups of tokens to estimate their attention mass and query-conditioned outputs.

\noindent\textbf{Token merging.}
Merging keeps information from removed tokens by combining them into fewer entries, within a layer or across layers~\cite{liu2024minicache}. Existing methods differ in what they preserve. ToMe adds a log-size term so that a merged token keeps the attention weight of the tokens it replaces \cite{bolya2023tome}; SelKV adds a bias computed from prefill attention statistics \cite{bouyahiaoui2026selkv}; KeepKV tracks merge counts and is exact for the current query \cite{tian2025keepkv}. KVMerger, D2O, and LOOK-M decide what to merge or keep by key similarity and observed attention \cite{wang2024kvmerger,wan2025d2o,wan2024lookm}. These methods restore the attention weight but return a single averaged value, so the output no longer changes with the question. MomentKV is the closest to ours: it summarizes the evicted tokens of each head into one entry whose output varies linearly with the query, expanded at their mean key with uniform weights \cite{li2026momentkv}. MoMA instead computes attention-weighted group moments around a calibrated query center, approximates both group attention mass and query-dependent output, and uses bounded readouts to limit extrapolation.

\noindent\textbf{Attention reconstruction.}
Another line fits compact entries to reproduce the original attention. Attention Matching fits keys, biases, and values of each video to the attention weights and outputs of reference queries \cite{zweiger2026am}; GRKV refits retained values to full-cache outputs by ridge regression, and WildCat selects weighted key coresets \cite{peng2026grkv,schroder2026wildcat}. Haverbeck et al.\ characterize how compressible a KV cache is through its query-response spectrum \cite{haverbeck2026risk}. These methods solve an optimization for each cache, whereas MoMA computes each group's entries in closed form.

\noindent\textbf{Video token reduction and KV compression.}
Video models offer further redundancy across frames. VisionZip removes visual tokens before they enter the language model \cite{yang2025visionzip}; FastV, VL-Cache, and DyCoke prune or merge tokens using attention during prefill or decoding \cite{chen2024fastv,tu2025vlcache,tao2025dycoke}, and PruneVid and FrameFusion merge similar tokens across frames and prune less important ones \cite{huang2025prunevid,fu2025framefusion}. 
We compare a video adaptation of VisionZip, FastVID~\cite{shen2026fastvid}, and frame subsampling at matched retained visual budgets (\cref{tab:input_side_full}).
Streaming methods compress while encoding under a memory limit: MovieChat merges similar frame tokens into a long-term memory, InfiniPot-V uses temporal redundancy and value norms, and StreamMem uses proxy-query attention with frame prototypes \cite{song2024moviechat,kim2025infinipotv,yang2025streammem}. Retrieval methods keep a video memory and fetch relevant parts once a question arrives \cite{di2025rekv,ning2025livevlm,xiao2026mukv}. Streaming lowers peak prefill memory, which our method does not; we instead compress once after the full prefill for reused caches, and evaluate InfiniPot-V and StreamMem in this setting.
In contrast to these lines of work, MoMA keeps the contribution of  visual token instead of dropping most of them, lets each merged group's attention mass and output change with the query instead of returning a fixed average, and computes its entries in closed form before any question arrives, without per-video optimization.

%% file: sec/3_lens.tex
\section{One-Shot Moment-Based Merging}
\label{sec:lens}
\label{sec:method}
MoMA compresses a video's visual KV cache once after prefill and reuses it for later questions (\cref{fig:method}).
% Standard token merging collapses each group into a static value that cannot adapt to different questions, while attention reconstruction requires costly per-video optimization. To preserve query-dependent outputs in closed form, we propose MoMA, which compresses a video's visual KV cache once after prefill so it can be reused for later questions (\cref{fig:overview}). 
MoMA groups visual tokens with similar keys and summarizes each group by attention-weighted moments around a query center calibrated on other videos. These moments approximate two query-dependent quantities: the attention mass assigned to the group and the value returned by it.
% Offline, we estimate a question-specific query center and covariance from query representations extracted from historical videos. 
% For a new video, we organize visual keys into clusters independently for each layer and KV head. Each cluster is then characterized by attention-weighted moments computed with respect to the calibrated query center, yielding a compact representation of the video.
We use two readouts of the same moments: MoMA-Tc limits the extrapolation of a Taylor approximation, while MoMA-S constructs ordinary KV entries with additive biases. The statistics are computed in closed form, without training or per-video fitting of attention outputs.
% Our method requires no training or per-video fitting of attention outputs.

\subsection{Problem Formulation}
\label{sec:method:ffn}
\noindent\textbf{Problem.}
After video prefill, the cache holds a key-value pair for every visual token in each layer and KV head.
We compress the visual entries once into a fixed slot budget and reuse the compressed cache for all later questions~\cite{kim2025kvzip,devoto2025expected,kim2025infinipotv,yang2025streammem}, leaving the text entries unchanged.
Compression may use the current video's KV entries and query statistics collected from other videos, but not the questions it will serve.
The goal is to approximate the full cache's attention output for every future query.

\begin{figure}[t]
  \centering
  % Single-column print layout: figures/fig_within_group_v3/print_column/eagle.pdf (9.14 bp text).
  \includegraphics[width=\linewidth]{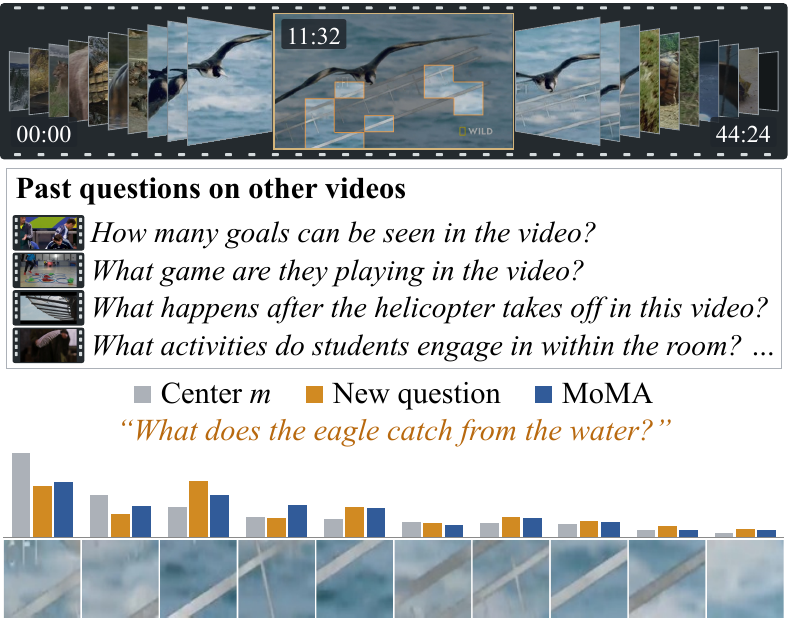}
     \caption{\textbf{Query-dependent attention within a token group.} Top: one token group (outlined) in a Video-MME frame, and past questions from other videos. Bottom: for each token (tile), its share of the group's attention at the center $m$ of past questions, under the new question, and under MoMA-Tc; MoMA-Tc tracks the new question. Qwen2.5-VL, layer 25, $8\times$ compression.}
  \label{fig:within_group}
\end{figure}

\noindent\textbf{What must a compressed group preserve?} 
% A group of visual tokens affects the answer through only two things: how much of the question's attention it draws, and what information it returns. Merging is faithful exactly when both survive, so these two quantities are the target of compression. Concretely, 
Consider one layer and KV head with key dimension $d$ and attention scale $s=d^{-1/2}$. For a query $q$, let $\mathcal I(q)$ be the set of visible KV entries. Standard softmax attention returns
\begin{equation}
 y(q)=\frac{\sum_{i\in\mathcal I(q)} e^{s\,q^\top k_i}v_i}{\sum_{i\in\mathcal I(q)} e^{s\,q^\top k_i}}.
 \label{eq:attn}
\end{equation}
Partition the visible entries into groups. For a group $G$, define its unnormalized attention mass $Z_G$, and its normalized output $v_G$,
\begin{equation}
  Z_G(q)=\sum_{i\in G} e^{s\,q^\top k_i},\; v_G(q)=\frac{1}{Z_G(q)}\sum_{i\in G} e^{s\,q^\top k_i}v_i .
 \label{eq:mass}
\end{equation}
The full output can then be written as $y(q)=\sum_G Z_G v_G/\sum_G Z_G$. Uncompressed entries are singleton groups, so this decomposition also includes the unchanged text cache.
It shows that reproducing both $Z_G(q)$ and $v_G(q)$ for every group is sufficient to reproduce the attention output. Both quantities depend on the query: it changes the mass assigned to the group and the relative weights of the values within it (\cref{fig:within_group}).

\noindent\textbf{Why is averaging insufficient?} Averaging treats a group as one entry, although a query can assign different weights to its members. The following special case shows when a single averaged entry is exact.
\begin{proposition}[Exact merging]
If\label{prop:exact} $k_i=k$ for all $i\in G$ and $|G|=n$, one entry with key $k$, value $n^{-1}\sum_{i\in G}v_i$, and additive logit bias $\log n$ reproduces $Z_G(q)$ and $v_G(q)$ for every $q$.
\end{proposition}
The bias $\log n$ accounts for the multiplicity of the original entries, as in proportional attention~\cite{bolya2023tome}. When the keys differ, however, a single averaged entry cannot in general reproduce the group's query-dependent mass or output. The error bound in \cref{prop:bound} separates these effects: the value-error bound is first order in the within-group key spread, whereas the mass-error bound is second order. This motivates grouping similar keys and correcting both quantities as the query changes.

\input{tables/formal_main}

\subsection{Query-Calibrated Moment Summarization}
\label{sec:method:center}
We approximate each group's mass and output around a reference query likely to be relevant to future questions. For each layer and KV head, we collect question-token queries from calibration videos, pool the query heads that share the KV head under grouped-query attention, and compute their mean $m$ and covariance $S$.
Expanding at $m$ places the approximation where future queries are expected: queries of new questions on unseen videos fall in the same region as the calibration queries, and $S$ describes their spread around it.
The same calibration is reused for new videos without using their downstream questions. Position re-anchoring and other calibration details are described in  \cref{supp:anchor,supp:impl}.

For group $G$, let $Z_G(m)=\sum_{i\in G}e^{s\,m^\top k_i}$, and $w_i=e^{s\,m^\top k_i}/Z_G(m)$. The weights $w_i$ describe how the reference query attends within the group. We use them to compute
\begin{equation}
\begin{aligned}
 \tilde k&=\textstyle\sum_{i\in G}w_i k_i, \qquad \tilde v=\sum_{i\in G}w_i v_i,\\
 \tilde\Sigma&=\textstyle\sum_{i\in G}w_i(k_i-\tilde k)(k_i-\tilde k)^\top,\\
 \tilde C&=\textstyle\sum_{i\in G}w_i(v_i-\tilde v)(k_i-\tilde k)^\top.
\end{aligned}
\label{eq:tilted-moments}
\end{equation}
Here $\tilde k$ and $\tilde v$ are the weighted means, $\tilde\Sigma$ is the key covariance, and $\tilde C$ is the value-key cross-covariance. 

These moments characterize local changes in the group contribution. At $q=m$, the gradient and Hessian of $\log Z_G$ are $s\tilde k$ and $s^2\tilde\Sigma$, respectively, and the Jacobian of $v_G$ is $s\tilde C$. Writing $\delta=q-m$ gives the identity
\begin{equation}
 \begin{aligned}
\log Z_G(q)&=\log Z_G(m)+s\,\delta^\top\tilde k\\
&\quad+\log\textstyle\sum_{i\in G}w_i e^{s\,\delta^\top(k_i-\tilde k)}.
\end{aligned}
 \label{eq:tilt}
\end{equation}
Expanding around $m$ yields
\begin{equation}
\begin{aligned}
 \log Z_G(m+\delta)&\approx\log Z_G(m)+s\,\delta^\top\tilde k+\tfrac{s^2}{2}\delta^\top\tilde\Sigma\delta,\\
 v_G(m+\delta)&\approx\tilde v+s\tilde C\delta.
\end{aligned}
\label{eq:center-expansion}
\end{equation}
Thus, the key covariance supplies a quadratic correction to the log-mass, while the cross-covariance supplies a linear correction to the output. As $\varepsilon_m=\max_i|s\,\delta^\top(k_i-\tilde k)|\to0$, the respective remainders are $O(\varepsilon_m^3)$ and $O(\tilde\eta\varepsilon_m^2)$, where $\tilde\eta=\max_i\|v_i-\tilde v\|$.

\begin{proposition}[Properties of centered merging]
\label{prop:center}
(i) For every query $q$, $\log Z_G(q)\ge s\,q^\top\tilde k+b$ where $b=\log Z_G(m)-s\,m^\top\tilde k$, with equality and equal gradient at $q=m$. (ii) Without rank truncation, the Taylor approximations in \cref{eq:center-expansion} reproduce the group's mass and output and their first derivatives at $q=m$. Consequently, they also reproduce the full attention output $y$ and its Jacobian at $q=m$ when the remaining entries are represented exactly.
\end{proposition}
The tangent logit is exact at the anchor and lower-bounds the true log-mass elsewhere. The local matching result assumes untruncated moments; the rank-$r$ representation below retains only selected directions. Proofs are in \cref{supp:proofs}.

\subsection{Stable Readouts}
\label{sec:method:readout}
\noindent\textbf{Low-rank moment representation.} Storing full covariance matrices for every group would be costly. We therefore retain rank-$r$ statistics in the calibrated query metric $W=(S+\gamma I)^{1/2}$, where $\gamma>0$ regularizes the covariance. Let $E$ contain the top-$r$ eigenvectors of the $w$-weighted covariance of $W(k_i-\tilde k)$, and let $\Lambda$ be the diagonal matrix of the corresponding eigenvalues. With $B=W^{-1}E$, $z_i=E^\top W(k_i-\tilde k)$, and $\alpha=\sum_i w_i(v_i-\tilde v)z_i^\top$, we approximate $\tilde\Sigma\approx B\Lambda B^\top$ and $\tilde C\approx\alpha B^\top$. For MoMA-Tc, the means $\tilde k,\tilde v$ and the $r$ column pairs of $B$ and $\alpha$ require vector storage equivalent to $1+r$ KV slots per group. MoMA-S converts the same statistics into $1+r$ ordinary KV entries with additive biases. Equal-slot comparisons exclude scalar metadata such as log-masses, eigenvalues, and biases; byte-level comparisons are reported in \cref{sec:protocol,supp:cost}. The Taylor terms in \cref{eq:center-expansion} can grow rapidly when a query is far from the anchor. We therefore use two readouts that limit extrapolation in different ways.

\noindent\textbf{Clipped Taylor readout (MoMA-Tc).} For $\delta=q-m$, let $B_j$ and $\alpha_j$ be the $j$-th columns of $B$ and $\alpha$, let $\lambda_j$ be the corresponding eigenvalue, and define $x_j=s\,\delta^\top B_j\sqrt{\lambda_j}$. MoMA-Tc computes the group log-mass $\ell_G$ and output $\hat v_G$ as
\begin{equation}
\begin{aligned}
 \ell_G(q)&=\log Z_G(m)+s\,\delta^\top\tilde k+\textstyle\sum_j h(x_j),\\
 \hat v_G(q)&=\tilde v+\textstyle\sum_j\alpha_j\,\operatorname{clip}(x_j,-1,1)/\sqrt{\lambda_j},
\end{aligned}
\label{eq:MoMA-Tc-readout}
\end{equation}
where $h(x)=\tfrac12x^2$ for $|x|\le1$ and $h(x)=|x|-\tfrac12$ otherwise. Directions with $\lambda_j=0$ contribute zero. For $|x_j|\le1$, the corrections equal the rank-$r$ Taylor terms. Outside this range, the log-mass correction grows linearly and the output correction remains bounded. At inference, the group enters the softmax with logit $\ell_G(q)$ and value $\hat v_G(q)$, alongside the remaining cache entries. This readout requires a custom attention kernel.

\noindent\textbf{Sigma-point readout (MoMA-S).} MoMA-S instead constructs $r+1$ ordinary KV entries with additive biases. Let $\zeta_j\in\mathbb R^r$, $j=1,\ldots,r+1$, be the vertices of a regular simplex with mean zero and covariance $I_r$, and let $\xi_j=\Lambda^{1/2}\zeta_j$. The synthetic entries are
\begin{equation}
\begin{aligned}
 k_j&=\tilde k+B\xi_j,\qquad v_j=\tilde v+\alpha\Lambda^{+}\xi_j,\\
 b_j&=\log Z_G(m)-\log(r{+}1)-s\,m^\top k_j,
\end{aligned}
\label{eq:MoMA-S}
\end{equation}
where $\Lambda^{+}$ is the pseudo-inverse of $\Lambda$. The biases give the entries the group's total mass at $m$, and the key and value offsets carry its retained moments. Unlike MoMA-Tc, these entries need no custom kernel: any softmax attention that supports additive biases can read them.

\begin{proposition}[Sigma-point merge]
\label{prop:MoMA-S}
At $q=m$, the MoMA-S entries reproduce $Z_G(m)$, $\tilde v$, the log-mass gradient $s\tilde k$, its rank-$r$ Hessian $s^2B\Lambda B^\top$, and the rank-$r$ output Jacobian $s\alpha B^\top$. For every $q$, their logits are affine in $q$ and their output is a convex combination of the $r+1$ synthetic values.
\end{proposition}
Thus MoMA-S bounds the group output by its synthetic values, while MoMA-Tc bounds the Taylor output correction. Neither bounds the approximation error for arbitrary queries, and the synthetic values need not lie in the convex hull of the original values (\cref{supp:spcounter}).

\subsection{Compression and Inference}
\label{sec:method:impl}
For each new video, the model first runs the full prefill, then groups and compresses the visual entries once for each layer and KV head; the text KV entries are kept uncompressed. For every later question, each decoder layer attends to the text cache and the compressed visual cache, through the MoMA-Tc readout or the biased MoMA-S entries. Implementation details are in \cref{sec:protocol,supp:impl}.

%% file: tables/formal_main.tex
\begin{table*}[t]
  \caption{\textbf{Comparison with question-agnostic compression methods.}
  Mean answer KL ($\downarrow$); Agr.\ and Acc.: agreement with the full-cache
  answer and accuracy (\%), averaged over the 12 settings.
  Bold: best among selection and merging.}
  \label{tab:formal}
  \centering
  \footnotesize
  \setlength{\tabcolsep}{3pt}
  \resizebox{\textwidth}{!}{%
\begin{tabular}{@{}l*{12}{r}rr@{}}
    \toprule
    & \multicolumn{6}{c}{Video-MME long}
    & \multicolumn{6}{c}{OVO-Bench}
    & \multicolumn{2}{c}{Avg.} \\
    \cmidrule(lr){2-7}
    \cmidrule(lr){8-13}
    \cmidrule(l){14-15}
    & \multicolumn{2}{c}{Qwen2.5-VL}
    & \multicolumn{2}{c}{Qwen3-VL}
    & \multicolumn{2}{c}{LLaVA-OV}
    & \multicolumn{2}{c}{Qwen2.5-VL}
    & \multicolumn{2}{c}{Qwen3-VL}
    & \multicolumn{2}{c}{LLaVA-OV}
    & & \\
    \cmidrule(lr){2-3}
    \cmidrule(lr){4-5}
    \cmidrule(lr){6-7}
    \cmidrule(lr){8-9}
    \cmidrule(lr){10-11}
    \cmidrule(lr){12-13}
    Method
    & $\times4$ & $\times8$
    & $\times4$ & $\times8$
    & $\times4$ & $\times8$
    & $\times4$ & $\times8$
    & $\times4$ & $\times8$
    & $\times4$ & $\times8$
    & Agr. & Acc. \\
    \midrule
    Full cache
    & -- & -- & -- & -- & -- & --
    & -- & -- & -- & -- & -- & --
    & 100 & 47.6 \\
    \midrule

    \multicolumn{15}{l}{\emph{Token selection}} \\
    Expected Attn., calibrated~\cite{devoto2025expected}
    & .0296 & .0621 & \textbf{.0234} & \textbf{.0562} & .0356 & .0692
    & .1005 & .1695 & .0730 & .1493 & .1193 & .2319
    & 85.4 & 48.0 \\
    H2O-style (ObsAttn)~\cite{zhang2023h2o}
    & .0338 & .0715 & .0308 & .0730 & .0356 & .0858
    & .0409 & .0954 & .0645 & .1583 & .0730 & .1710
    & 87.3 & 48.1 \\
    KVzip~\cite{kim2025kvzip}
    & .0357 & .0767 & .0445 & .0880 & .0481 & .0856
    & .0414 & .0921 & .0694 & .1425 & .0818 & .1449
    & 86.1 & 46.3 \\
    \midrule

    \multicolumn{15}{l}{\emph{Merging}} \\
    MomentKV, one-shot~\cite{li2026momentkv}
    & .0334 & .0667 & .0284 & .0735 & .0353 & .0785
    & .1469 & .2869 & .1153 & .2413 & .1255 & .2691
    & 84.5 & 48.6 \\
    KeepKV, one-shot~\cite{tian2025keepkv}
    & .0706 & .1114 & .0801 & .1187 & .0973 & .1594
    & .1225 & .2335 & .2009 & .3117 & .2305 & .3799
    & 81.7 & 47.7 \\
    \rowcolor{ourmethod} MoMA-Tc
    & \textbf{.0221} & \textbf{.0482} & .0330 & .0806
    & \textbf{.0305} & \textbf{.0553}
    & \textbf{.0236} & \textbf{.0590}
    & \textbf{.0463} & \textbf{.0992}
    & \textbf{.0419} & \textbf{.0769}
    & \textbf{89.6} & 47.8 \\
    \rowcolor{ourmethod} MoMA-S
    & .0243 & .0529 & .0382 & .0860 & .0324 & .0596
    & .0263 & .0633 & .0527 & .1087 & .0449 & .0832
    & 89.2 & 47.8 \\
    \midrule

    \multicolumn{15}{l}{\emph{Per-video fitting}} \\
    SnapKV + GRKV~\cite{peng2026grkv}
    & .0628 & .1088 & .0676 & .1196 & .0699 & .1408
    & .0928 & .1754 & .1503 & .3004 & .1690 & .3031
    & 83.1 & 47.7 \\
    AM-HA~\cite{zweiger2026am}
    & .0246 & .0401 & .0283 & .0498 & .0297 & .0531
    & .0489 & .1081 & .0710 & .1450 & .0992 & .1439
    & 88.3 & 47.6 \\
    \bottomrule
  \end{tabular}}
\end{table*}

%% file: sec/4_protocol.tex
\section{Experiments}
\label{sec:protocol}
We evaluate MoMA against selection, merging, and per-video fitting methods for reusable video KV caches. We then analyze its components and generalization to new questions, and examine long-video performance, computational cost, and compatibility with quantization.

\subsection{Experimental Setup}

\noindent\textbf{Models and data.}
We evaluate Qwen2.5-VL-7B, Qwen3-VL-8B, and LLaVA-OneVision-7B \cite{bai2025qwen25vl,qwen3vl,li2024llavaov} on Video-MME and OVO-Bench \cite{fu2025videomme,li2025ovobench}. For Video-MME, we use 300 long videos without subtitles, with 70 for development and 230 for testing; the test set contains 690 questions. For OVO-Bench, we use 536 backward-tracing questions from 262 videos. Neither OVO-Bench nor LLaVA-OneVision was used during method design. The Qwen models use $224^2$ frames, 128 on Video-MME and 64 on OVO-Bench; LLaVA-OneVision uses 32 frames at $384^2$ (\cref{supp:experiment-protocol}).

\noindent\textbf{Protocol.}
Each video's visual KV cache is compressed once after prefill, before any downstream question is known, and reused for all questions about that video; the text KV cache remains uncompressed. For each model, we calibrate the query mean and covariance per layer and KV head using question-token queries from 15 short Video-MME videos disjoint from the development and test sets. The same calibration is reused for both benchmarks.

\noindent\textbf{Baselines.}
All baselines are question-agnostic, compress the same prefilled visual cache, and use the same KV-slot budget. We group them into three groups. \emph{Selection}: H2O-style accumulated attention, SnapKV, KVzip, and Expected Attention \cite{zhang2023h2o,li2024snapkv,kim2025kvzip,devoto2025expected}, run through KVPress~\cite{devoto2025expected}; K-norm \cite{devoto2024knorm}, InfiniPot-V \cite{kim2025infinipotv}, and StreamMem \cite{yang2025streammem}; and uniform subsampling (SUB). We evaluate Expected Attention with both its own query estimate and MoMA's calibrated query mean and covariance. \emph{Merging}: MomentKV \cite{li2026momentkv} and KeepKV \cite{tian2025keepkv}, adapted to compress the visual cache once after prefill. 
\emph{Per-video fitting}: Attention Matching solver (AM-HA)~\cite{zweiger2026am}, which fits each video's compressed entries using 8192 reference queries per KV head from the calibration videos, and GRKV~\cite{peng2026grkv}, which refits the values retained by SnapKV by ridge regression.
KVzip omits context reconstruction, and StreamMem is reimplemented for this protocol; all adaptations are described in \cref{supp:baselines}.

\noindent\textbf{Budgets and metrics.}
Each layer and KV head has $N$ visual tokens, and every method keeps $N/F$ KV slots, with $F\in\{4,8,16\}$. MoMA stores each group of $2F$ tokens in two slots (rank $r=1$), plus one scalar bias per slot, which changes the stored bytes by under 1\%. Following \cite{dutta2024accuracy}, we measure fidelity as the KL divergence between the model's answer probabilities with the full and the compressed cache, and also report accuracy. Methods are compared by mean KL and by the per-question log ratio of KL, with 95\% confidence intervals from resampling videos; intervals containing zero are reported as unresolved (\cref{supp:experiment-protocol}).

%% file: sec/5_findings.tex
% \label{sec:findings}

\subsection{Main Results}
\label{sec:res:formal}
% MoMA-Tc has the lowest mean KL among selection and merging methods in 10 of the 12 settings (\cref{tab:formal}).

% \Cref{tab:formal} reports the mean KL of each method; lower is better. A star next to a selector means that, comparing question by question, MoMA-Tc has lower KL than that selector on typical questions, not just on average. MoMA-Tc has the lowest mean KL in \val{fm-lowest} of \val{fm-settings} settings, and in \val{fm-allwin} of them every selector carries a star. On Video-MME with Qwen2.5-VL, it lowers the best selector’s mean KL by \val{fm-vmme-q25-x4-red}\% at $\times4$ and \val{fm-vmme-q25-x8-red}\% at $\times8$. The baselines include Expected Attention with our anchor, so the gain does not come from calibration alone. The exception is Qwen3-VL on Video-MME, where calibrated Expected Attention has lower KL at both budgets; \cref{sec:res:attn} relates this to how concentrated Qwen3-VL’s attention is.

\noindent\textbf{Selection.}
\Cref{tab:formal} compares MoMA-Tc with the selection baselines on the test videos (three shown; all nine are in \cref{supp:formalfull}). In each setting, the strongest selector is the one with the lowest mean KL. MoMA-Tc achieves lower mean KL than every selector in \val{fm-lowest} of \val{fm-settings} settings, with the difference from the strongest selector resolved in \val{fm-lowest-dmean} settings. The mean per-question log-KL ratio favors MoMA-Tc over every selector in \val{fm-allwin} settings. The baselines include Expected Attention with the same query calibration as MoMA-Tc, indicating that calibration alone does not explain the observed advantage. On Video-MME with Qwen2.5-VL, MoMA-Tc lowers the strongest selector's mean KL by \val{fm-vmme-q25-x4-red}\% at $\times4$ and \val{fm-vmme-q25-x8-red}\% at $\times8$; in both settings, the strongest selector also has lower mean KL than both merging baselines.

On Video-MME with Qwen3-VL, calibrated Expected Attention has lower mean KL at both budgets (\cref{sec:res:attn}). Two other comparisons remain unresolved: on Video-MME with LLaVA-OneVision at $\times4$, MoMA-Tc has the lowest mean KL but is not resolved against \val{fm-vmme-llava-x4-best}; on OVO-Bench with Qwen3-VL at $\times4$, the log-KL comparison with H2O-style is unresolved.

Across the 12 settings, MoMA-Tc achieves the highest average agreement with the full cache among the methods in \cref{tab:formal} (89.6\%), while its average accuracy remains close to that of the full cache (47.8\% versus 47.6\%). Similar accuracy can mask changes in individual predictions; agreement captures answer changes, while KL measures shifts in answer probabilities~\cite{dutta2024accuracy}. Across the 156 compressed configurations, 67 exceed the full cache's accuracy, by up to 4.6 percentage points (\cref{tab:formalfull-acc}). These fidelity gains do not imply a consistent accuracy advantage over KV selection, including at $16\times$ compression (\cref{supp:high_compression}).

\noindent\textbf{Merging.} MoMA-Tc has lower mean KL than both published merging methods in 10 of the 12 settings. KeepKV~\cite{tian2025keepkv} has 1.5-5.5$\times$ the mean KL of MoMA-Tc, and the per-question log-KL comparison favors MoMA-Tc in every setting. MomentKV~\cite{li2026momentkv}, adapted to this one-shot protocol, has lower mean KL than MoMA-Tc only on Video-MME with Qwen3-VL; on OVO-Bench, its mean KL is 2.4--6.2$\times$ that of MoMA-Tc (paired comparison in \cref{tab:mkv}).
\ifmergeruns
With the same slot budget and Euclidean grouping, MoMA-Tc also reduces the mean KL of plain averaging with a $\log n$ bias by \val{fm-merge-llava-x8-V1-red}--\val{fm-merge-q3-x8-V1-red}\% at $\times8$ on all three models (\cref{tab:merge}).
\fi

\noindent\textbf{Per-video fitting.} AM-HA's reference queries come from the same calibration videos used to estimate MoMA's anchor. On Video-MME, the paired log-KL comparison favors AM-HA in 5 of the 6 settings, and its mean KL is lower at $\times8$ on all three models. On OVO-Bench, MoMA-Tc has lower mean KL on all three models at both budgets (\cref{tab:formal}). Using more reference queries can improve AM-HA's fidelity but increases its fitting cost (\cref{sec:supp_resolution}); MoMA-Tc requires no per-video fitting of attention outputs. GRKV~\cite{peng2026grkv}, which refits the values retained by SnapKV using ridge regression, has higher mean KL than MoMA-Tc in every setting.

\noindent\textbf{Input-side comparison.}
At matched target visual budgets, MoMA-Tc and calibrated Expected Attention retain higher accuracy than the evaluated input-side methods across both benchmarks and three compression ratios on Qwen2.5-VL (\cref{tab:input_side_full}). Unlike input-side reduction, both cache-side methods require full prefill before compression.

\subsection{Ablation and Mechanism Analysis}

\noindent\textbf{Mechanism tests.} \label{sec:method:pred}
Each of four checks changes one part of MoMA and keeps the rest fixed: (i)~the $\log n$ bias, (ii)~MoMA-Tc's two moment corrections, (iii)~grouping or readout, and (iv)~bounded versus plain Taylor readouts.

\noindent\textbf{Mass correction.}
\label{sec:res:rules}
With the groups and merged keys and values fixed, adding $\log n$ to merged entries reduces mean KL by $2.7\times$ on Qwen2.5-VL and $3.6\times$ on Qwen3-VL at $\times8$ (\cref{tab:bias}).

\input{tables/gen_factorial}

\noindent\textbf{Moment terms.}
\label{sec:res:terms}
To measure what each correction adds, we keep the groups, the two slots per group and the statistics fixed, and remove from MoMA-Tc's readout either the correction to the group's attention weight ($\tilde{\Sigma}$) or the correction to its output ($\tilde{C}$) (\cref{tab:terms}). Removing the second-order attention-weight term increases mean KL to $1.5$--$2.6\times$ its original value; removing the first-order output term increases it to $1.2$--$1.8\times$. Both differences are resolved in all 12 settings. The attention-weight correction has a larger effect, but neither term is redundant. Removing both leaves a tangent entry that does not use the second slot; at an equal budget, where a one-slot tangent merge forms twice as many groups, MoMA-Tc lowers its mean KL by 9--40\% on Video-MME across the three models and two compression ratios (\cref{tab:merge}).

\noindent\textbf{Grouping and readout.}
\label{sec:res:readout}
Grouping has a substantial effect: replacing temporal groups with groups of similar keys lowers KL for every readout  (the one-slot tangent merge: $.435$ to $.052$ at $\times8$ on Qwen2.5-VL), whereas grouping by the query metric is not consistently better than Euclidean grouping (\cref{tab:factorial} in the supplementary material). Fixed spatio-temporal windows are thus a poor merge unit for video KV entries.

\begin{figure}[t]
  \centering
  \includegraphics[width=0.45\textwidth]{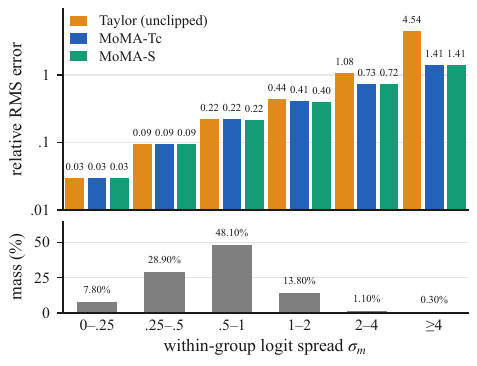}
\caption{\textbf{Readout error under different within-group logit spreads.}
Top: relative group-output error for three readouts using the same statistics. In the $\sigma_m \geq 4$ bin, the unclipped Taylor readout has $3.2\times$ the error of MoMA-Tc.
Bottom: share of video attention mass in each bin; groups with $\sigma_m \geq 2$ account for 1.4\% of the mass.
Results are from Qwen2.5-VL at $8\times$ compression on development videos, using query-metric grouping, with 16 tokens per group on average (\cref{tab:readout:x8}).}
\label{fig:readout}
\end{figure}

\noindent\textbf{Stable readout.}
With the same statistics in the same slots, the unclipped Taylor readout can fail badly (Euclidean groups on Qwen2.5-VL: mean KL $.915$, against $.042$ for MoMA-Tc; \cref{tab:factorial}), and its mean is dominated by a few questions. By the logit spread $\sigma_m(q,G)=\sqrt{\mathrm{Var}_{w_m}[s(q-m)^\top k]}$, the three readouts behave similarly for $\sigma_m<0.5$ and separate as it grows (\cref{fig:readout}). In a separate analysis of temporal two-token groups, only $26$--$49\%$ of attention mass has maximum deviation $\varepsilon_m<0.5$ (\cref{tab:conc}).
\ifmkdruns On the same groups and slots, MomentKV's first-order form~\cite{li2026momentkv} has \val{fm-mkd-ratio-min}--\val{fm-mkd-ratio-max}$\times$ MoMA-Tc's mean KL, above plain averaging with a $\log n$ bias in \val{fm-mkd-m10-worse-v1} of \val{fm-mkd-cols} (\cref{tab:mkvdiag}).\fi

% \begin{figure*}[t]
% \centering
% \includegraphics[width=\textwidth]{figs/fig_cases_v3.png}
% \caption{Two Video-MME test questions on Qwen3-VL at $\times4$. Rows: input frames (orange: key frame); the question's
% attention with the full cache; tokens kept by calibrated Expected Attention (gray: dropped). Tables: one method per
% class of \cref{tab:formal} (selection, merging, per-video fitting) and MoMA-Tc; green: the correct answer, which is
% also the full cache's; red: a changed answer; KL to the full cache. (a) Expected Attention drops most of the panda;
% it, MomentKV and AM-HA change the answer, while MoMA-Tc keeps it. (b) Expected Attention keeps the cat; MoMA-Tc
% changes the answer, while the other three keep it. The MomentKV and AM-HA rows come from the runs of
% \cref{tab:formal}, the other rows from the run that gives the maps.}
% \label{fig:qual}
% \end{figure*}

\subsection{Generalization and Further Analysis}

\noindent\textbf{Robustness to new questions.}
The anchor comes from Video-MME questions. On OVO-Bench, whose videos and questions were not used during method design, MoMA-Tc has lower mean KL than the strongest selector on all three models at $\times4$, with reductions of \val{fm-ovo-q25-x4-red}\%, \val{fm-ovo-q3-x4-red}\%, and \val{fm-ovo-llava-x4-red}\%, respectively. It also changes fewer answers: in five of the six OVO-Bench settings, 19--40\% fewer than the selector with the lowest KL (\cref{tab:formalfull-acc}). Expected Attention, the best selector on Video-MME, falls behind KVzip and H2O-style here. \ifcalruns Re-estimating the anchor from other Video-MME videos changes MoMA-Tc's mean KL by at most \val{fm-cal-MoMA-Tc-maxchange}\% (\cref{tab:calsens}). \fi

% \paragraph{Captioning and open-ended answers.}
% \label{sec:res:gen}
% Multiple-choice KL looks only at the answer letter. Captions and free-form answers use more of the video, so they show more clearly what compression loses. We test them on the first 100 test videos with both Qwen models (\cref{tab:gen}). For the caption ``Describe this video in detail,’’ the best selector has $\val{fm-gen-q25-caption-x8-ratio}\times$ and $\val{fm-gen-q3-caption-x8-ratio}\times$ the KL of MoMA-Tc at $\times8$. \iffgruns When each cache generates its own answer, MoMA-Tc’s outputs overlap more with the uncompressed model’s than any selector’s (ROUGE-L \val{fm-fg-caption-MoMA-Tc-rl} vs.\ ${\le}$\val{fm-fg-caption-ExpAttncalib-rl} for captions; \cref{tab:freegen}). \fi For short open answers, the two are close.

\noindent\textbf{Generated answers and video descriptions.}
\label{sec:res:gen}
For each test video, we pose its first question without the options and request a caption with ``Describe this video in detail.'' Each cache generates up to 32 tokens greedily, and we compare its text with that of the full cache (\cref{tab:freegen230}).
Both MoMA variants have higher ROUGE-L than the evaluated selectors in all four columns.

\begin{table}[t]
  \caption{\textbf{Fidelity of generated text.} Token ROUGE-L ($\uparrow$) against the full-cache output on the 230 Video-MME test videos at $8\times$ compression. EA: Expected Attention with our calibration; Raw: the uncompressed cache through our attention path. Bold: best compressed result.}
  \label{tab:freegen230}
  \centering
  \footnotesize
  \setlength{\tabcolsep}{3pt}
  \begin{tabular}{@{}lrrrr@{}}
    \toprule
    & \multicolumn{2}{c}{Qwen2.5-VL} & \multicolumn{2}{c}{Qwen3-VL} \\
    \cmidrule(lr){2-3}\cmidrule(l){4-5}
    Method & Open & Caption & Open & Caption \\
    \midrule
    Raw (no compression) & .952 & .922 & .925 & .915 \\
    \midrule
    EA (calib.) & .746 & .584 & .708 & .629 \\
    H2O-style & .658 & .421 & .675 & .595 \\
    KVzip & .650 & .414 & .670 & .579 \\
    InfiniPot-V & .629 & .423 & .676 & .611 \\
    \midrule
    \rowcolor{ourmethod} MoMA-Tc & \textbf{.801} & .659 & .715 & .702 \\
    \rowcolor{ourmethod} MoMA-S & \textbf{.801} & .644 & .719 & .709 \\
    \midrule
    AM-HA & .781 & \textbf{.682} & \textbf{.762} & \textbf{.793} \\
    \bottomrule
  \end{tabular}
\end{table}

\noindent\textbf{When does selection suffice?}
\label{sec:res:attn}
A question-agnostic selector works when the tokens a future question attends to can be predicted without the question. We measure this directly on the uncompressed model (\cref{tab:attn}): for each question we compare the share of its video attention held by its own top quarter of tokens with the share held by the top quarter of the Expected Attention score. On Qwen3-VL, attention is more concentrated (normalized entropy \val{fm-attn-q3-ent} versus \val{fm-attn-q25-ent} and \val{fm-attn-llava-ent}) and more predictable: the agnostic quarter holds \val{fm-attn-q3-ea}\% of a question's video attention, against \val{fm-attn-q25-ea}\% and \val{fm-attn-llava-ea}\% on the other models. This is the model on which Expected Attention matches or beats MoMA-Tc on Video-MME, an association across three models rather than a tested rule (\cref{supp:attn}). These observations suggest complementary limitations: selection may struggle when attention is diffuse or question dependent, whereas merging may incur larger errors when grouped keys are spread along directions in which queries vary.

\subsection{Efficiency and Extension}
\label{sec:res:combo}

\noindent\textbf{Long-video compression.}
On LVBench~\cite{wang2025lvbench}, MoMA-Tc has lower mean KL than both selectors at all three budgets (\cref{tab:lvbench_fidelity}).
With 1024 frames, MoMA-S at $\times8$ on $448^2$ inputs
exceeds Full at $224^2$ in accuracy (53.4\% versus 49.5\%)
with a smaller stored prefix KV cache
(2.82 versus 4.51\,GB).

\begin{table}[t]
  \caption{\textbf{LVBench results with Qwen3-VL-8B.}
  Top: 2048 frames at $224^2$; KL: mean answer KL;
  Agr.: full-cache answer agreement (\%);
  EA: calibrated Expected Attention.
  Bold: best in the top block.
  Bottom: 1024 frames; Res.: input resolution;
  KV: stored prefix including text, excluding model weights
  and workspace; decoding: 128 single-sequence autoregressive
  steps with a prebuilt cache.
  Accuracy and fidelity use 50 videos (753 questions);
  system measurements use a 10-video subset.}
  \label{tab:lvbench_fidelity}
  \centering
  \footnotesize
  \setlength{\tabcolsep}{2.5pt}

  % Upper panel: equally wide, centered numerical columns.
  \begin{tabularx}{\linewidth}
    {l*{6}{>{\centering\arraybackslash}X}}
    \toprule
    & \multicolumn{2}{c}{$\times4$}
    & \multicolumn{2}{c}{$\times8$}
    & \multicolumn{2}{c}{$\times16$} \\
    \cmidrule(lr){2-3}
    \cmidrule(lr){4-5}
    \cmidrule(l){6-7}
    Method & KL & Agr. & KL & Agr. & KL & Agr. \\
    \midrule
    EA (calib.)
      & .046 & \textbf{91.5}
      & .105 & 86.1
      & .184 & 78.5 \\
    InfiniPot-V
      & .051 & 87.3
      & .101 & 82.7
      & .169 & 80.1 \\
    \rowcolor{ourmethod}
    MoMA-Tc
      & \textbf{.035} & 90.2
      & \textbf{.079} & \textbf{87.6}
      & \textbf{.132} & \textbf{84.2} \\
  \end{tabularx}
  \par\nointerlineskip

  % Lower panel: independent columns, right-aligned numbers.
  \begin{tabularx}{\linewidth}
    {l*{3}{>{\raggedleft\arraybackslash}X}r}
    \midrule
    \multicolumn{5}{l}{\emph{1024 frames}} \\
    \midrule
    Method & Res. & Acc. (\%) & KV (GB) & Decode (tok/s) \\
    Full
      & $224^2$ & 49.5 & 4.51 & 40.1 \\
    Full
      & $448^2$ & 54.2 & 15.61 & 27.3 \\
    \rowcolor{ourmethod}
    MoMA-S ($\times8$)
      & $448^2$ & 53.4 & 2.82 & 38.2 \\
    \bottomrule
  \end{tabularx}
\end{table}

\noindent\textbf{Efficiency.}
At the largest input, MoMA-S at $\times8$ reduces stored prefix KV by $5.5\times$ and accelerates warm-cache decoding by $1.40\times$ (\cref{tab:lvbench_fidelity}).
Construction remains substantial: MoMA-Tc takes 32.9\,s at $\times8$ at this scale (\cref{tab:lvbench_scale}).

\noindent\textbf{Combination with quantization.}
% Quantization lowers the precision of each entry, and token reduction reduces the total number of entries. These two techniques can be used together (\cref{tab:quantsel}). MoMA-S merges token groups into compact entries, which allows us to balance merging error and quantization error. At roughly $\times 8$ stored-byte compression, MoMA-S with $\times 2$ token reduction and 4-bit quantization yields a mean KL of .0084-.0211. For comparison, 2-bit quantization alone gives .0354-.0816, and the combined approach improves average agreement from 88.4\% to 94.2\% (\cref{tab:combo}). On the first 100 Video-MME test videos, MoMA-S with $\times 4$ token reduction and 4-bit quantization attains a lower mean KL than 2-bit quantization alone across all six evaluated model-task settings, with roughly half the storage footprint.
At roughly $8\times$ stored-byte compression, combining $2\times$ token reduction with 4-bit MoMA-S entries improves average agreement from 88.4\% to 94.2\% over 2-bit quantization alone (\cref{tab:combo}); further comparisons appear in \cref{tab:quantsel}.

% \subsection{Failure Cases and Error Sources}

% To find where MoMA-Tc’s error comes from, we replace one part of its readout with the exact value computed from the original tokens. On 30 random test questions with Qwen3-VL at $\times4$, the exact attention weight lowers mean KL from $.055$ to $.022$, the exact output to $.027$, and both together to $.0007$, the numerical floor (\cref{supp:case}). Both parts contribute, and the attention weight contributes more.

%% file: tables/gen_factorial.tex
\begin{table}[t]
  \caption{\textbf{Ablation of the moment terms.} Mean answer KL ($\downarrow$) of the MoMA-Tc readout with (\checkmark) or without each correction, using the groups and statistics of one run. Q2.5: Qwen2.5-VL; Q3: Qwen3-VL; OV: LLaVA-OneVision.}
  \label{tab:terms}
  \centering
  \footnotesize
  \setlength{\tabcolsep}{2pt}
  \begin{tabular}{@{}cccccccccccccc@{}}
    \toprule
    & & \multicolumn{6}{c}{Video-MME} & \multicolumn{6}{c}{OVO-Bench} \\
    \cmidrule(lr){3-8}\cmidrule(l){9-14}
    & & \multicolumn{2}{c}{Q2.5} & \multicolumn{2}{c}{Q3} & \multicolumn{2}{c}{OV} & \multicolumn{2}{c}{Q2.5} & \multicolumn{2}{c}{Q3} & \multicolumn{2}{c}{OV} \\
    \cmidrule(lr){3-4}\cmidrule(lr){5-6}\cmidrule(lr){7-8}\cmidrule(lr){9-10}\cmidrule(lr){11-12}\cmidrule(l){13-14}
    $\tilde{\Sigma}$ & $\tilde{C}$ & $\times4$ & $\times8$ & $\times4$ & $\times8$ & $\times4$ & $\times8$ & $\times4$ & $\times8$ & $\times4$ & $\times8$ & $\times4$ & $\times8$ \\
    \midrule
    \rowcolor{ourmethod}
\checkmark & \checkmark
  & \textbf{.022} & \textbf{.050}
  & \textbf{.033} & \textbf{.081}
  & \textbf{.030} & \textbf{.056}
  & \textbf{.024} & \textbf{.059}
  & \textbf{.047} & \textbf{.099}
  & \textbf{.042} & \textbf{.077} \\
    \checkmark & -- & .030 & .059 & .059 & .102 & .040 & .070 & .034 & .077 & .071 & .131 & .058 & .105 \\
    -- & \checkmark & .050 & .081 & .086 & .134 & .055 & .085 & .048 & .099 & .105 & .189 & .085 & .138 \\
    -- & -- & .056 & .088 & .101 & .145 & .061 & .095 & .058 & .114 & .126 & .212 & .099 & .161 \\
    \bottomrule
  \end{tabular}
\end{table}

%% file: sec/6_conclusion.tex
% \section{Conclusion}
% \label{sec:conclusion}

% We introduce one-shot moment-based merging for reusable video KV caches. By characterizing group attention mass and query-dependent output through calibrated moments, we construct compact representations with clipped Taylor (MoMA-Tc) and sigma-point (MoMA-S) readouts without per-video output fitting. Across three video-language models and two benchmarks, MoMA-Tc achieves the lowest mean answer-position KL among the tested question-agnostic token-reduction methods in 10 of 12 equal-slot settings. Our results highlight the importance of mass correction and stable readout design, while clarifying the complementary roles of token selection and quantization.
\section{Conclusion}
\label{sec:conclusion}

We introduced MoMA, a one-shot method that compresses a video's visual KV cache before any question is known. MoMA groups similar tokens and uses query-calibrated moments to approximate each group's attention mass and output. Its two readouts, MoMA-Tc and MoMA-S, limit extrapolation without per-video fitting. Across three video-language models and two benchmarks, MoMA-Tc achieves the lowest mean divergence from full-cache answer probabilities among selection and merging methods in 10 of 12 settings. MoMA compresses the cache only after full video prefill and therefore does not reduce peak prefill memory. Its advantage over selection also varies across models and benchmarks. Future work could investigate how to extend moment-based merging to streaming video, where compression takes place during prefill under a memory budget.

%% file: sec/7_llm_statement.tex
\section*{LLM Usage Statement}
During the preparation of this work, the authors used Claude (Anthropic) and GPT (OpenAI) as assistive tools. The tools were used to generate code that the authors reviewed and adapted, and to assist with editing and refining author-written text, citations, figures, and analysis scripts. The tools were not used for data creation or for formulating research ideas, hypotheses, or conclusions. The authors designed and conducted the research, verified all outputs, and take full responsibility for the paper.

%% file: sec/X_suppl.tex
\supplementarytitle
\appendix
\setcounter{table}{0}\renewcommand{\thetable}{S\arabic{table}}\renewcommand{\theHtable}{S\arabic{table}}
\setcounter{figure}{0}\renewcommand{\thefigure}{S\arabic{figure}}\renewcommand{\theHfigure}{S\arabic{figure}}
\setcounter{equation}{0}\renewcommand{\theequation}{S\arabic{equation}}\renewcommand{\theHequation}{S\arabic{equation}}
\setcounter{proposition}{0}\renewcommand{\theproposition}{S\arabic{proposition}}\def\theHproposition{S\arabic{proposition}}
\setcounter{lemma}{0}\renewcommand{\thelemma}{S\arabic{lemma}}\def\theHlemma{S\arabic{lemma}}
\noindent\textbf{Supplement guide.} \cref{supp:proofs} gives proofs; \cref{supp:impl,supp:baselines}
specify implementation and baselines. \Cref{supp:formalfull} gives the full results of the main comparison and \cref{supp:attn} the attention-concentration measures. \Cref{supp:results} presents the query-concentration, bias, grouping-and-readout and readout-error tables, readout interventions, costs, numerical controls, and the input-resolution and long-video checks.

%=========================================================================
\section{Proofs}
\label{supp:proofs}

Throughout, $s=d^{-1/2}$, $a_i(q)=s\,q^\top k_i$, and for a group $G$ the mass and local output are
$Z_G=\sum_{i\in G}e^{a_i}$ and $v_G=Z_G^{-1}\sum_{i\in G}e^{a_i}v_i$ (\cref{eq:mass}).

\subsection{Approximate merging around $q=0$}
\label{sec:method:approx}

For a group with distinct keys let $\mu_k,\mu_v$ be the mean key and value,
$\Sigma_k=\frac1n\sum_i(k_i-\mu_k)(k_i-\mu_k)^\top$, $C_{vk}=\frac1n\sum_i(v_i-\mu_v)(k_i-\mu_k)^\top$, and
$u_i(q)=s\,q^\top(k_i-\mu_k)$. Then exactly
\begin{equation}
  \log Z_G(q)=\log n+s\,q^\top\mu_k+\log\tfrac1n\textstyle\sum_{i}e^{u_i(q)} .
  \label{eq:logz}
\end{equation}

\begin{proposition}[Mass deficit and local expansion]
\label{prop:expand}
Let $\varepsilon=\max_i|u_i|$ and $\eta=\max_i\|v_i-\mu_v\|$.
(i) Plain averaging with bias $\log n$ never overestimates the mass:
$0\le\log Z_G-\log n-s\,q^\top\mu_k\le\log\cosh\varepsilon$.
(ii) As $\varepsilon\to0$, $\log Z_G(q)=\log n+s\,q^\top\mu_k+\tfrac{s^2}{2}q^\top\Sigma_kq+O(\varepsilon^3)$.
(iii) As $\varepsilon\to0$, $v_G(q)=\mu_v+s\,C_{vk}q+O(\eta\varepsilon^2)$.
\end{proposition}
Keeping the quadratic term of (ii) and the value correction of (iii) gives the second-order Taylor readout.
The next result bounds the effect of plain averaging on a single attention output; it is not a bound on the
network's output distribution.

\begin{proposition}[Error of plain averaging in one attention output]
\label{prop:bound}
Let every group satisfy $\|k_i-\mu_k\|\le r_k$ and $\|v_i-\mu_v\|\le\eta$, let $\|q\|\le Q$ and
$\varepsilon=sQr_k$, and let $R_v=\max_G\|\mu_v^G-c\|$ for any fixed vector $c$. Then
\begin{equation}
  \begin{split}
  \|y(q)-\hat y(q)\|\le{}&\eta\min\!\big(1,2\tanh\tfrac{\varepsilon}{2}\big)\\
   &+R_v\cdot 2\tanh\!\big(\tfrac14\log\cosh\varepsilon\big),
  \end{split}
  \label{eq:bound}
\end{equation}
which is at most $\eta\varepsilon+\tfrac14R_v\varepsilon^2$ and equals $0$ at $\varepsilon=0$.
\end{proposition}
The value term is first order in the key spread and the mass term second order: restoring multiplicity
alone does not recover query-dependent variation within a group.

\subsection{Partition identity}
For any partition $\{G\}$ of the cached pairs,
$\sum_ie^{a_i}v_i=\sum_G\sum_{i\in G}e^{a_i}v_i=\sum_GZ_Gv_G$ and $\sum_ie^{a_i}=\sum_GZ_G$, hence
$y(q)=\sum_GZ_Gv_G/\sum_GZ_G$. Uncompressed tokens are groups of size one, so the identity also covers the
mixture of compressed video groups and raw text tokens. \qed

\subsection{Proof of \cref{prop:exact}}
If $k_i=k$ for $i\in G$, then $a_i=s\,q^\top k$ for all $i\in G$, so $Z_G=n\,e^{s\,q^\top k}=e^{s\,q^\top k+\log n}$
and $v_G=\frac{e^{s\,q^\top k}\sum_iv_i}{n\,e^{s\,q^\top k}}=\bar v$. A single entry $(k,\bar v)$ with bias
$\log n$ has mass $e^{s\,q^\top k+\log n}=Z_G$ and local output $\bar v$, for every $q$. \qed

\subsection{Proof of \cref{prop:expand}}
Write $k_i=\mu_k+\Delta k_i$; then $a_i=s\,q^\top\mu_k+u_i$ with $u_i=s\,q^\top\Delta k_i$ and
$\frac1n\sum_iu_i=0$, which gives \cref{eq:logz}.

\emph{(i)} By convexity of $\exp$, $\frac1n\sum_ie^{u_i}\ge e^{\frac1n\sum_iu_i}=1$. For the upper bound, every
$u\in[-\varepsilon,\varepsilon]$ satisfies $e^u\le\cosh\varepsilon+\frac{u}{\varepsilon}\sinh\varepsilon$ (the
chord of a convex function), and averaging with $\frac1n\sum_iu_i=0$ gives $\frac1n\sum_ie^{u_i}\le\cosh\varepsilon$.

\emph{(ii)} Let $U$ be uniform over $\{u_i\}$. Its cumulant generating function at $1$ is
$\log\mathbb E e^{U}=\kappa_1+\frac{\kappa_2}{2}+\frac{\kappa_3}{6}+\dots$ with $\kappa_1=\mathbb EU=0$ and
$\kappa_2=\mathrm{Var}\,U=\frac1n\sum_iu_i^2=s^2q^\top\Sigma_kq$; since $|U|\le\varepsilon$, the remainder is
$O(\varepsilon^3)$.

\emph{(iii)} With $v_i=\mu_v+\Delta v_i$ and $\frac1n\sum_i\Delta v_i=0$,
\begin{equation*}
  v_G-\mu_v=\frac{\frac1n\sum_ie^{u_i}\Delta v_i}{\frac1n\sum_ie^{u_i}}
  =\frac{\frac1n\sum_i(1+u_i+r_i)\Delta v_i}{1+\frac1n\sum_i(u_i+r_i)},
\end{equation*}
where $|r_i|=|e^{u_i}-1-u_i|\le\frac{\varepsilon^2}{2}e^{\varepsilon}$. The numerator is
$\frac1n\sum_iu_i\Delta v_i+O(\eta\varepsilon^2)=s\,C_{vk}q+O(\eta\varepsilon^2)$ and the denominator is
$1+O(\varepsilon^2)$, so $v_G=\mu_v+s\,C_{vk}q+O(\eta\varepsilon^2)$. \qed

\subsection{A likelihood-ratio lemma}
\begin{lemma}
\label{lem:ratio}
Let $p,\hat p$ be distributions on a finite set with $p_i=\hat p_i\rho_i$, and let
$\max_i\rho_i/\min_i\rho_i\le R$. Then $\|p-\hat p\|_1\le2\tanh(\frac14\log R)$.
\end{lemma}
\begin{proof}
If $R=1$, all $\rho_i$ are equal to $1$ and $p=\hat p$, matching $\tanh0=0$. Otherwise,
since $\sum_i\hat p_i\rho_i=1$, the ratios satisfy $L\le1\le U$ with $L=\min\rho$, $U=\max\rho\le RL$.
Let $A=\{i:\rho_i>1\}$ and $\pi=\hat p(A)$. The total variation $\tau=\frac12\|p-\hat p\|_1$ equals both
$\sum_{A}\hat p_i(\rho_i-1)\le(U-1)\pi$ and $\sum_{A^c}\hat p_i(1-\rho_i)\le(1-L)(1-\pi)$, so
$\tau\le\max_\pi\min\{(U-1)\pi,(1-L)(1-\pi)\}=\frac{(U-1)(1-L)}{U-L}$.
With $U=RL$ this is $g(L)=\frac{(RL-1)(1-L)}{L(R-1)}$, maximized at $L=R^{-1/2}$ where
$g=\frac{(\sqrt R-1)^2}{R-1}=\frac{\sqrt R-1}{\sqrt R+1}=\tanh(\tfrac14\log R)$.
\end{proof}

\subsection{Proof of \cref{prop:bound}}
Let $p_G=Z_G/\sum_HZ_H$ and $\hat p_G=\hat Z_G/\sum_H\hat Z_H$ with $\hat Z_G=n_Ge^{s\,q^\top\mu_k^G}$. Then
\begin{equation*}
  y-\hat y=\textstyle\sum_Gp_G(v_G-\mu_v^G)+\sum_G(p_G-\hat p_G)(\mu_v^G-c),
\end{equation*}
using $\sum_G(p_G-\hat p_G)=0$ for the arbitrary vector $c$.

\emph{Within-group term.} $v_G-\mu_v^G=\sum_{i\in G}(w_i-\frac1n)\Delta v_i$ with $w_i\propto e^{u_i}$. The ratio
$w_i/\frac1n=e^{u_i}/\frac1n\sum_je^{u_j}$ varies within a factor $e^{2\varepsilon}$, so by \cref{lem:ratio}
$\|w-\frac1n\mathbf1\|_1\le2\tanh\frac{\varepsilon}{2}$ and $\|v_G-\mu_v^G\|\le\eta\cdot2\tanh\frac\varepsilon2$.
Since $v_G$ is a convex combination of the $v_i$, also $\|v_G-\mu_v^G\|\le\eta$. Averaging with weights $p_G$
gives the first term of \cref{eq:bound}.

\emph{Across-group term.} $Z_G/\hat Z_G=e^{\delta_G}$ with $\delta_G\in[0,\log\cosh\varepsilon]$ by
\cref{prop:expand}(i) ($\delta_G=0$ for singletons). Hence $p_G/\hat p_G\propto e^{\delta_G}$ varies within a
factor $\cosh\varepsilon$, and \cref{lem:ratio} gives
$\|p-\hat p\|_1\le2\tanh(\frac14\log\cosh\varepsilon)$, so the second term is at most
$R_v\cdot2\tanh(\frac14\log\cosh\varepsilon)$.

\emph{Degenerate case.} At $\varepsilon=sQr_k=0$, all within-group logit deviations vanish for the allowed
queries (either $Q=0$ or $r_k=0$). Both ratio ranges equal $1$, the lemma's case $R=1$ applies, and the bound is $0$.

\emph{Simplified form.} $2\tanh\frac\varepsilon2\le\varepsilon$, $2\tanh(x/4)\le x/2$, and
$\log\cosh\varepsilon\le\varepsilon^2/2$ give $\eta\varepsilon+\frac14R_v\varepsilon^2$. For comparison,
bounding the mass ratio by its worst case directly gives $\eta+R_v(e^{\varepsilon^2/2}-1)$, which does not vanish
for identical keys. \qed

\subsection{Proof of \cref{prop:center}}
As a function of $q$, $\log Z_G$ is the cumulant (log-partition) function of the exponential family of
distributions $w(q)$ over the group's keys, so its gradient and Hessian at $m$ are the mean and covariance of
$sk$ under $w(m)$~\cite{wainwright2008graphical}; we spell out the steps used.
Write $k_i=\tilde k+\Delta_i$ with $\sum_iw_i\Delta_i=0$. Then $\sum_ie^{s\,q^\top k_i}=Z_G(m)\,e^{s\,\delta^\top\tilde k}
\sum_iw_ie^{s\,\delta^\top\Delta_i}$, which is \cref{eq:tilt}.

\emph{(i)} $\log Z_G(q)$ is a log-sum-exp of affine functions of $q$ and is therefore convex, with gradient
$\nabla_q\log Z_G=s\sum_iw_i(q)k_i$. At $q=m$ the gradient is $s\tilde k$, and the tangent logit
$\log Z_G(m)+s\,\delta^\top\tilde k$ is the tangent plane at $m$, a global lower bound by convexity.

\emph{(ii)} Differentiating $v_G(q)=\sum_iw_i(q)v_i$ gives
$\partial v_G/\partial q=s\sum_iw_i(v_i-v_G)(k_i-\textstyle\sum_jw_jk_j)^\top$, which equals $s\tilde C$ at $q=m$.
The unclipped Taylor readout at $m$ has local output $\tilde v+s\tilde C\delta$ and log-mass $\log Z_G(m)+s\,\delta^\top\tilde k+\frac{s^2}{2}\delta^\top\tilde\Sigma\delta$,
whose values and first derivatives at $\delta=0$ coincide with those of $v_G$ and $\log Z_G$. By the partition
identity, $y$ is a smooth function of the groups' log-masses and local outputs, so $y(m)$ and
$\partial y/\partial q|_m$ are reproduced. With the rank-$r$ statistics of \cref{sec:method:readout}, $s\tilde C$
is replaced by $s\alpha B^\top=s\tilde C\,W E E^\top W^{-1}$, so the Jacobian is matched only for query
directions $\delta$ with $W^{-1}\delta\in\mathrm{span}(E)$, and the log-mass Hessian only on the same
subspace. \qed

\subsection{Proof of \cref{prop:MoMA-S}}
The $r{+}1$ points form a minimal simplex set of sigma points as in the unscented transform~\cite{julier2002reduced}; what
MoMA-S adds is the logit bias that carries the group's mass and the value map that matches the output Jacobian.
\emph{Simplex.} Let $P=I_{r+1}-\frac{1}{r+1}\mathbf1\mathbf1^\top$ and let $U\in\mathbb R^{(r+1)\times r}$ have
orthonormal columns spanning the range of $P$. The points $\zeta_j=\sqrt{r+1}\,U^\top Pe_j$ satisfy
$\sum_j\zeta_j=0$ and $\frac{1}{r+1}\sum_j\zeta_j\zeta_j^\top=U^\top PU=I_r$.

\emph{Mass and output at $m$.} The logit of entry $j$ at $q=m$ is
$s\,m^\top k_j+b_j=\log Z_G(m)-\log(r+1)$, identical for all $j$, so the entries carry total mass $Z_G(m)$ and
equal weights $\frac1{r+1}$; the output is $\frac1{r+1}\sum_jv_j=\tilde v$ because $\sum_j\xi_j=0$.

\emph{Derivatives at $m$.} With equal weights, the gradient of the log-mass is $s\frac{1}{r+1}\sum_jk_j=s\tilde k$,
its Hessian is $s^2\mathrm{Cov}_j(k_j)=s^2B\,\mathrm{Cov}_j(\xi_j)B^\top=s^2B\Lambda B^\top$, and the output Jacobian is
$s\,\mathrm{Cov}_j(v_j,k_j)=s\,\alpha\Lambda^{+}\mathrm{Cov}_j(\xi_j)B^\top=s\,\alpha\Lambda^{+}\Lambda B^\top=s\,\alpha B^\top$
(a direction with $\lambda=0$ has $z_i=0$ for all members, hence a zero column of $\alpha$), the rank-$r$ versions of
$s^2\tilde\Sigma$ and $s\tilde C$. Each entry is an ordinary key with a constant bias, so its logit is affine in
$q$ and its value is fixed. \qed

\subsection{MoMA-S values and the convex hull}
\label{supp:spcounter}
Take one group with scalar keys and values $k=v\in\{0,1\}$, weights $(0.9,0.1)$ at $m$, $W=1$ and $r=1$. Then
$\tilde k=\tilde v=0.1$, $\lambda=0.09$, $\alpha=0.09$, and \cref{eq:MoMA-S} gives keys and values
$0.1\pm0.3=\{-0.2,0.4\}$. The value $-0.2$ lies outside the hull $[0,1]$ of the original values, and for large
$q$ the MoMA-S output tends to $0.4$ whereas the true output tends to $1$. MoMA-S outputs are bounded by the synthetic
values, not by the original ones. A radius diagnostic evaluated on each video's first question did not
observe a synthetic radius larger than the original maximum deviation; this does not establish convex-hull
containment or invalidate the counterexample.

\subsection{The $\kappa$ criterion}
For a fixed group with weighted key covariance $\tilde\Sigma_G$ and query displacement $\delta=q-m$ with second moment $\mathbb E[\delta\delta^\top]=S$, the expected within-group logit spread is
\begin{equation}
 \kappa_G=\mathbb E_\delta[\operatorname{Var}_{w}(s\,\delta^\top k)]=s^2\operatorname{tr}(\tilde\Sigma_G S),
 \label{eq:kappa}
\end{equation}
where the variance uses the group's attention weights at $m$. This motivates query-metric grouping, which we evaluate as an alternative to Euclidean $k$-means: with uniform weights, $|G|\,\mathrm{tr}(\Sigma_GS)=\sum_{i\in G}\|S^{1/2}(k_i-\mu_k^G)\|^2$, so minimizing
$\sum_G|G|\kappa_G$ is the $k$-means objective on $S^{1/2}k_i$.

\subsection{RoPE anchoring}
\label{supp:anchor}
\begin{sloppypar}
Post-RoPE queries and keys are $R(p)\bar q$ and $R(p')\bar k$ with block rotations $R$ satisfying
$R(p)^\top R(p')=R(p'-p)$. Multiplying both by $R(-p_0)$ for a common anchor $p_0$ preserves
$q^\top k$, since $R(-p_0)^\top R(-p_0)=I$. For multimodal RoPE, each rotation pair uses one of the
temporal, height, or width position components; shifting all components by $p_0$ shifts every angle by
$p_0\,\theta_j$, so the same argument applies. We use $p_0$ = the position of the first text token after
the video; measured logit changes are below $3\times10^{-7}$ relative.
\end{sloppypar}

%=========================================================================
\section{Implementation details}
\label{supp:impl}

\begin{sloppypar}
\noindent\textbf{Inputs.} Frames are sampled uniformly (OpenCV) and resized to $224^2$ (128 frames; also $448^2$ in \cref{sec:supp_resolution}) or $384^2$
(32 frames, LLaVA-OneVision). Questions use the template
``\texttt{<question>\textbackslash nOptions:\textbackslash nA. ...\textbackslash nAnswer with the option's letter from the given options directly.}''
inside each model's chat template; the prediction is the argmax over the option-letter tokens.
\end{sloppypar}

\noindent\textbf{Calibration.} In the controlled tests, the 30 short development videos are split into two halves with a fixed seed. Text queries (question
tokens, at most 128 per question) of one half are collected per layer and query head, anchored, and pooled per
KV head; their mean $m$, covariance $S$ (regularized by $10^{-2}$ of its mean diagonal for whitening), and a
random subset of 2048 reference queries are kept. The other half is evaluated; then the halves swap.

\noindent\textbf{Grouping.} Query-metric grouping runs 15 Lloyd iterations of $k$-means on $S^{1/2}k$ (Euclidean grouping
the same on $k$; 5 iterations in the main comparison), initialized from temporal windows; after each assignment, empty clusters receive the farthest points of clusters with at least
two members, so every group-based method uses exactly the slot budget.

\noindent\textbf{Rank-$r$ statistics.}\label{supp:rank} The top-$r$ eigenvectors of each group's weighted covariance of
$W(k_i-\tilde k)$ are obtained by 12 steps of batched subspace iteration with Gram--Schmidt; we use $r=1$.
$W$ is computed from $S+\gamma I$ with $\gamma=10^{-2}$ of the mean diagonal of $S$, and value coefficients
$\alpha_j/\lambda_j$ are set to $0$ when $\lambda_j\le10^{-12}$ (the pseudo-inverse of \cref{eq:MoMA-S}).
With exact rank-1 statistics $x^2\le\sigma_m^2$, so MoMA-Tc and the unclipped Taylor readout coincide whenever
$\sigma_m<1$.

\noindent\textbf{Clipped Taylor readout (MoMA-Tc).} With $t_j=s\,\delta^\top B_j$ and $x_j=t_j\lambda_j^{1/2}$, the unclipped Taylor readout adds
$\sum_j\frac12x_j^2$ to the log-mass and $\sum_jt_j\alpha_j$ to the value. MoMA-Tc replaces $\frac12x^2$ by the Huber
function ($\frac12x^2$ for $|x|\le1$, $|x|-\frac12$ beyond) and $t_j$ by $\mathrm{clip}(x_j,-1,1)\lambda_j^{-1/2}$.
For $r=1$ this is the piecewise analogue of MoMA-S, whose log-mass correction is $\log\cosh x$ and whose value
coefficient is $\tanh x$.

\noindent\textbf{Groupings of the factorial (\cref{tab:factorial}).} \emph{Temporal}: windows of consecutive frames
at the same spatial position. \emph{Random}: a random partition into equal groups. \emph{Euclidean}:
$k$-means on the anchored keys. \emph{Query metric}: $k$-means on $S^{1/2}k$. In the controlled tests all
$k$-means use 15 Lloyd iterations from the temporal windows and the empty-cluster
refill above. The main comparison (\cref{sec:res:formal}) uses Euclidean groups with 5 iterations, chosen on
the development videos.

\noindent\textbf{Budgets.} Qwen2.5-VL (28 layers, 4 KV heads, $d=128$) has $N=4096$ video tokens per layer at 128
frames; Qwen3-VL (36 layers, 8 KV heads) has $N=3136$. At $\times8$ this is 512 and 392 slots per KV head.

\noindent\textbf{Compute.} All runs use one NVIDIA GeForce RTX 4090 with 48\,GB of memory, PyTorch
2.8, \texttt{transformers}~4.57.6 and bf16 weights; compressed attention is computed in fp32. Checkpoints are
the public Qwen2.5-VL-7B-Instruct, Qwen3-VL-8B-Instruct and LLaVA-OneVision-Qwen2-7B releases; their file hashes, the video list, the
calibration split (seed 0), prompts and per-question outputs are recorded.

%=========================================================================
\subsection{Experimental protocol details}
\label{supp:experiment-protocol}

\noindent\textbf{One-shot setting.}
Every question is answered from the uncompressed text KV and the compressed video KV: in every decoder layer the question rows attend to the compressed video KV, so errors propagate through the whole network. Compression reduces the KV kept after prefill, not the peak memory of the prefill itself. Streaming and repeated compaction are out of scope.

\noindent\textbf{Data.}
The main comparison uses the 300 Video-MME~\cite{fu2025videomme} long videos without subtitles, split into 70 development videos and 230 test videos (690 questions).
% For these models the test videos are therefore held out from the choices made for this comparison (grouping iterations, budgets, baselines and analyses, all made on the development videos), not from the design of the method. 
As a second benchmark, we use the 536 backward-tracing questions (EPM, ASI, HLD; 262 source videos) of OVO-Bench~\cite{li2025ovobench} with four options, answered from the frames up to the question time; LLaVA-OneVision was likewise not used before. Qwen models see 128 frames of $224^2$ on Video-MME ($N=4096$ and $3136$ video tokens per layer) and 64 on OVO-Bench; LLaVA-OneVision sees 32 frames of $384^2$. On the first 100 test videos we also score an open answer to the first question and a caption (``Describe this video in detail.'') by teacher-forcing the uncompressed model's greedy 24-token answer (panel (b) of \cref{tab:combo,tab:quantsel}). The free-form generation of \cref{tab:freegen230} instead lets each cache generate up to 32 tokens greedily on all 230 test videos and scores the text by token ROUGE-L against the full cache, and the $\times16$ budget is evaluated on all test videos (\cref{tab:kv_x16_full}). The controlled tests use 30 short development videos at 128 frames of $224^2$ (90 questions per model) with 2-fold cross-video calibration.

\noindent\textbf{Equal budgets.}
At factor $F\in\{4,8,16\}$ every token-level method keeps $N/F$ KV slots per KV head and layer, where a slot is one key and one value vector; scalar biases are not counted (an fp32 bias is $1/d$ of a slot). Group-based rules refill empty clusters so that no method uses fewer slots than the budget. KIVI-style quantization keeps all tokens; its 4- and 2-bit versions, with an fp16 scale and zero per group of 128, store $3.8\times$ and $7.1\times$ fewer bytes than BF16 and are compared at $\times4$ and $\times8$. In the compositions, a token method at $\times2$ or $\times4$ is followed by 4-bit quantization of the kept keys and values. Our implementation evaluates compressed entries in fp32; stored in BF16, they change no paired log-KL of MoMA-Tc or MoMA-S by more than $0.05$ (\cref{supp:cost}), and byte counts below assume BF16 storage.

\noindent\textbf{Calibration and baselines.}
The query center $m$ and metric $S$ are estimated once per model from question-token queries of 15 Video-MME short videos disjoint from all test videos, and reused for every benchmark, so OVO-Bench also tests a calibration shift. Selection baselines are question-agnostic: they score the video tokens from the prefill, before any question. Because our method uses calibrated question statistics, we run Expected Attention~\cite{devoto2025expected} with the same $(m,S)$ in place of its context-query estimate (``calibrated''), so that the two receive the same information.
\ifofficialruns
We also run its official KVPress scorer, as well as KVPress's SnapKV and H2O-style accumulated-attention (ObservedAttention) scorers, on the prefill context. InfiniPot-V and K-norm run their authors' selectors, and AM-HA the authors' solver with 8192 calibrated reference queries per KV head. StreamMem has no released code, and KVzip's context reconstruction replays text tokens, which video tokens cannot be; both are reimplemented (\cref{supp:baselines}).
\else
InfiniPot-V and K-norm run their authors' selectors; H2O, SnapKV (with the last frame as observation window), StreamMem and KVzip are reimplemented in this protocol, and AM-HA is our implementation of the authors' highest-attention variant, checked against their code, with 8192 calibrated reference queries per KV head (\cref{supp:baselines}). The official KVPress scorers are compared with these reimplementations on the development videos in \cref{supp:formalfull}.
\fi

\noindent\textbf{Metrics and statistics.}
We report $\mathrm{KL}(p_\text{full}\|p_\text{comp})$ of the next-token distribution at the answer position, computed in float64 from float32 logits; agreement with the uncompressed model's answer; and multiple-choice accuracy. Methods are compared by the mean per-question log-ratio of KL, with a floor of $10^{-8}$, and by the mean KL difference, each with 95\% intervals from a video-cluster bootstrap that resamples the questions of a source video together (4,000 resamples; $10^4$ in the controlled tests). The two can disagree: a method can have the lower mean KL through a few questions while most questions favor the other. Intervals are pointwise, conditional on the fixed calibration, and an interval that contains $0$ is reported as not resolved. A full-cache control through the same attention path measures the numerical discrepancy of the evaluation itself; its maximum KL is below $0.017$ in every run (\cref{supp:selfcheck}). Construction is timed per video on the GPU, summed over layers, excluding video I/O, offline calibration and the prefill; for the cost comparison every method is built from cleared caches, so grouping and attention scoring are counted for each.

\noindent\textbf{Evaluation interpretation.} Open answers and captions are scored against the uncompressed model's outputs; these fidelity metrics do not establish whether a response is correct or faithful to the video. Bootstrap intervals are conditional on the fixed calibration and do not correct for multiple comparisons. GPU accumulation in $k$-means is nondeterministic, so groups and single-question KL can vary between runs; comparisons are paired within a run.

\section{Baseline re-implementations}
\label{supp:baselines}

\input{tables/tab_baseimpl}

\Cref{tab:baseimpl} lists the baselines that are reimplemented or adapted to the common protocol; the KVPress
scorers run unchanged (\cref{supp:formalfull}). All baselines receive the same prefilled video KV and the
same slot budget; calibrated Expected Attention and AM-HA receive the same calibrated query information as
the moment readouts. The adapted rows measure each mechanism within our protocol rather than the published
systems.

\noindent\textbf{Attention Matching with the authors' code.} We run the authors' compaction code unchanged, per
KV head, in the configuration AM-HighestAttnKeys-basic; only the loop over heads, the exact budget check and
a fixed seed for the random probe of their NNLS step size are ours. File hashes of the source are recorded
with each run.

\noindent\textbf{Solver failures.} When near-duplicate keys make a least-squares system of the authors' AM code
rank deficient, its \texttt{lstsq} returns NaN and its own fallback (an absolute ridge of $10^{-6}$) fails as
well. Only in that case we rerun the same routine with a ridge of $10^{-5}\lVert M\rVert_2^2$: the NNLS
step on the ridge-augmented system, and the value fit with the code's own Cholesky solver and spectral
ridge. Every fit that succeeds is unchanged. If a fit still returns a nonfinite cache, the layer is refit
with the official ridge option. This happened only on Qwen2.5-VL with OVO-Bench; the
Video-MME runs and the other OVO-Bench runs needed no fallback. The solver log of that run covers its last 37 videos, in which
113 NNLS and 79 value fits used the ridge fallback, and one layer of one video was refit.

\input{sec/X_formal_supp}

%=========================================================================
\section{Additional results}
\label{supp:results}

% \subsection{Synthetic checks of the lens}
% \label{supp:synthetic}
% \begin{figure}[t]
%   \centering
%   \includegraphics[width=\columnwidth]{figs/fig_readout_stability.pdf}
%   \caption{Off-center log-mass readout on a separate analytic seven-token group. The quadratic Taylor term grows
%   faster than the true log-mass; MoMA-Tc and MoMA-S continue with linear growth. The vertical axis subtracts the tangent
%   logit at the center, and $x=s\,\delta^\top B\Lambda^{1/2}$. Bounded growth does not imply bounded approximation error.}
%   \label{fig:readout-stability}
% \end{figure}

% \input{tables/tab_synthreadout}

% \input{tables/tab_onedim}

% On synthetic groups, \cref{tab:synthreadout,tab:onedim} show the two effects the readouts are built on:
% expanding at the query center instead of $q=0$ (\cref{prop:center}), and the divergence of the Taylor readout
% that MoMA-S avoids (\cref{prop:MoMA-S,fig:mech}).

\subsection{Query concentration}
\label{supp:conc}
\input{tables/tab_conc}
\Cref{tab:conc} measures how far future text queries lie from $q=0$ and how concentrated they are, the
regime that the local expansion of \cref{sec:lens} assumes.

\subsection{Bias-only ablation}
\input{tables/gen_bias}
\Cref{tab:bias} gives every block of the mass-correction ablation in \cref{sec:res:rules}.

\subsection{Grouping and readout}
\label{supp:factorial}
\input{tables/ablation-GR}
\Cref{tab:factorial} crosses four groupings with five readouts at exactly $N/8$ slots on the 30 short development videos; the groupings are defined in \cref{supp:impl}. Grouping tokens with similar keys lowers KL for every readout, by about $8$--$10\times$ over temporal windows; grouping by the query metric $\kappa$ is not consistently better than Euclidean grouping (MoMA-S: $.048$ versus $.045$ on Qwen2.5-VL, $.080$ versus $.037$ on Qwen3-VL). With groups fixed, the unclipped Taylor readout fails on temporal, random and Euclidean groups, while MoMA-Tc and MoMA-S with the same statistics do not. Plain averaging and the tangent merge use one slot per group of 8 tokens and the two-slot readouts groups of 16, so rows of the two kinds differ in grouping as well as readout; \cref{tab:terms} compares the moment terms with groups and slots fixed. This diagnostic was run on the two Qwen models only.

\subsection{Readout error by logit spread}
\input{tables/gen_readout_x8}
\Cref{tab:readout:x8} gives the numbers behind \cref{fig:readout} for both models and all rules, including the error of the
estimated log-mass.

\subsection{Readout interventions}
\label{supp:case}
To test where MoMA-Tc's error comes from, we replace at the question rows its
log-mass by the true $\log Z_G(q)$, its output by the true $v_G(q)$, or both, with the same groups and everything else unchanged.
On 30 random Qwen3-VL test questions at $\times4$, one per video, each with its own cache, MoMA-Tc has mean KL $.055$ and agreement $86.7\%$. The true
log-mass gives $.022$ and $93.3\%$ (paired log-KL $-0.74$, $[-1.31,-0.09]$), the true output $.027$ and $86.7\%$ ($-0.39$,
$[-0.82,0.13]$), and both $.0007$ and $100\%$, at the floor of the raw path ($.0009$). This covers one model and one budget.

\subsection{Construction and memory costs}
\label{supp:cost}
Construction is timed per video on the GPU, summed over layers, excluding video I/O, tokenization, offline
calibration and the prefill; these are implementation-specific measurements, not a serving benchmark.
MoMA-S emits ordinary KV entries with one logit bias each; attention implementations that accept an additive mask, such as PyTorch SDPA, serve them, though not every fused kernel does. Our measurements run every method through the same PyTorch attention path. MoMA-Tc's custom readout
adds about $120$ and $150$\,ms per question on Qwen2.5-VL and Qwen3-VL in our implementation. For scale, the
whole-video prefill at 128 frames takes $0.99$ and $0.69$\,s in our implementation: a cache built once is
amortized over its questions, while MoMA-Tc's readout cost grows with their number.

% Decimal units; from data/gen_numbers.tex mem-* (MiB: 28, 55, 224, 441, 0.22, 0.43) x 1.048576, checked against the model configs.
A bf16 storage equivalent of the video cache at $\times8$ is
29.4\,MB (Qwen2.5-VL) and 57.8\,MB (Qwen3-VL), against 235 and
462\,MB uncompressed; fp32 per-slot biases add 0.23 and 0.45\,MB.
The closed-form rules additionally keep $m$ and $S^{\pm1/2}$ per KV head and layer, shared across videos.
No method reduces the peak memory of the video prefill.

\noindent\textbf{Measured BF16 storage.} On a fixed 100-video subset with Qwen2.5-VL we stored the compressed
entries in BF16, kept biases, log-masses and the calibration center in FP32, and computed attention in
FP32 as before. The retained video KV is
59.1 and 29.6\,MB at $\times4$ and $\times8$, half of the FP32 representation, and the paired
log-ratios of KL against the FP32 run on the same videos are within $[-0.03,0.05]$ for MoMA-Tc, MoMA-S and AM-HA,
with every 95\% interval containing zero; agreement changes by at most $0.6$ points and build time is
unchanged.

\subsection{Numerical controls}
\label{supp:selfcheck}
Passing the raw video KV through our attention path for every question gives a float64 KL to the uncompressed
model of at most \val{raw-max-q25} (median \val{raw-med-q25}) for Qwen2.5-VL and \val{raw-max-q3} (median
\val{raw-med-q3}) for Qwen3-VL. In the main comparison, the full-cache control through the same path has
maximum KL below $0.017$ in every run. These controls can approach the error of the lowest-KL methods and
are not a uniform negligible floor; they also do not bound the error of the compressed path.
Recomputing the primary paired intervals at log-ratio floors $10^{-12}$ and $10^{-6}$ preserves the interval
classification of the mass-bias and readout comparisons.

\input{sec/X_resolution}

%% file: tables/tab_baseimpl.tex
\begin{table*}[t]
  \caption{Baselines reimplemented or adapted to the common protocol. The KVPress scorers (Expected
  Attention, SnapKV, ObservedAttention) run unchanged.}
  \label{tab:baseimpl}
  \centering
  \footnotesize
  \setlength{\tabcolsep}{4pt}
  \renewcommand{\arraystretch}{1.1}
  \begin{tabularx}{\textwidth}{@{}>{\raggedright\arraybackslash}p{0.15\textwidth}>{\raggedright\arraybackslash}X>{\raggedright\arraybackslash}p{0.33\textwidth}@{}}
    \toprule
    Method & Our implementation & Deviation from the paper \\
    \midrule
    Expected Attention, calibrated~\cite{devoto2025expected} & keep top $N/F$ by
    $\mathrm{softmax}(s\,m^\top k+\frac{s^2}{2}k^\top Sk)\|v\|$ & calibrated $(m,S)$ instead of the
    context-query estimate \\
    KVzip~\cite{kim2025kvzip} & keep top $N/F$ per KV head by the largest attention a token receives from the
    video rows of the prefill (over rows and grouped query heads) & no context reconstruction, since video
    tokens cannot be replayed; uniform budget per layer and head \\
    StreamMem~\cite{yang2025streammem} & keep top $N/F-T$ tokens by attention from the chat-template proxy
    tokens (averaged over proxy tokens and the query heads of a KV head), plus one attention-weighted prototype
    per temporal step & no input-frame filtering; proxy queries after the whole video (one-shot) \\
    InfiniPot-V~\cite{kim2025infinipotv} & authors' TaR and VaN selection on the whole video KV, per layer and
    KV head, TaR share 0.5 & one-shot after prefill; the newest temporal slice as TaR query; no pooling \\
    K-norm~\cite{devoto2024knorm} & authors' \texttt{l2\_compress}: keep the video tokens with the smallest key norm & every layer
    compressed at the common budget \\
    AM-HA~\cite{zweiger2026am} & authors' code (AM-HighestAttnKeys-basic): keys by RMS attention, NNLS biases
    (2 steps, $[e^{-3},e^{3}]$), unregularized LS values & 8192 calibrated reference queries; per KV head;
    seeded NNLS probe; ridge fallback on solver failure \\
    KeepKV~\cite{tian2025keepkv} & authors' prefill step: half of the budget for the most
    recent tokens, half by distance-weighted attention from the last prefill rows; other tokens merge into the
    most cosine-similar kept key if similarity $\ge0.8$, weighted by count $\times$ score, bias $\log n$ &
    visual KV only; grouped query heads average their scores; no decoding-time updates (one-shot) \\
    \bottomrule
  \end{tabularx}
\end{table*}

%% file: sec/X_formal_supp.tex
% Supplement for the main comparison (sec:res:formal); \input by X_suppl.tex.
\section{Main comparison: baselines and full results}
\label{supp:formalfull}

\noindent\textbf{Official baseline code.}
Expected Attention, SnapKV and the H2O-style ObservedAttention score run the scorers of the KVPress library
(NVIDIA/kvpress) unchanged: each press scores every token of the prefill context
(system prefix and video) with its own \texttt{score} method, and the top tokens among the video positions are
kept. Our adapter only supplies the inputs. Attention weights are computed from the model's own post-RoPE
queries, because SDPA returns none, and are passed in the layout each press reads; for ObservedAttention
these are the per-key sums over all context rows, which make its \texttt{attentions.sum(2)} exact without
materializing the $N\times N$ matrix. Expected Attention averages RoPE over the next 512 positions; with the
multimodal RoPE of the Qwen models we evaluate the rotary embedding at equal temporal, height and width
positions, which equals 1D RoPE, starting at the true next position id. On random inputs the adapter
reproduces the official code paths to a relative error below $10^{-7}$, and the rotary embeddings of all
three models to $6\cdot10^{-5}$ (float32). InfiniPot-V and K-norm run their authors' selectors and AM the
authors' solver (AM-HighestAttnKeys-basic) with the first 8192 calibrated reference queries.

\noindent\textbf{Calibrated Expected Attention.}
The calibrated Expected Attention of \cref{tab:formal} uses the calibrated question statistics $(m,S)$ of our
method instead of the context-query estimate, so that it receives the same information as the moment
readouts. In \cref{tab:formalfull}, Expected Attn.\ is the KVPress scorer
and Expected Attn., calibrated, the calibrated variant. The calibrated variant has the lower mean KL in 11 of the 12
settings (all but Qwen2.5-VL on OVO-Bench at $\times8$), most on Qwen3-VL and LLaVA-OneVision, and only it
falls below MoMA-Tc (Qwen3-VL on Video-MME).

\ifcalruns
\noindent\textbf{Calibration subsets.} The moment readouts, calibrated Expected Attention and AM-HA all depend on
the 15 calibration videos. \Cref{tab:calsens} recalibrates Qwen2.5-VL on two other subsets of the 29-video
pool and reruns the comparison on the first 100 test videos. MoMA-Tc's mean KL changes by at most
\val{fm-cal-MoMA-Tc-maxchange}\% and calibrated Expected Attention's by at most \val{fm-cal-EAcal-maxchange}\%, and
for every subset and budget the paired log-KL favors MoMA-Tc over every selector. AM-HA, which fits each video to
the reference queries themselves, is the most sensitive: its mean KL ranges over $.0185$--$.0310$ at $\times4$
and $.0343$--$.0694$ at $\times8$, and its paired advantage over MoMA-Tc at $\times8$ is resolved for two of the
three subsets.

\input{tables/formal_calsens}
\fi

\noindent\textbf{MomentKV.} We adapt
MomentKV~\cite{li2026momentkv} to one-shot, question-agnostic compression in our protocol, not as a reproduction
of its decoding-time system: per KV head its statistics of the evicted tokens (count, mean key and value,
value--key covariance; $d^2{+}2d{+}1$ numbers) are charged to the slot budget as 66 KV slots at $d=128$; the
attention in its eviction score $\alpha_j\|v_j-\bar v-s\,Ck_j\|$ comes from the calibrated query statistics, the
information MoMA-Tc receives; evictions are re-scored after every 32 tokens instead of after each one; and text
tokens share the softmax with the kept tokens and the summary, as in its normalization-corrected readout. A
second variant keeps the top tokens of calibrated Expected Attention and adds the summary of the rest
(correction only).

\ifmkdruns
\noindent\textbf{MomentKV's first-order form per group.} \Cref{tab:mkvdiag} reads the same groups and slots of the
controlled tests with MomentKV's correction applied to every group (expansion at the group's mean key, the mass of plain averaging, first-order value term) and with the steps from it to MoMA-Tc. This form has
\val{fm-mkd-ratio-min}--\val{fm-mkd-ratio-max}$\times$ the mean KL of MoMA-Tc, resolved in all
\val{fm-mkd-cols} columns, and exceeds plain averaging in \val{fm-mkd-m10-worse-v1} of them: an unbounded
first-order value term costs more than it gains once groups are small and many. Moving the expansion to the
calibrated center lowers KL in \val{fm-mkd-m1m-better} of \val{fm-mkd-cols} columns; adding the quadratic
log-mass without bounding the readout diverges on some questions; the bounded readouts MoMA-Tc and MoMA-S
are the only rows that improve on plain averaging throughout.

\input{tables/formal_mkvdiag}
\fi

\ifmkvruns
\noindent\textbf{One-shot MomentKV on the test videos.} \Cref{tab:mkv} runs both MomentKV variants beside MoMA-Tc, MoMA-S and
calibrated Expected Attention, with the calibration of \cref{tab:formal}. MoMA-Tc has the lower mean KL in
\val{fm-mkv-MoMA-Tc-lower} of \val{fm-mkv-settings} settings, and the paired log-KL favors it in
\val{fm-mkv-MoMA-Tcwins}. Outside Qwen3-VL on Video-MME, MomentKV's mean KL is
\val{fm-mkv-ratio-min}--\val{fm-mkv-ratio-max}$\times$ that of MoMA-Tc; on Qwen3-VL on Video-MME, where selection
is strongest (\cref{sec:res:attn}), calibrated Expected Attention has the lowest mean KL, and MomentKV's is below
MoMA-Tc's at both budgets, resolved at $\times4$. At equal slots, adding the summary of the evicted tokens to Expected Attention's selection raises
its mean KL in \val{fm-mkv-easel-above-ea} of \val{fm-mkv-settings} settings: the 66 slots it occupies are worth
more as kept tokens than as a first-order summary of thousands of evicted ones, most clearly on OVO-Bench, where
the questions leave the calibration distribution.

\input{tables/formal_mkv}
\fi

\noindent\textbf{Composition with quantization.} 
% \Cref{fig:rd} plots fidelity against bytes, and 
\Cref{tab:quantsel} compares token selection and MoMA-S under the same quantization. Stored bytes at about $\times8$: tokens $\times2$ + 4-bit $\times7.4$--$7.5$, 2-bit KIVI $\times7.1$, MoMA-Tc alone $\times8.0$.

\input{tables/formal_combo}
\input{tables/formal_quantsel}

% \paragraph{Open answers and captions.} \Cref{tab:gen} gives the teacher-forced KL of \cref{sec:res:gen}.

% \input{tables/formal_gen}

% \iffgruns
% \paragraph{Free generation.} \Cref{tab:gen} scores the uncompressed model's own answer under teacher forcing.
% In \cref{tab:freegen} each cache instead decodes its own answer greedily, conditioning on its own earlier
% tokens, for the first open question and the caption of the first \val{fm-fg-open-n} test videos at $\times8$.
% Our attention path alone reproduces the native greedy output for \val{fm-fg-open-raw-ex}\% of open answers and
% \val{fm-fg-caption-raw-ex}\% of captions: free-form outputs contain near-ties, so exact match is strict and
% token ROUGE-L is the main measure. Among the token-reduction methods MoMA-Tc has the highest ROUGE-L for both
% prompts (\val{fm-fg-open-MoMA-Tc-rl} and \val{fm-fg-caption-MoMA-Tc-rl}); calibrated Expected Attention, H2O-style
% scoring, KVzip and InfiniPot-V are resolved below it for both, and on captions the last three share only
% \val{fm-fg-caption-sel-premin}--\val{fm-fg-caption-sel-premax} leading tokens with the uncompressed caption
% on average, against \val{fm-fg-caption-MoMA-Tc-pre} for MoMA-Tc. MoMA-S and 2-bit KIVI (higher on captions, at
% $7.1\times$ fewer bytes) are not resolved against MoMA-Tc.

% \input{tables/formal_freegen}
% \fi

\noindent\textbf{Full results.}
\Cref{tab:formalfull,tab:formalfull-acc} list every configuration of the main comparison: mean KL, and accuracy and agreement.

\input{tables/formal_full}

% =========================================================
% Additional results: 16x KV compression and input-side
% comparison.
% =========================================================

\noindent\textbf{Higher compression.}
\label{supp:high_compression}
\Cref{tab:kv_x16_full} reports the full cache-side comparison at $16\times$ compression. MoMA-Tc does not show a consistent accuracy advantage over KV selection: calibrated Expected Attention attains higher accuracy on Video-MME with all three models. Thus, the results do not support a systematically increasing accuracy advantage at stronger compression.

\begin{table*}[t]
\caption{
Cache-side comparison at $16\times$ visual-slot compression.
Each compressed-method entry reports mean answer KL
($\downarrow$) / accuracy (\%, $\uparrow$) / agreement with
the full-cache answer (\%, $\uparrow$). The full-cache row
reports accuracy only. Video-MME contains 230 videos and
690 questions; OVO-Bench contains 536 questions from
262 source videos. EA (calib.) uses the same calibrated
query statistics as MoMA.
}
\label{tab:kv_x16_full}
\centering
\footnotesize
\setlength{\tabcolsep}{5pt}
\resizebox{\textwidth}{!}{%
\begin{tabular}{@{}lcccccc@{}}
\toprule
& \multicolumn{3}{c}{Video-MME}
& \multicolumn{3}{c}{OVO-Bench} \\
\cmidrule(lr){2-4}\cmidrule(l){5-7}
Method
& Qwen2.5-VL & Qwen3-VL & LLaVA-OV
& Qwen2.5-VL & Qwen3-VL & LLaVA-OV \\
\midrule
Full accuracy
& 51.7 & 57.1 & 47.7
& 44.8 & 40.5 & 43.5 \\
\midrule
SUB
& .257 / 43.3 / 72.0
& .264 / 52.9 / 81.9
& .352 / 39.1 / 64.3
& .382 / 42.5 / 66.0
& .442 / 39.4 / 74.1
& .537 / 40.3 / 62.3 \\

InfiniPot-V
& .165 / 48.3 / 78.6
& .121 / 54.9 / 89.3
& .199 / 43.5 / 73.6
& .352 / 47.4 / 65.7
& .342 / 41.6 / 74.4
& .415 / 44.4 / 65.1 \\

K-norm
& .269 / 43.8 / 70.6
& .281 / 52.8 / 78.6
& .270 / 42.2 / 68.3
& .432 / 46.8 / 58.4
& .536 / 38.1 / 69.6
& .597 / 43.8 / 55.0 \\

StreamMem
& .176 / 47.0 / 77.8
& .222 / 52.5 / 81.7
& .213 / 42.2 / 72.3
& .329 / 42.9 / 66.6
& .441 / 37.7 / 70.3
& .501 / 41.6 / 60.8 \\

EA
& .101 / 50.1 / 80.6
& .115 / 56.1 / 87.0
& .156 / 46.7 / 76.5
& .216 / 47.0 / 70.9
& .289 / 39.2 / 79.3
& .384 / 43.3 / 69.6 \\

H2O-style
& .132 / 48.4 / 77.5
& .126 / 55.5 / 86.5
& .163 / 44.5 / 75.1
& .159 / 47.6 / 75.6
& .265 / 42.4 / 81.3
& .291 / 45.9 / 71.5 \\

SnapKV
& .195 / 47.5 / 74.9
& .179 / 53.8 / 85.5
& .210 / 42.5 / 73.0
& .335 / 50.6 / 66.6
& .437 / 40.7 / 73.3
& .484 / 47.2 / 66.2 \\

KVzip
& .149 / 48.4 / 79.3
& .132 / 54.5 / 85.1
& .139 / 43.6 / 77.5
& .162 / 42.2 / 75.2
& .232 / 39.9 / 81.0
& .219 / 45.1 / 73.7 \\

EA (calib.)
& .090 / 51.3 / 83.2
& .104 / 55.7 / 88.8
& .108 / 48.3 / 78.1
& .243 / 45.5 / 70.7
& .219 / 40.7 / 80.0
& .302 / 46.1 / 70.5 \\
\midrule
\rowcolor{ourmethod} MoMA-Tc
& .088 / 50.7 / 85.4
& .127 / 53.3 / 86.1
& .086 / 44.6 / 82.3
& .115 / 46.5 / 79.9
& .208 / 43.3 / 82.1
& .154 / 46.3 / 80.8 \\

\rowcolor{ourmethod} MoMA-S
& .091 / 50.1 / 84.5
& .133 / 53.2 / 85.7
& .091 / 44.5 / 82.0
& .121 / 45.9 / 80.0
& .221 / 44.2 / 80.4
& .164 / 46.6 / 80.2 \\
\midrule
AM-HA
& .102 / 51.0 / 86.5
& .093 / 54.5 / 86.7
& .110 / 46.4 / 84.3
& .354 / 45.1 / 76.3
& .255 / 42.7 / 78.5
& .244 / 45.0 / 74.4 \\
\bottomrule
\end{tabular}}
\end{table*}

\noindent\textbf{Input-side comparison.}
\Cref{tab:input_side_full} compares MoMA-Tc with
VisionZip, FastVID, and frame subsampling at matched target
visual budgets on Qwen2.5-VL.
At $8\times$ and $16\times$, the paired accuracy interval
(95\% video-cluster bootstrap) favors MoMA-Tc in 11 of the 12
comparisons against these three input-side baselines.

\begin{table}[t]
\caption{
Accuracy (\%, $\uparrow$) of input-side reduction and
cache-side compression on Qwen2.5-VL.
Video-MME contains 230 videos and 690 questions;
OVO-Bench contains 536 questions from 262 source videos.
Compressed methods use the same target visual-token or
KV-slot budget. VisionZip uses our video adaptation.
FastVID occasionally retains fewer tokens than the target
because of integer rounding. EA: calibrated Expected
Attention.
}
\label{tab:input_side_full}
\centering
\footnotesize
\setlength{\tabcolsep}{4pt}
\begin{tabular}{@{}lrrrrrr@{}}
\toprule
& \multicolumn{3}{c}{Video-MME}
& \multicolumn{3}{c}{OVO-Bench} \\
\cmidrule(lr){2-4}\cmidrule(l){5-7}
Method
& $4\times$ & $8\times$ & $16\times$
& $4\times$ & $8\times$ & $16\times$ \\
\midrule
Full cache
& 51.7 & 51.7 & 51.7
& 44.8 & 44.8 & 44.8 \\
\midrule
Frame subsampling
& 49.0 & 46.2 & 43.6
& 42.9 & 38.1 & 42.2 \\
VisionZip
& 50.4 & 49.1 & 47.0
& 45.1 & 42.9 & 41.8 \\
FastVID
& 50.0 & 47.0 & 45.5
& 44.0 & 43.1 & 43.7 \\
\midrule
EA (calib.)
& 52.3 & \textbf{52.0} & \textbf{51.3}
& \textbf{45.7} & 45.1 & 45.5 \\
\rowcolor{ourmethod}
MoMA-Tc
& \textbf{52.5} & 50.6 & 50.9
& 45.5 & \textbf{46.6} & \textbf{46.8} \\
\bottomrule
\end{tabular}
\end{table}

\iftimingruns
\noindent\textbf{Independent cost.}
\Cref{tab:timing} rebuilds every configuration from cleared caches on the first 20 test videos, so that the
grouping of MoMA-S and the attention scoring of the selectors are counted, and reports the stored bytes.

\input{tables/formal_timing}
\fi

\ifmergeruns
\noindent\textbf{Merging rules on the test videos.}
\Cref{tab:merge} repeats the comparison of merging rules of \cref{tab:factorial} on the test videos, with
the Euclidean groups of the main comparison.

\input{tables/formal_merge}
\fi

%=========================================================================
\section{Attention concentration}
\label{supp:attn}
\Cref{tab:attn} gives the concentration measures of \cref{sec:res:attn} for every model.

\input{tables/formal_attn}

%% file: tables/formal_calsens.tex
\begin{table}[t]
\caption{Calibration sensitivity (Qwen2.5-VL, first 100 Video-MME test videos): mean answer KL with $(m,S)$ and AM-HA's reference queries taken from different 15-video subsets of a pool of 29 Video-MME short videos disjoint from the test videos: videos 1--15 (used throughout the paper), videos 15--29, and a seeded random 15. $^\dagger$: uses no calibration, so identical across subsets.}
\label{tab:calsens}
\centering
\scriptsize
\setlength{\tabcolsep}{2pt}
\begin{tabular}{@{}lKKKKKK@{}}
\toprule
 & \multicolumn{3}{c}{$\times4$} & \multicolumn{3}{c}{$\times8$} \\
\cmidrule(lr){2-4}\cmidrule(l){5-7}
Calibration & 1--15 & 15--29 & random & 1--15 & 15--29 & random \\
\midrule
\rowcolor{ourmethod} MoMA-Tc & \textbf{.0219} & \textbf{.0211} & .0217 & .0486 & \textbf{.0484} & .0492 \\
\rowcolor{ourmethod} MoMA-S & .0242 & .0239 & .0241 & .0534 & .0524 & .0526 \\
Expected Attn., calibrated & .0264 & .0264 & .0261 & .0523 & .0498 & .0518 \\
AM-HA, per-video fitting & .0310 & .0230 & \textbf{.0185} & \textbf{.0343} & .0694 & \textbf{.0344} \\
Expected Attn.$^\dagger$ & .0268 & .0268 & .0268 & .0567 & .0567 & .0567 \\
H2O-style (ObsAttn)$^\dagger$ & .0296 & .0296 & .0296 & .0551 & .0551 & .0551 \\
KVzip$^\dagger$ & .0358 & .0358 & .0358 & .0694 & .0694 & .0694 \\
\bottomrule
\end{tabular}
\end{table}

%% file: tables/formal_mkvdiag.tex
\begin{table*}[t]
\caption{MomentKV's first-order form against our readouts with the same groups and slots (development videos, as \cref{tab:factorial}; groups of $2F$, rank 1, two slots per group; plain averaging one slot per group of $F$): mean answer KL. MomentKV's first-order form is its readout applied per group (expansion at the mean key with uniform weights, mass of plain averaging, first-order value term); rows at $m$ use moments weighted at the calibrated center.}
\label{tab:mkvdiag}
\centering
\footnotesize
\setlength{\tabcolsep}{4pt}
\begin{tabular}{@{}lKKKKKKKK@{}}
\toprule
 & \multicolumn{4}{c}{Qwen2.5-VL} & \multicolumn{4}{c}{Qwen3-VL} \\
\cmidrule(lr){2-5}\cmidrule(l){6-9}
 & \multicolumn{2}{c}{Euclidean} & \multicolumn{2}{c}{Query metric} & \multicolumn{2}{c}{Euclidean} & \multicolumn{2}{c}{Query metric} \\
\cmidrule(lr){2-3}\cmidrule(lr){4-5}\cmidrule(lr){6-7}\cmidrule(l){8-9}
Readout & $\times4$ & $\times8$ & $\times4$ & $\times8$ & $\times4$ & $\times8$ & $\times4$ & $\times8$ \\
\midrule
Plain averaging, $\log n$ bias & .0251 & .0631 & .0255 & .0701 & .0385 & .0607 & .0307 & .0816 \\
MomentKV first-order form & .0475 & .0734 & .0583 & .1007 & .0375 & .0890 & .0495 & .1265 \\
+ quadratic log-mass & 5.06 & 1.02 & .2495 & .1048 & .4311 & .7298 & 1.21 & 1.65 \\
MomentKV first-order form at $m$ & .0356 & .0562 & .0385 & .1101 & .0251 & .0986 & .0268 & .0891 \\
+ quadratic log-mass at $m$ & 1.51 & .9848 & .0729 & .2501 & .1372 & .0707 & .1881 & \textbf{.0693} \\
\rowcolor{ourmethod} MoMA-Tc: clipped & \textbf{.0187} & \textbf{.0426} & .0231 & \textbf{.0439} & \textbf{.0130} & \textbf{.0311} & \textbf{.0134} & .0759 \\
\rowcolor{ourmethod} MoMA-S: sigma points & .0205 & .0441 & \textbf{.0230} & .0490 & .0173 & .0364 & .0153 & .0800 \\
\bottomrule
\end{tabular}
\end{table*}

%% file: tables/formal_mkv.tex
\begin{table*}[t]
\caption{One-shot MomentKV against the moment readouts at equal KV slots: mean answer KL ($\downarrow$), all methods in one run per setting with the calibration of \cref{tab:formal}. MomentKV keeps 66 fewer tokens per KV head to store its summary of the evicted ones; Expected Attn.\ + summary keeps calibrated Expected Attention's top tokens and adds that summary of the rest. Bold: lowest in the column. Grouping runs on GPU, so MoMA-Tc and MoMA-S can differ slightly from \cref{tab:formal}.}
\label{tab:mkv}
\centering
\footnotesize
\setlength{\tabcolsep}{3pt}
\resizebox{\textwidth}{!}{%
\begin{tabular}{@{}l*{12}{K}@{}}
\toprule
 & \multicolumn{6}{c}{Video-MME} & \multicolumn{6}{c}{OVO-Bench} \\
\cmidrule(lr){2-7}\cmidrule(l){8-13}
 & \multicolumn{2}{c}{Qwen2.5-VL} & \multicolumn{2}{c}{Qwen3-VL} & \multicolumn{2}{c}{LLaVA-OV} & \multicolumn{2}{c}{Qwen2.5-VL} & \multicolumn{2}{c}{Qwen3-VL} & \multicolumn{2}{c}{LLaVA-OV} \\
\cmidrule(lr){2-3}\cmidrule(lr){4-5}\cmidrule(lr){6-7}\cmidrule(lr){8-9}\cmidrule(lr){10-11}\cmidrule(l){12-13}
Method & $\times4$ & $\times8$ & $\times4$ & $\times8$ & $\times4$ & $\times8$ & $\times4$ & $\times8$ & $\times4$ & $\times8$ & $\times4$ & $\times8$ \\
\midrule
\rowcolor{ourmethod} MoMA-Tc & \textbf{.0218} & \textbf{.0493} & .0332 & .0797 & \textbf{.0304} & \textbf{.0549} & \textbf{.0238} & \textbf{.0590} & \textbf{.0467} & \textbf{.0994} & \textbf{.0425} & \textbf{.0771} \\
\rowcolor{ourmethod} MoMA-S & .0243 & .0530 & .0377 & .0868 & .0327 & .0602 & .0260 & .0634 & .0530 & .1081 & .0452 & .0837 \\
Expected Attn., calibrated & .0296 & .0621 & \textbf{.0234} & \textbf{.0562} & .0356 & .0692 & .1005 & .1695 & .0730 & .1493 & .1193 & .2319 \\
MomentKV & .0334 & .0667 & .0284 & .0735 & .0353 & .0785 & .1469 & .2869 & .1153 & .2413 & .1255 & .2691 \\
Expected Attn.\ + summary & .0324 & .0649 & .0269 & .0700 & .0364 & .0724 & .1416 & .2792 & .1035 & .2293 & .1268 & .2676 \\
\bottomrule
\end{tabular}}
\end{table*}

%% file: tables/formal_combo.tex
\begin{table}[t]
\caption{MoMA combined with KV quantization versus quantization alone: mean answer KL ($\downarrow$), with agreement (Agr., \%) and accuracy (Acc., \%) averaged over the columns of each panel (accuracy over the multiple-choice columns in (b); the full cache gives 47.6 and 54.5). Quantization is KIVI-style (keys per channel, values per token, groups of 128, fp16 scale and zero); MoMA-S biases are computed from the quantized keys. In parentheses: reduction of stored bytes. $^\dagger$: about twice the bytes of MoMA-S + 4-bit; 2 bits is the lowest KIVI setting we run. The paired log-KL ratio favors MoMA-S + 4-bit in all 12 columns.}
\label{tab:combo}
\centering
\scriptsize
\setlength{\tabcolsep}{1.5pt}
\begin{tabular}{@{}lrrrrrrrr@{}}
\toprule
\multicolumn{9}{@{}l}{\emph{(a) About $\times8$ bytes}} \\
 & \multicolumn{3}{c}{Video-MME} & \multicolumn{3}{c}{OVO-Bench} & & \\
\cmidrule(lr){2-4}\cmidrule(lr){5-7}
Method & Q2.5 & Q3 & LLaVA & Q2.5 & Q3 & LLaVA & Agr. & Acc. \\
\midrule
KIVI 2-bit ($\times7.1$) & .0354 & .0644 & .0553 & .0388 & .0816 & .0627 & 88.4 & 47.1 \\
\rowcolor{ourmethod} MoMA-S $\times2$ + 4-bit ($\times7.5$) & \textbf{.0084} & \textbf{.0152} & \textbf{.0144} & \textbf{.0115} & \textbf{.0211} & \textbf{.0206} & \textbf{94.2} & 47.8 \\
\midrule
\multicolumn{9}{@{}l}{\emph{(b) About $\times16$ bytes, first 100 Video-MME test videos}} \\
 & \multicolumn{3}{c}{Qwen2.5-VL} & \multicolumn{3}{c}{Qwen3-VL} & & \\
\cmidrule(lr){2-4}\cmidrule(lr){5-7}
Method & MC & Open & Cap. & MC & Open & Cap. & Agr. & Acc. \\
\midrule
KIVI 2-bit$^\dagger$ ($\times7.1$) & .0391 & .0466 & .0233 & .0654 & .0448 & .0452 & 91.3 & 54.5 \\
\rowcolor{ourmethod} MoMA-S $\times4$ + 4-bit ($\times15$) & \textbf{.0235} & \textbf{.0241} & \textbf{.0128} & \textbf{.0306} & \textbf{.0274} & \textbf{.0288} & \textbf{94.0} & 52.5 \\
\bottomrule
\end{tabular}
\end{table}

%% file: tables/formal_quantsel.tex
\begin{table}[t]
\caption{Token selection versus MoMA-S, each followed by the same 4-bit quantization as in \cref{tab:combo}: mean answer KL ($\downarrow$), with agreement and accuracy as in \cref{tab:combo}. MoMA-S biases are computed from the quantized keys. H2O-style scoring is KVPress ObservedAttention in (a) and our reimplementation in (b). Bold: lowest per column. Selection and MoMA-S both combine with quantization, and neither dominates: MoMA-S is lowest on Qwen2.5-VL and on captions, a selector on Qwen3-VL and LLaVA-OneVision.}
\label{tab:quantsel}
\centering
\scriptsize
\setlength{\tabcolsep}{2pt}
\begin{tabular}{@{}lrrrrrrrr@{}}
\toprule
\multicolumn{9}{@{}l}{\emph{(a) About $\times8$ bytes: tokens $\times2$, then 4-bit}} \\
 & \multicolumn{3}{c}{Video-MME} & \multicolumn{3}{c}{OVO-Bench} & & \\
\cmidrule(lr){2-4}\cmidrule(lr){5-7}
Method & Q2.5 & Q3 & LLaVA & Q2.5 & Q3 & LLaVA & Agr. & Acc. \\
\midrule
\rowcolor{ourmethod} MoMA-S & \textbf{.0084} & .0152 & .0144 & \textbf{.0115} & .0211 & .0206 & 94.2 & 47.8 \\
Expected Attn., calibrated & .0086 & \textbf{.0061} & .0140 & .0340 & .0241 & .0407 & 93.8 & 47.8 \\
H2O-style (ObsAttn) & .0090 & .0079 & \textbf{.0075} & .0138 & \textbf{.0192} & \textbf{.0163} & \textbf{95.0} & 48.2 \\
KVzip & .0111 & .0151 & .0176 & .0133 & .0219 & .0261 & 93.5 & 47.0 \\
\midrule
\multicolumn{9}{@{}l}{\emph{(b) About $\times16$ bytes: tokens $\times4$, then 4-bit; first 100 Video-MME test videos}} \\
 & \multicolumn{3}{c}{Qwen2.5-VL} & \multicolumn{3}{c}{Qwen3-VL} & & \\
\cmidrule(lr){2-4}\cmidrule(lr){5-7}
Method & MC & Open & Cap. & MC & Open & Cap. & Agr. & Acc. \\
\midrule
\rowcolor{ourmethod} MoMA-S & \textbf{.0235} & .0241 & \textbf{.0128} & .0306 & .0274 & \textbf{.0288} & \textbf{94.0} & 52.5 \\
Expected Attn., calibrated & .0260 & \textbf{.0223} & .0219 & \textbf{.0240} & \textbf{.0175} & .0451 & 93.9 & 53.4 \\
H2O-style & .0300 & .0406 & .0337 & .0362 & .0299 & .0340 & 92.2 & 53.5 \\
\bottomrule
\end{tabular}
\end{table}

%% file: tables/formal_full.tex
% Generated from the per-configuration results of the main comparison (formerly six full tables).
\begin{table*}[t]
\caption{All configurations of the main comparison: mean answer KL ($\downarrow$) on the test sets of \cref{tab:formal}. Baselines with released code run the official implementations (KVPress scorers, the InfiniPot-V and K-norm author code, the AM authors' solver); Expected Attn., calibrated, uses our calibrated question statistics. Bold: lowest among selection and merging. MomentKV is in \cref{tab:formal,tab:mkv} and GRKV in \cref{tab:formal}.}
\label{tab:formalfull}
\centering
\footnotesize
\setlength{\tabcolsep}{3pt}
\resizebox{\textwidth}{!}{%
\begin{tabular}{@{}l*{12}{K}@{}}
\toprule
& \multicolumn{6}{c}{Video-MME long} & \multicolumn{6}{c}{OVO-Bench} \\
\cmidrule(lr){2-7}\cmidrule(l){8-13}
& \multicolumn{2}{c}{Qwen2.5-VL} & \multicolumn{2}{c}{Qwen3-VL} & \multicolumn{2}{c}{LLaVA-OV}
& \multicolumn{2}{c}{Qwen2.5-VL} & \multicolumn{2}{c}{Qwen3-VL} & \multicolumn{2}{c}{LLaVA-OV} \\
\cmidrule(lr){2-3}\cmidrule(lr){4-5}\cmidrule(lr){6-7}\cmidrule(lr){8-9}\cmidrule(lr){10-11}\cmidrule(l){12-13}
Method & $\times4$ & $\times8$ & $\times4$ & $\times8$ & $\times4$ & $\times8$
       & $\times4$ & $\times8$ & $\times4$ & $\times8$ & $\times4$ & $\times8$ \\
\midrule
\multicolumn{13}{@{}l}{\emph{Token selection}} \\
SUB & .1220 & .1912 & .1534 & .1937 & .1736 & .2913 & .1501 & .2527 & .2195 & .3430 & .3295 & .4694 \\
K-norm & .1570 & .2222 & .1562 & .2371 & .1834 & .2285 & .2974 & .3816 & .3027 & .4690 & .4861 & .5707 \\
InfiniPot-V & .0501 & .0955 & .0414 & .0814 & .0632 & .1143 & .0915 & .1909 & .1386 & .2211 & .1232 & .2499 \\
StreamMem & .0561 & .1081 & .0876 & .1484 & .0839 & .1537 & .1731 & .2521 & .1916 & .3266 & .2765 & .4080 \\
SnapKV & .0701 & .1243 & .0716 & .1278 & .0767 & .1501 & .1093 & .2113 & .1763 & .3286 & .1854 & .3312 \\
H2O-style (ObsAttn) & .0338 & .0715 & .0308 & .0730 & .0356 & .0858 & .0409 & .0954 & .0645 & .1583 & .0730 & .1710 \\
KVzip & .0357 & .0767 & .0445 & .0880 & .0481 & .0856 & .0414 & .0921 & .0694 & .1425 & .0818 & .1449 \\
Expected Attn. & .0382 & .0677 & .0459 & .0803 & .0651 & .1118 & .1037 & .1598 & .1362 & .2279 & .1858 & .2876 \\
Expected Attn., calibrated & .0296 & .0621 & \textbf{.0234} & \textbf{.0562} & .0356 & .0692 & .1005 & .1695 & .0730 & .1493 & .1193 & .2319 \\
\midrule
\multicolumn{13}{@{}l}{\emph{Merging}} \\
KeepKV, one-shot & .0706 & .1114 & .0801 & .1187 & .0973 & .1594 & .1225 & .2335 & .2009 & .3117 & .2305 & .3799 \\
\rowcolor{ourmethod} MoMA-Tc & \textbf{.0221} & \textbf{.0482} & .0330 & .0806 & \textbf{.0305} & \textbf{.0553} & \textbf{.0236} & \textbf{.0590} & \textbf{.0463} & \textbf{.0992} & \textbf{.0419} & \textbf{.0769} \\
\rowcolor{ourmethod} MoMA-S & .0243 & .0529 & .0382 & .0860 & .0324 & .0596 & .0263 & .0633 & .0527 & .1087 & .0449 & .0832 \\
\midrule
\multicolumn{13}{@{}l}{\emph{Per-video fitting}} \\
AM-HA & .0246 & .0401 & .0283 & .0498 & .0297 & .0531 & .0489 & .1081 & .0710 & .1450 & .0992 & .1439 \\
\bottomrule
\end{tabular}}
\end{table*}

\begin{table*}[t]
\caption{Accuracy / agreement with the full cache's answer (\%, $\uparrow$) for the configurations of \cref{tab:formalfull}.}
\label{tab:formalfull-acc}
\centering
\footnotesize
\setlength{\tabcolsep}{2pt}
\resizebox{\textwidth}{!}{%
\begin{tabular}{@{}l*{12}{c}@{}}
\toprule
& \multicolumn{6}{c}{Video-MME long} & \multicolumn{6}{c}{OVO-Bench} \\
\cmidrule(lr){2-7}\cmidrule(l){8-13}
& \multicolumn{2}{c}{Qwen2.5-VL} & \multicolumn{2}{c}{Qwen3-VL} & \multicolumn{2}{c}{LLaVA-OV}
& \multicolumn{2}{c}{Qwen2.5-VL} & \multicolumn{2}{c}{Qwen3-VL} & \multicolumn{2}{c}{LLaVA-OV} \\
\cmidrule(lr){2-3}\cmidrule(lr){4-5}\cmidrule(lr){6-7}\cmidrule(lr){8-9}\cmidrule(lr){10-11}\cmidrule(l){12-13}
Method & $\times4$ & $\times8$ & $\times4$ & $\times8$ & $\times4$ & $\times8$
       & $\times4$ & $\times8$ & $\times4$ & $\times8$ & $\times4$ & $\times8$ \\
\midrule
Full cache & 51.7/100 & 51.7/100 & 57.1/100 & 57.1/100 & 47.7/100 & 47.7/100 & 44.8/100 & 44.8/100 & 40.5/100 & 40.5/100 & 43.5/100 & 43.5/100 \\
\midrule
SUB & 48.8/82.2 & 44.8/77.0 & 52.9/86.2 & 53.3/83.9 & 44.2/76.1 & 41.3/70.3 & 42.9/78.0 & 40.3/71.5 & 40.5/81.7 & 38.6/78.7 & 41.6/75.6 & 41.0/69.0 \\
K-norm & 48.1/79.0 & 44.9/73.3 & 54.3/84.8 & 53.0/81.9 & 40.6/74.9 & 41.3/71.0 & 43.5/71.5 & 45.3/62.7 & 40.9/77.2 & 40.5/71.1 & 42.4/64.7 & 44.0/57.3 \\
InfiniPot-V & 52.9/89.6 & 51.2/84.3 & 56.2/93.2 & 55.1/90.1 & 46.2/84.9 & 45.4/78.7 & 47.8/83.4 & 48.7/75.9 & 42.0/84.7 & 42.4/80.8 & 45.9/84.0 & 45.7/76.7 \\
StreamMem & 50.9/87.5 & 49.6/81.6 & 55.7/89.7 & 54.3/86.1 & 46.5/83.3 & 45.1/77.5 & 45.3/76.5 & 45.5/70.7 & 41.2/82.8 & 40.5/75.2 & 41.6/72.9 & 42.2/67.4 \\
SnapKV & 50.7/86.2 & 48.6/80.4 & 56.1/90.3 & 55.1/86.4 & 46.2/83.9 & 45.4/77.4 & 47.4/82.1 & 49.4/75.6 & 40.5/86.8 & 41.6/77.6 & 46.6/79.7 & 45.7/73.7 \\
H2O-style (ObsAttn) & 52.6/90.6 & 50.3/85.7 & 57.0/93.9 & 57.1/89.9 & 47.2/91.0 & 46.1/82.8 & 45.7/86.9 & 47.6/81.5 & 42.4/92.0 & 41.6/86.8 & 44.4/87.9 & 45.7/78.2 \\
KVzip & 51.4/91.0 & 49.7/84.5 & 56.4/91.4 & 55.7/87.4 & 46.5/87.1 & 45.4/83.6 & 43.1/86.4 & 41.4/81.9 & 40.7/90.1 & 40.1/85.1 & 41.6/85.1 & 43.7/79.7 \\
Expected Attn. & 51.9/90.7 & 50.9/86.7 & 56.2/92.6 & 55.5/89.6 & 45.5/86.2 & 46.2/80.4 & 43.8/84.3 & 46.1/77.6 & 40.3/87.1 & 39.9/82.8 & 47.0/81.2 & 47.0/74.6 \\
Expected Attn., calibrated & 52.3/90.9 & 52.0/85.8 & 56.8/94.8 & 56.4/92.0 & 47.8/89.1 & 47.8/83.9 & 45.7/81.3 & 45.1/74.3 & 41.8/88.6 & 41.4/84.3 & 44.4/84.7 & 44.8/75.4 \\
\midrule
KeepKV, one-shot & 51.9/85.9 & 51.4/83.2 & 54.5/89.7 & 54.5/86.8 & 45.5/83.5 & 44.5/75.8 & 46.3/83.0 & 45.9/74.4 & 41.8/86.4 & 43.1/80.8 & 46.3/78.5 & 47.2/72.0 \\
\rowcolor{ourmethod} MoMA-Tc & 52.0/91.9 & 50.0/87.5 & 56.1/92.9 & 54.8/89.0 & 47.1/90.1 & 46.4/86.2 & 45.5/92.2 & 46.6/86.9 & 42.0/91.0 & 41.6/87.9 & 46.1/92.4 & 45.3/86.8 \\
\rowcolor{ourmethod} MoMA-S & 51.9/91.2 & 50.3/87.2 & 56.2/92.3 & 55.1/89.0 & 46.7/90.0 & 46.1/86.1 & 45.7/91.8 & 46.6/86.8 & 42.2/91.2 & 42.2/87.9 & 44.8/90.9 & 45.3/86.0 \\
\midrule
AM-HA & 51.6/91.9 & 51.3/89.4 & 55.7/93.2 & 56.2/91.2 & 47.0/90.6 & 48.0/87.8 & 45.0/90.1 & 46.8/84.3 & 41.8/89.0 & 41.6/83.2 & 43.3/86.0 & 42.9/82.5 \\
\bottomrule
\end{tabular}}
\end{table*}

%% file: tables/formal_timing.tex
\begin{table}[t]
\caption{Independent construction cost on the first 20 Video-MME test videos: median GPU time per video (s, summed over layers), with every cache cleared so that grouping, attention scoring, moments and readout are counted for each method; and the stored video KV relative to its BF16 size (reduction factor; all-zero biases not stored). $^\ddagger$: excludes StreamMem's extra proxy-prompt prefill. $^\S$: measured in a separate run with the same videos; MoMA-Tc in that run takes 0.31/0.23, 0.58/0.46 and 0.37/0.25\,s, so KeepKV's build is about $2\times$, $1\times$ and $3$--$4\times$ that of MoMA-Tc.}
\label{tab:timing}
\centering
\scriptsize
\setlength{\tabcolsep}{1.5pt}
\begin{tabularx}{\columnwidth}{@{}l*{6}{>{\raggedleft\arraybackslash}X}@{\hspace{4pt}}r@{\hspace{3pt}}r@{}}
\toprule
 & \multicolumn{2}{c}{Qwen2.5-VL} & \multicolumn{2}{c}{Qwen3-VL} & \multicolumn{2}{c}{LLaVA-OV} & \multicolumn{2}{c}{Bytes $\downarrow$} \\
\cmidrule(lr){2-3}\cmidrule(lr){4-5}\cmidrule(lr){6-7}\cmidrule(l){8-9}
Method & $\times4$ & $\times8$ & $\times4$ & $\times8$ & $\times4$ & $\times8$ & $\times4$ & $\times8$ \\
\midrule
Plain averaging & 0.42 & 0.23 & 0.61 & 0.36 & 0.49 & 0.30 & 3.98$\times$ & 7.97$\times$ \\
Tangent merge & 0.41 & 0.23 & 0.61 & 0.35 & 0.49 & 0.29 & 3.98$\times$ & 7.97$\times$ \\
\rowcolor{ourmethod} MoMA-Tc & 0.28 & 0.20 & 0.41 & 0.31 & 0.34 & 0.23 & 3.98$\times$ & 7.97$\times$ \\
\rowcolor{ourmethod} MoMA-S & 0.29 & 0.21 & 0.43 & 0.33 & 0.35 & 0.25 & 3.98$\times$ & 7.97$\times$ \\
SUB & 0.01 & 0.01 & 0.02 & 0.02 & 0.01 & 0.01 & 4.00$\times$ & 8.00$\times$ \\
K-norm & 0.00 & 0.00 & 0.01 & 0.01 & 0.01 & 0.01 & 4.00$\times$ & 8.00$\times$ \\
InfiniPot-V & 0.02 & 0.02 & 0.03 & 0.03 & 0.02 & 0.02 & 4.00$\times$ & 8.00$\times$ \\
StreamMem$^\ddagger$ & 0.01 & 0.01 & 0.01 & 0.01 & 0.01 & 0.01 & 4.00$\times$ & 8.00$\times$ \\
SnapKV & 0.02 & 0.02 & 0.02 & 0.02 & 0.03 & 0.03 & 4.00$\times$ & 8.00$\times$ \\
H2O-style (ObsAttn) & 0.52 & 0.52 & 0.65 & 0.65 & 1.18 & 1.18 & 4.00$\times$ & 8.00$\times$ \\
KVzip & 0.57 & 0.57 & 0.37 & 0.37 & 1.57 & 1.57 & 4.00$\times$ & 8.00$\times$ \\
Expected Attn. & 0.06 & 0.06 & 0.10 & 0.10 & 0.08 & 0.08 & 4.00$\times$ & 8.00$\times$ \\
Expected Attn., calibrated & 0.01 & 0.01 & 0.01 & 0.01 & 0.01 & 0.01 & 4.00$\times$ & 8.00$\times$ \\
KeepKV$^\S$ & 0.65 & 0.35 & 0.66 & 0.38 & 1.52 & 0.81 & 3.98$\times$ & 7.97$\times$ \\
AM-HA, per-video fitting & 2.72 & 1.65 & 5.40 & 3.33 & 4.15 & 2.49 & 3.98$\times$ & 7.97$\times$ \\
\bottomrule
\end{tabularx}
\end{table}

%% file: tables/formal_merge.tex
\begin{table}[t]
\caption{Equal-slot comparison of merging rules on the Video-MME test videos: mean answer KL ($\downarrow$). All rules use Euclidean grouping with 5 Lloyd iterations; plain averaging and the tangent merge keep one entry per group of $F$ tokens, while MoMA-Tc and MoMA-S keep two entries per group of $2F$ tokens.}
\label{tab:merge}
\centering
\scriptsize
\setlength{\tabcolsep}{2pt}
\begin{tabular}{@{}lKKKKKK@{}}
\toprule
 & \multicolumn{2}{c}{Qwen2.5-VL} & \multicolumn{2}{c}{Qwen3-VL} & \multicolumn{2}{c}{LLaVA-OV} \\
\cmidrule(lr){2-3}\cmidrule(lr){4-5}\cmidrule(l){6-7}
Merge rule & $\times4$ & $\times8$ & $\times4$ & $\times8$ & $\times4$ & $\times8$ \\
\midrule
Plain averaging, $\log n$ bias
& .0311 & .0652 & .0778 & .1197 & .0431 & .0720 \\
Tangent merge
& .0236 & .0568 & .0550 & .1017 & .0354 & .0620 \\
\rowcolor{ourmethod} MoMA-Tc
& \textbf{.0214} & \textbf{.0489} & \textbf{.0330} & \textbf{.0798} & \textbf{.0300} & \textbf{.0558} \\
\rowcolor{ourmethod} MoMA-S
& .0246 & .0532 & .0377 & .0864 & .0331 & .0594 \\
\bottomrule
\end{tabular}
\end{table}

%% file: tables/formal_attn.tex
\begin{table}[t]
\caption{Attention concentration of the question rows over the video, uncompressed (30 development videos, means over layers, heads and rows). Entropy is normalized by $\log N$; Oracle 25\% is the share of a question's video attention on its own top quarter of tokens; Agnostic 25\% the share on the top quarter by the question-agnostic Expected Attention score.}
\label{tab:attn}
\centering
\footnotesize
\setlength{\tabcolsep}{5pt}
\begin{tabular}{@{}lcccc@{}}
\toprule
Model & Entropy & Oracle 25\% & Agnostic 25\% & Ratio \\
\midrule
Qwen2.5-VL & 0.75 & 0.89 & 0.67 & 0.75 \\
Qwen3-VL & 0.54 & 0.93 & 0.80 & 0.86 \\
LLaVA-OV & 0.75 & 0.91 & 0.67 & 0.74 \\
\bottomrule
\end{tabular}
\end{table}

%% file: tables/tab_conc.tex
\begin{table}[t]
  \caption{Concentration of future text queries (medians over layers and heads; $P(\cdot)$ weighted by
  group attention mass). Centers are fitted on 15 calibration videos and evaluated on 15 others.
  $K{=}0$ expands at $q=0$.}
  \label{tab:conc}
  \centering
  \scriptsize
  \begin{tabularx}{\columnwidth}{@{}>{\raggedright\arraybackslash\hangindent=0.8em\hangafter=1}X@{\hspace{4pt}}c@{\hspace{6pt}}c@{\hspace{6pt}}c@{}}
    \toprule
    & Q2.5 32f & Q3 32f & Q2.5 128f \\
    \midrule
    Mean-energy ratio $\|m\|^2/\mathbb E\|q\|^2$ & 0.71 & 0.60 & 0.71 \\
    Residual energy, $K{=}8$ centers & 0.21 & 0.29 & 0.21 \\
    Attention mass on video & 0.13 & 0.13 & 0.14 \\
    \midrule
    $\sqrt{\kappa}$, $K{=}0{\to}1{\to}8$ (2-token groups) & 2.36/1.13/0.84 & 3.37/1.25/0.94 & 1.90/0.94/0.70 \\
    $P(\varepsilon_m{<}0.5)$, $K{=}0{\to}1{\to}8$ & .25/.35/.41 & .18/.26/.31 & .40/.49/.55 \\
    $P(\varepsilon_m{<}0.5)$, 4-token groups, $K{=}1$ & .11 & .05 & .24 \\
    \bottomrule
  \end{tabularx}
\end{table}

%% file: tables/gen_bias.tex
\begin{table}[t]
  \caption{Bias-only ablation at $\times8$: within each block the groups and the summary keys and values are
  identical and only the logit bias changes. $\Delta$ is the mean per-question $\log(\mathrm{KL}/\mathrm{KL}_{b=0})$
  against the first row of the block (negative: the bias helps). Every $\Delta$ is resolved by the 95\% video-cluster interval except $-0.16$ for temporal groups on Qwen3-VL.}
  \label{tab:bias}
  \centering
  \footnotesize
  \setlength{\tabcolsep}{3pt}
  \begin{tabular}{@{}lrKrK@{}}
    \toprule
    & \multicolumn{2}{c}{Qwen2.5-VL} & \multicolumn{2}{c}{Qwen3-VL} \\
    \cmidrule(lr){2-3}\cmidrule(l){4-5}
    Groups, summary, bias & KL$\downarrow$ & $\Delta$ & KL$\downarrow$ & $\Delta$ \\
    \midrule
    temporal, mean $K,V$, $b=0$ & .708 &  & .689 &  \\
    temporal, mean $K,V$, $b=\log n$ & .537 & $-0.78$ & .647 & $-0.16$ \\
    \midrule
    query metric, mean $K,V$, $b=0$ & .191 &  & .302 &  \\
    query metric, mean $K,V$, $b=\log n$ & .072 & $-2.23$ & .083 & $-2.47$ \\
    \midrule
    query metric, weighted $K,V$, $b=0$ & .138 &  & .187 &  \\
    query metric, weighted $K,V$, $b=\log n$ & .046 & $-2.15$ & .071 & $-1.77$ \\
    query metric, weighted $K,V$, tangent $b$ & .052 & $-1.94$ & .067 & $-1.95$ \\
    \midrule
    StreamMem, prototypes $b=0$ & .371 &  & .394 &  \\
    StreamMem, prototypes $b=\log p$ & .419 & $+0.22$ & .403 & $+0.85$ \\
    \bottomrule
  \end{tabular}
\end{table}

%% file: tables/ablation-GR.tex
\begin{table}[t]
  \caption{Grouping and readout at $N/8$ slots: mean answer KL ($\downarrow$) on 30 short development videos.
  Columns: how tokens are grouped; rows: how each group is read out. Plain averaging with a $\log n$ bias and the tangent merge at $m$ store one slot per group of 8 tokens; the unclipped Taylor readout, MoMA-Tc and MoMA-S store two slots per group of 16 from the same statistics. The unclipped Taylor readout varies across GPU reruns.}
  \label{tab:factorial}
  \centering
  \footnotesize
  \setlength{\tabcolsep}{5pt}
  \begin{tabular}{@{}lrrrr@{}}
    \toprule
    & \multicolumn{4}{c}{Grouping} \\
    \cmidrule(l){2-5}
    Readout & Temporal & Random & Euclidean & Query metric \\
    \midrule
    \multicolumn{5}{@{}l}{\textit{Qwen2.5-VL}} \\
    Plain averaging & .537 & .998 & .064 & .072 \\
    Tangent merge & .435 & .592 & .052 & .052 \\
    \addlinespace[2pt]
    Taylor (unclipped) & 6.277 & 7.677 & .915 & .070 \\
    \rowcolor{ourmethod} MoMA-Tc & .340 & .455 & .042 & .044 \\
    \rowcolor{ourmethod} MoMA-S & .347 & .465 & .045 & .048 \\
    \midrule
    \multicolumn{5}{@{}l}{\textit{Qwen3-VL}} \\
    Plain averaging & .647 & .820 & .061 & .083 \\
    Tangent merge & .538 & .627 & .049 & .067 \\
    \addlinespace[2pt]
    Taylor (unclipped) & 1.462 & 1.145 & .067 & .070 \\
    \rowcolor{ourmethod} MoMA-Tc & .387 & .447 & .032 & .074 \\
    \rowcolor{ourmethod} MoMA-S & .389 & .444 & .037 & .080 \\
    \bottomrule
  \end{tabular}
\end{table}

%% file: tables/gen_readout_x8.tex
\begin{table*}[t]
  \caption{Per-group readout error by within-group logit spread $\sigma_m$, a weighted standard deviation computed in float64, not the maximum deviation $\varepsilon_m$ of the theory; query-metric groups of 16 tokens on average
  ($\times8$), 32 question rows per question. ``mass'' is the share of the video attention mass in each range;
  output errors are mass-weighted and relative to the spread of the group outputs. Plain averaging uses a $\log n$ bias; Tangent: tangent merge; Taylor: unclipped Taylor readout.}
  \label{tab:readout:x8}
  \centering
  \footnotesize
  \setlength{\tabcolsep}{5pt}
  \resizebox{\textwidth}{!}{%
  \begin{tabular}{@{}lccccccccccc@{}}
    \toprule
    & & \multicolumn{5}{c}{rel.\ local output error} & \multicolumn{5}{c}{mean $|\Delta\log Z_G|$} \\
    \cmidrule(lr){3-7}\cmidrule(l){8-12}
    $\sigma_m(q,G)$ & mass & Plain averaging & Tangent & Taylor & MoMA-Tc & MoMA-S & Plain averaging & Tangent & Taylor & MoMA-Tc & MoMA-S \\
    \midrule
    \multicolumn{12}{@{}l}{\emph{Qwen2.5-VL-7B}} \\
    $[0,0.25)$ & 0.078 & 0.317 & 0.044 & 0.030 & 0.030 & 0.030 & 0.229 & 0.018 & 0.013 & 0.013 & 0.013 \\
    $[0.25,0.5)$ & 0.289 & 0.364 & 0.128 & 0.094 & 0.094 & 0.094 & 0.447 & 0.077 & 0.058 & 0.058 & 0.058 \\
    $[0.5,1)$ & 0.481 & 0.453 & 0.296 & 0.220 & 0.220 & 0.218 & 0.697 & 0.256 & 0.173 & 0.173 & 0.177 \\
    $[1,2)$ & 0.138 & 0.672 & 0.568 & 0.437 & 0.410 & 0.402 & 1.238 & 0.768 & 0.419 & 0.420 & 0.450 \\
    $[2,4)$ & 0.011 & 1.062 & 0.959 & 1.076 & 0.729 & 0.725 & 3.550 & 2.568 & 1.476 & 1.412 & 1.500 \\
    $\ge4$ & 0.003 & 1.844 & 1.622 & 4.539 & 1.411 & 1.406 & 10.461 & 7.250 & 7.685 & 4.109 & 4.224 \\
    \midrule
    \multicolumn{12}{@{}l}{\emph{Qwen3-VL-8B}} \\
    $[0,0.25)$ & 0.287 & 2.856 & 0.050 & 0.040 & 0.040 & 0.040 & 4.781 & 0.003 & 0.002 & 0.002 & 0.002 \\
    $[0.25,0.5)$ & 0.117 & 0.415 & 0.143 & 0.109 & 0.109 & 0.109 & 0.576 & 0.084 & 0.067 & 0.067 & 0.067 \\
    $[0.5,1)$ & 0.406 & 0.438 & 0.302 & 0.231 & 0.231 & 0.230 & 0.653 & 0.270 & 0.195 & 0.195 & 0.199 \\
    $[1,2)$ & 0.178 & 0.630 & 0.548 & 0.430 & 0.410 & 0.401 & 1.183 & 0.777 & 0.462 & 0.464 & 0.493 \\
    $[2,4)$ & 0.012 & 0.928 & 0.870 & 0.953 & 0.613 & 0.608 & 2.695 & 2.182 & 1.065 & 1.034 & 1.133 \\
    $\ge4$ & 0.000 & 1.128 & 1.075 & 2.481 & 0.717 & 0.716 & 5.574 & 4.899 & 4.238 & 1.754 & 1.873 \\
    \bottomrule
  \end{tabular}}
\end{table*}

%% file: sec/X_resolution.tex
\subsection{Input resolution}
\label{sec:supp_resolution}

\noindent\textbf{Setup.}
The main comparison feeds the Qwen models 128 frames of $224^2$. To test whether its
conclusions depend on this input size, we repeat it on the first 100 Video-MME test videos
(300 questions) with 128 frames of $448^2$ while keeping the main comparison settings except where noted below. Frames are sampled and
resized as in \cref{supp:impl}, so each frame yields four times as many tokens: $N=16384$ instead of
4096 video tokens per layer for Qwen2.5-VL, and 12544 instead of 3136 for Qwen3-VL, for which
we raise the processor's total pixel budget to $128\cdot448^2$ (its default would shrink the
frames to $416^2$). The query statistics $(m,S)$ are re-estimated at $448^2$ from the same 15
calibration videos, and all hyperparameters are kept. The $224^2$ side is rerun with the same
code on the same videos: every selector reproduces the formal run exactly, and the merging
rules do so up to their run-to-run variation (median per-question difference below
$1.5\cdot10^{-3}$). At $448^2$ the full-cache control has maximum KL $7.8\cdot10^{-3}$
(Qwen2.5-VL) and $1.0\cdot10^{-2}$ (Qwen3-VL).

\noindent\textbf{Fidelity.}
\Cref{tab:res_fidelity} lists both resolutions. For the 15-video calibration, no resolved advantage between MoMA-Tc and a
selector reverses across resolutions: every selector that MoMA-Tc beats at $224^2$ is still beaten at $448^2$,
calibrated Expected Attention stays ahead on Qwen3-VL at $\times4$ (paired log-KL $-0.30$ at
$224^2$ and $-0.32$ at $448^2$), and the comparisons unresolved at $224^2$ remain unresolved
or turn in MoMA-Tc's favor; point estimates of unresolved comparisons can change sign. On Qwen2.5-VL every merging rule improves at $448^2$ (MoMA-Tc: .0207 to
.0151 at $\times4$, .0492 to .0361 at $\times8$), whereas among the selectors only H2O-style
scoring and KVzip at $\times4$ do. MoMA-Tc's mean KL is then 31\% and 32\% below the strongest
selector's, against 22\% and 6\% at $224^2$ on these videos, and its paired log-KL against
calibrated Expected Attention, the strongest selector at $224^2$, rises from $+0.44$ to
$+0.83$ at $\times4$ (change $+0.39$ $[+0.07,+0.72]$, video-cluster bootstrap of the
difference). On Qwen3-VL the merging rules change little (MoMA-Tc: .0263 to .0301 and .0666 to
.0683) and every selector's mean KL rises; H2O-style scoring has the lowest mean KL at
$\times4$ (.0268, unresolved against MoMA-Tc), and at $\times8$ it and MoMA-Tc are tied (.0685 and
.0683). Over the 20 selector--setting pairs, the paired log-KL moves toward MoMA-Tc by a resolved
amount in six and toward the selector in none.

\noindent\textbf{AM-HA and the number of reference queries.}
AM-HA fits the $t=N/F$ retained entries of each layer and KV head to $n$ reference queries.
With $n=8192$ fixed, $n/t$ falls fourfold at $448^2$ (Qwen2.5-VL: from 8 and 16 to 2 and 4 at
$\times4$ and $\times8$; Qwen3-VL: from 10.4 and 20.9 to 2.6 and 5.2), and AM-HA's mean KL rises
2.3--10$\times$ (\cref{tab:res_fidelity}). \Cref{tab:res_amref} varies $n$, drawing nested
reference sets from all 29 calibration videos (39\,095 and 22\,340 queries per KV head, against
19\,887 and 11\,364 for the 15 videos). These results indicate a strong dependence on $n/t$: at $448^2$, raising $n$ from
8192 to the largest available value lowers AM-HA's paired log-KL by 1.73 and 0.62 on
Qwen2.5-VL ($\times4$, $\times8$) and by 1.61 and 0.47 on Qwen3-VL, and at $224^2$ lowering $n$
from 8192 to 2048 raises it by 1.15, 0.50, 1.84 and 0.64 (all intervals exclude zero).
With the largest $n$, AM-HA and MoMA-Tc are unresolved in three of the four settings at $448^2$
(\cref{tab:res_fidelity}); on Qwen3-VL at $\times4$, where the pool limits $n/t$ to 6.5 against
10.4 at $224^2$, MoMA-Tc is better ($+0.70$ $[+0.40,+1.01]$), a comparison at a smaller reference
set rather than under equal conditions.
Fitting the larger reference sets also takes longer: 38.1 and 21.7\,s per video on Qwen2.5-VL
and 47.6 and 27.4\,s on Qwen3-VL (medians in the evaluation runs), against 0.7--2.1\,s for MoMA-Tc.

\begin{table}[t]
\caption{Scaling with the input (frames $\times$ size; first 100 Video-MME test videos). KL ratio: strongest selector's mean KL over MoMA-Tc's ($>1$ favors MoMA-Tc). Time: building the compressed cache at $\times4$, and the uncompressed prefill.}
\label{tab:scaling}
\centering
\footnotesize
\setlength{\tabcolsep}{3.2pt}
\begin{tabular}{@{}lKKcccc@{}}
\toprule
& \multicolumn{2}{c}{KL ratio} & \multicolumn{4}{c}{Time per video (s)} \\
\cmidrule(lr){2-3}\cmidrule(l){4-7}
Input & $\times4$ & $\times8$ & MoMA-Tc & H2O & AM-HA & Prefill \\
\midrule
\multicolumn{7}{@{}l}{\emph{Qwen2.5-VL}} \\
$128\times224^2$ & 1.28 & 1.06 & 0.28 & 0.52 & 2.72  & 1.13 \\
$128\times448^2$ & 1.46 & 1.47 & 1.32 & 7.87 & 11.02 & 4.74 \\
$512\times224^2$ & 1.18 & 1.44 & 1.18 & 7.84 & 11.08 & 4.80 \\
\midrule
\multicolumn{7}{@{}l}{\emph{Qwen3-VL}} \\
$128\times224^2$ & 0.89 & 0.79   & 0.41 & 0.65 & 5.40  & 0.85 \\
$128\times448^2$ & 0.89       & 1.00       & 2.14 & 7.47 & 21.49 & 3.16 \\
$512\times224^2$ & 0.67 & 0.65 & 1.78 & 9.94 & 21.42 & 3.79 \\
\bottomrule
\end{tabular}
\end{table}

\noindent\textbf{Scaling with the input.} At $448^2$ or with 512 frames, each video has four times as many visual tokens (\cref{tab:scaling}). Building MoMA-Tc's cache takes 1.2--2.1\,s and stays below the prefill, whereas H2O-style scoring takes 7.5--9.9\,s and exceeds it, and Attention Matching needs 11--21\,s; calibrated Expected Attention, which only scores tokens, takes 0.01--0.02\,s. On Qwen2.5-VL, MoMA-Tc keeps a resolved lead at both larger inputs (ratios 1.18--1.47). On Qwen3-VL, selection becomes stronger with 512 frames (0.65--0.67), consistent with its more concentrated attention (\cref{sec:res:attn}).

\noindent\textbf{Scope.}
This check covers the two Qwen models on 100 test videos with square-resized frames;
LLaVA-OneVision and OVO-Bench are not repeated at $448^2$, and accuracy differences between
the resolutions are not tested.

\begin{table*}[t]
\caption{Input resolution: mean answer KL ($\downarrow$) on the first 100 Video-MME
test videos (300 questions) with 128 frames of $224^2$ and $448^2$ ($N=4096$ and 16384 video
tokens per layer for Qwen2.5-VL, 3136 and 12544 for Qwen3-VL), with the same code and the same
15 calibration videos at both resolutions. Bold: lowest among the selectors, and MoMA-Tc where it
is lower still. $^{\dagger}$: reference queries
from all 29 calibration videos, $n=8192$ at $224^2$ and the largest $n$ the pool allows at
$448^2$ (32768 and 20480, \cref{tab:res_amref}). Full-cache accuracy: 51.7 and 55.0 (Qwen2.5-VL), 57.3
and 58.3 (Qwen3-VL) at $224^2$ and $448^2$.}
\label{tab:res_fidelity}
\centering
\footnotesize
\setlength{\tabcolsep}{4pt}
\begin{tabular}{@{}l*{8}{K}@{}}
\toprule
& \multicolumn{4}{c}{Qwen2.5-VL} & \multicolumn{4}{c}{Qwen3-VL} \\
\cmidrule(lr){2-5}\cmidrule(l){6-9}
& \multicolumn{2}{c}{$\times4$} & \multicolumn{2}{c}{$\times8$} & \multicolumn{2}{c}{$\times4$} & \multicolumn{2}{c}{$\times8$} \\
\cmidrule(lr){2-3}\cmidrule(lr){4-5}\cmidrule(lr){6-7}\cmidrule(l){8-9}
Method & $224^2$ & $448^2$ & $224^2$ & $448^2$ & $224^2$ & $448^2$ & $224^2$ & $448^2$ \\
\midrule
\multicolumn{9}{@{}l}{\emph{Selection}} \\
InfiniPot-V & .0439 & .0533 & .0907 & .0983 & .0418 & .0482 & .0826 & .1131 \\
SnapKV & .0549 & .0691 & .1085 & .1210 & .0640 & .0859 & .1167 & .1617 \\
H2O-style (ObsAttn) & .0296 & \textbf{.0220} & .0551 & .0609 & .0257 & \textbf{.0268} & .0622 & \textbf{.0685} \\
KVzip & .0358 & .0335 & .0694 & .0778 & .0427 & .0494 & .0786 & .1065 \\
Expected Attn., calibrated & \textbf{.0264} & .0274 & \textbf{.0523} & \textbf{.0532} & \textbf{.0235} & .0315 & \textbf{.0528} & .0725 \\
\midrule
\multicolumn{9}{@{}l}{\emph{Merging}} \\
Plain averaging, $\log n$ bias & .0315 & .0247 & .0695 & .0548 & .0579 & .0587 & .1121 & .1005 \\
\rowcolor{ourmethod} MoMA-S & .0237 & .0173 & .0536 & .0397 & .0318 & .0333 & .0739 & .0722 \\
\rowcolor{ourmethod} MoMA-Tc & \textbf{.0207} & \textbf{.0151} & \textbf{.0492} & \textbf{.0361} & .0263 & .0301 & .0666 & \textbf{.0683} \\
\midrule
\multicolumn{9}{@{}l}{\emph{Per-video fitting}} \\
AM-HA, $n=8192$ & .0310 & .2359 & .0343 & .1535 & .0273 & .2753 & .0502 & .1138 \\
AM-HA, 29-video pool$^{\dagger}$ & .0213 & .0757 & .0458 & .1052 & .0274 & .0865 & .0425 & .0643 \\
\bottomrule
\end{tabular}
\end{table*}

\begin{table}[t]
\caption{AM-HA against the number $n$ of reference queries, taken as nested prefixes of one
shuffled pool from all 29 calibration videos (test videos of \cref{tab:res_fidelity}): mean
answer KL, with $n/t$ in parentheses, where $t=N/F$ is the number of retained entries
per layer and KV head. The pool allows at most $n=32768$ (Qwen2.5-VL) and 20480 (Qwen3-VL).
MoMA-Tc, calibrated on 15 videos, for reference.}
\label{tab:res_amref}
\centering
\footnotesize
\setlength{\tabcolsep}{3pt}
\begin{tabular}{@{}llllll@{}}
\toprule
& & \multicolumn{2}{c}{Qwen2.5-VL} & \multicolumn{2}{c}{Qwen3-VL} \\
\cmidrule(lr){3-4}\cmidrule(l){5-6}
& $n$ & \multicolumn{1}{c}{$\times4$} & \multicolumn{1}{c}{$\times8$} & \multicolumn{1}{c}{$\times4$} & \multicolumn{1}{c}{$\times8$} \\
\midrule
$224^2$ & 2048 & .1050 (2) & .0723 (4) & .1459 (2.6) & .0713 (5.2) \\
& 4096 & .0393 (4) & .0499 (8) & .0601 (5.2) & .0569 (10.4) \\
& 5120 & -- & -- & .0449 (6.5) & .0547 (13.1) \\
& 8192 & .0213 (8) & .0458 (16) & .0274 (10.4) & .0425 (20.9) \\
& MoMA-Tc & .0207 & .0492 & .0263 & .0666 \\
\midrule
$448^2$ & 8192 & .3143 (2) & .1063 (4) & .2413 (2.6) & .1237 (5.2) \\
& 16384 & .0732 (4) & .0432 (8) & .0878 (5.2) & .0720 (10.4) \\
& 20480 & -- & -- & .0865 (6.5) & .0643 (13.1) \\
& 32768 & .0757 (8) & .1052 (16) & -- & -- \\
& MoMA-Tc & .0151 & .0361 & .0301 & .0683 \\
\bottomrule
\end{tabular}
\end{table}

\subsection{Long-video scaling}
\label{supp:lvbench_scale}
We evaluate the same 50 LVBench videos and all 753 questions at five input scales, reusing the Video-MME calibration at the corresponding resolution. Frames are sampled from a shared 2048-frame grid. Table~\ref{tab:lvbench_scale} reports the full visual-cache size and median construction times. At the largest input, MoMA-Tc takes 62.6\,s to construct the $\times4$ cache and 32.9\,s for $\times8$, compared with 38.0\,s for visual encoding and LLM prefill. Timestamp and other text KV are retained, so visual-slot compression factors do not equal total-cache compression factors.

\begin{table}[t]
\caption{Measured input scales and construction costs on LVBench with Qwen3-VL-8B (50 videos, 753 questions). Visual-token counts are per layer. Cache sizes count uncompressed BF16 visual KV only. Times are per-video medians; Encode includes the vision encoder and LLM prefill, excluding CPU video decoding. Each compressed configuration is built separately.}
\label{tab:lvbench_scale}
\centering
\footnotesize
\setlength{\tabcolsep}{4pt}
\begin{tabular}{@{}lrrr*{2}{>{\raggedleft\arraybackslash}p{26pt}}@{}}
\toprule
& Visual & Full visual & Encode & \multicolumn{2}{c}{MoMA-Tc build (s)} \\
\cmidrule(l){5-6}
Frames $\times$ size & tokens & KV (GB) & (s) & $\times4$ & $\times8$ \\
\midrule
$128\times224^2$  & 3,136   & 0.46  & 0.6  & 0.5  & 0.5 \\
$512\times224^2$  & 12,544  & 1.85  & 3.0  & 1.7  & 1.0 \\
$1024\times224^2$ & 25,088  & 3.70  & 6.8  & 5.2  & 2.7 \\
$2048\times224^2$ & 50,176  & 7.40  & 16.8 & 17.0 & 8.9 \\
$1024\times448^2$ & 100,352 & 14.80 & 38.0 & 62.6 & 32.9 \\
\bottomrule
\end{tabular}
\end{table}